\documentclass[10pt,twocolumn,letterpaper]{article}
\usepackage[pagenumbers]{cvpr}
\usepackage{microtype}
\usepackage{mathtools}
\usepackage{stfloats}
\usepackage{multirow}
\usepackage{array,longtable}
\usepackage{algorithm}
\usepackage{algorithmic}
\usepackage{float}
\usepackage{xurl}
\definecolor{linkblue}{rgb}{0.21,0.49,0.74}
\usepackage[breaklinks,colorlinks,allcolors=linkblue]{hyperref}

\newcommand{\METHOD}{Solar Joint Embedding Predictive Architecture}
\newcommand{\ACRONYM}{SolarJEPA}
\newcommand{\papertitle}{\ACRONYM{}: Multimodal Self-Supervision for\texorpdfstring{\\}{ }Solar Forecasting with Transition Alignment}
\newcommand{\R}{\mathbb{R}}
\newcommand{\E}{\mathbb{E}}
\newcommand{\norm}[1]{\left\lVert#1\right\rVert}
\newcommand{\ResultSDStyle}{\fontsize{7}{8}\selectfont}
\newcommand{\ResultStat}[2]{\mbox{#1{\ResultSDStyle\kern0.35pt\ensuremath{\mathord{\pm}}\kern0.2pt#2}}}
\newcommand{\ResultTableStyle}{%
  \small
  \setlength{\tabcolsep}{3pt}%
  \renewcommand{\arraystretch}{0.95}%
  \setlength{\aboverulesep}{0.4ex}%
  \setlength{\belowrulesep}{0.55ex}%
}

\newcommand{\AuthorNames}{Mengqi Han, Haozhe Cao, Jin Liu, Lujia Pan, Mingxuan Cai, Huaizhi Liao, Chen Gong, Qi Liu, Bo Yang}
\newcommand{\AuthorBlock}{%
  Mengqi Han\textsuperscript{1}\quad
  Haozhe Cao\textsuperscript{1}\quad
  Jin Liu\textsuperscript{2}\quad
  Lujia Pan\textsuperscript{2}\quad
  Mingxuan Cai\textsuperscript{1}\\[3pt]
  Huaizhi Liao\textsuperscript{1}\quad
  Chen Gong\textsuperscript{1}\quad
  Qi Liu\textsuperscript{1}\quad
  Bo Yang\textsuperscript{1}\\[6pt]
  {\normalsize\textsuperscript{1}\,Shanghai Jiao Tong University \qquad
   \textsuperscript{2}\,Huawei Technologies Ltd.}%
}

\hypersetup{pdftitle={\papertitle},pdfauthor={\AuthorNames},pdfsubject={Preprint},pdfkeywords={self-supervised learning, predictive representations, multimodal learning, solar forecasting}}
\title{\papertitle}
\author{\AuthorBlock}
\begin{document}
\maketitle
\begin{abstract}
    Short-term solar forecasting requires understanding how cloud dynamics influence subsequent changes in irradiance and photovoltaic power. Although multimodal self supervised learning exploits complementary visual and numerical observations, existing objectives often emphasize visual reconstruction or concurrent modal agreement rather than future solar state transitions. The joint embedding predictive architecture (JEPA) enables predictive learning of state transitions, yet identifying future targets that reflect the causal influence of cloud dynamics remains challenging. Variable delays between cloud evolution and solar responses further introduce supervision noise under fixed temporal correspondence. To address these challenges, we propose \METHOD{} (\ACRONYM{}), a multimodal predictive framework for learning solar state evolution. \ACRONYM{} conditions latent prediction on cloud dynamics and jointly aligns cloud representations with subsequent solar state transitions, guiding visual learning toward cloud motions relevant to future solar changes. A temporally weighted alignment objective further incorporates nearby cloud and transition pairs, mitigating supervision noise from uncertain temporal correspondence. Experiments on three benchmarks demonstrate the advantages of \ACRONYM{} across full-modality forecasting, missing-input forecasting, and cross-site transfer.
\end{abstract}

\section{Introduction}

Intra-hour solar forecasting supports reliable grid operation by anticipating changes in global horizontal irradiance (GHI) and photovoltaic (PV) power~\citep{sun2019sunset,paletta2021benchmarking}.
Multimodal self-supervised learning (SSL) can learn representations predictive of subsequent solar evolution by combining sky images, which show cloud appearance and motion, with numerical histories of the local solar operating state.
SkyGPT~\citep{nie2024skygpt} learns cloud dynamics through video reconstruction and autoregressive latent prediction to predict future sky evolution.
CoMM~\citep{dufumier2025comm} learns joint representations by contrasting augmented multimodal views to retain cross-modal information.

Although multimodal SSL learns complementary representations, its objectives do not necessarily emphasize cloud dynamics that govern subsequent irradiance and power changes. Cloud motion modulates solar exposure, whereas visually salient variations in cloud texture or appearance have little impact on solar output~\citep{paletta2021benchmarking,paletta2022eclipse}. Generative objectives reproduce such visual variations without distinguishing cloud changes that affect future solar states from those that primarily alter visual appearance~\citep{nie2024skygpt}. Contrastive objectives capture cross-modal dependencies by encouraging representation agreement, but do not explicitly supervise how cloud evolution translates into subsequent solar-state transitions~\citep{tian2020cmc,dufumier2025comm}. Consequently, similar current solar states may evolve along distinct trajectories under different cloud motions, suggesting that agreement at the synchronous multimodal state alone is insufficient to characterize the dynamics underlying future solar transitions.

The joint embedding predictive architecture (JEPA) learns representations by predicting target embeddings from observed context~\citep{assran2023ijepa}, providing a basis for modeling state evolution when extended to temporal prediction. 
Recent JEPA models such as LeWorldModel and WorldTS employ future state prediction to learn physically meaningful representations for control and improve multimodal forecasting, respectively~\citep{maes2026lewm,zhu2026worldts}. In solar forecasting, this principle enables cloud representations to be aligned with future solar changes conditioned on the current state. However, solar responses to cloud motion can exhibit variable temporal delays depending on cloud morphology, motion direction, speed, and position relative to the sun~\citep{paletta2021benchmarking,paletta2022eclipse}. Consequently, imposing fixed temporal offsets as exact cloud–solar correspondences can introduce noisy supervision, obscuring the causal link between cloud dynamics and subsequent solar-state changes.

To capture solar state transitions driven by cloud dynamics despite uncertain temporal correspondence, we propose \METHOD{} (\ACRONYM{}), a framework for multimodal self supervised learning. The sky and time series encoders capture complementary aspects of cloud dynamics and solar operating states, while a latent predictor conditioned on cloud observations models their subsequent evolution. Rather than aligning concurrent multimodal states, we align cloud representations conditioned on the current solar state with future changes in latent solar states, jointly supervising visual representation learning and future state prediction. A temporally weighted alignment objective further incorporates nearby pairs of cloud observations and solar transitions into supervision, relaxing the assumption of exact timestamp correspondence. We evaluate the framework on forecasting with complete modalities, inference with missing modalities, and transfer across sites to assess the effectiveness and generalizability of solar evolution modeling.

The main contributions of this paper are as follows: 

\begin{enumerate}

\item To learn representations of solar state evolution beyond concurrent modal agreement, we propose \textbf{\ACRONYM{}}, a multimodal predictive SSL framework that captures the influence of cloud dynamics on future solar states. Diverse downstream tasks across three benchmarks are used to evaluate the effectiveness of \ACRONYM, including full modality forecasting, missing modality inference, and cross site transfer.

\item To improve the predictive relevance of visual representations, we introduce a joint learning objective that combines future state prediction with alignment between cloud dynamics and subsequent solar state transitions, enabling visual representations to capture the predictive influence of cloud motions beyond visual appearance.

\item To address variable delays between cloud evolution and subsequent solar changes, we introduce a temporally weighted alignment objective. By assigning soft weights to cloud and transition pairs based on their temporal continuity, the objective relaxes strict synchronous matching, enabling more effective supervision of cloud dynamics and subsequent solar transitions.

\end{enumerate}

\section{Motivation}
\label{sec:motivation}

\subsection{Predictive Visual Representations}
\label{sec:motivation_visual}
\begin{figure}[!ht]
\vspace{-3mm}
\centering
\includegraphics[width=\linewidth]{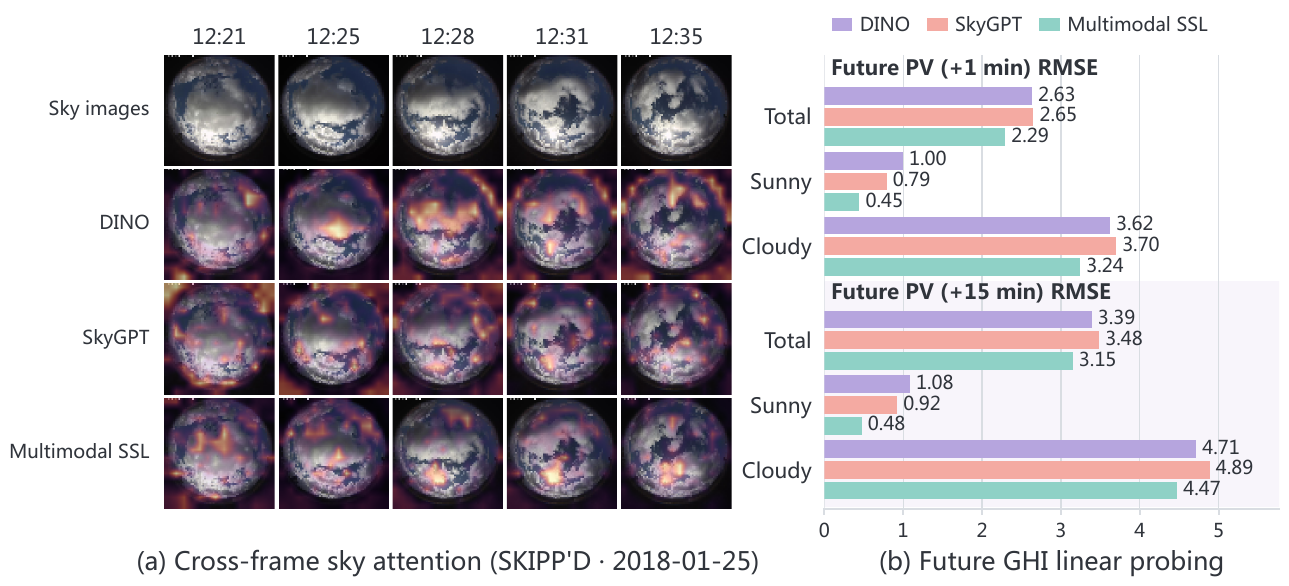}
\vspace{-7mm}
\caption{Multimodal self-supervised learning on SKIPP'D~\citep{nie2023skippd}.}
\label{fig:motivation}
\end{figure}

Visual SSL based on reconstruction, generation, or self-distillation effectively captures appearance and structural cues, yet faces challenges in consistently exploiting these features for solar forecasting. These objectives emphasize visual content and structural details, such as local cloud boundaries and illumination patterns, which can vary considerably across consecutive frames without necessarily reflecting subsequent irradiance changes. Consequently, such variations can disperse and shift attention across frames, undermining predictive effectiveness.
To examine this effect, we pretrain the same ViT with DINO~\citep{caron2021dino}, SkyGPT~\citep{nie2024skygpt}, and a temporally constrained CLIP objective~\citep{radford2021clip}, and evaluate cross-frame attention and future PV linear probing.
As shown in Fig.~\ref{fig:motivation}, DINO and SkyGPT exhibit dispersed and shifting attention, often responding to cloud variations away from the sun that may have little effect on irradiance, whereas multimodal SSL maintains more consistent attention across frames.
The latter achieves lower RMSE at both $+1$ and $+15$ min, suggesting that temporal supervision helps preserve cloud dynamics relevant to solar forecasting beyond visual content alone.

\vspace{-5mm}

\subsection{State Transition Alignment}
\label{sec:motivation_alignment}

\begin{figure}[!ht]
\centering
\vspace{-2mm}
\includegraphics[width=\linewidth]{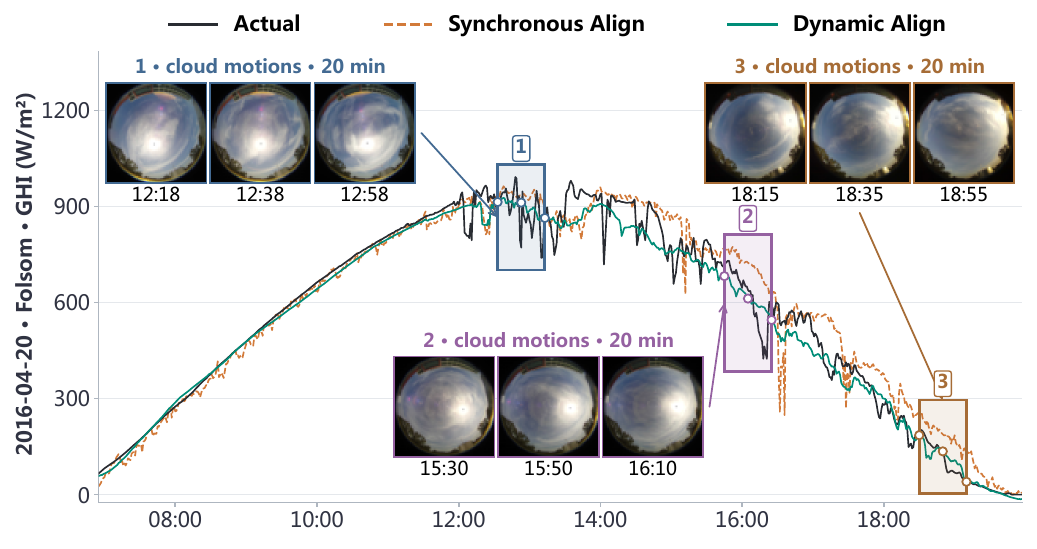}
\vspace{-7mm}
\caption{Synchronous and dynamic alignment for 15min ahead GHI prediction on Folsom on 20 April 2016. Consecutive sky images in each highlighted interval are 20 min apart.}
\label{fig:motivation_alignment}
\end{figure}

Multimodal SSL effectively exploits correspondences between synchronized sky images and time-series measurements, yet faces challenges in aligning cloud dynamics with subsequent solar transitions. Similar current solar states can coexist with distinct cloud-motion patterns, leading to different subsequent trajectories. Consequently, synchronous alignment provides limited guidance for modeling the causal influence of cloud motions. To examine this effect, we compare synchronous alignment with dynamic alignment that links cloud and irradiance changes, using 15~min histories for 15~min ahead GHI prediction on Folsom~\citep{pedro2019dataset} on 20 April 2016. As shown in Fig.~\ref{fig:motivation_alignment}, both methods smooth midday fluctuations, whereas dynamic alignment more closely tracks the subsequent GHI decline associated with afternoon cloud motions and reduces overprediction toward sunset. These results suggest that aligning cloud representations with subsequent irradiance changes better captures the predictive influence of cloud motions than synchronous correspondence alone.

\subsection{Misaligned Supervision}\label{sec:Misalign}
\begin{figure}[ht]
  \vspace{-1mm}
  \centering
  \includegraphics[width=\columnwidth]{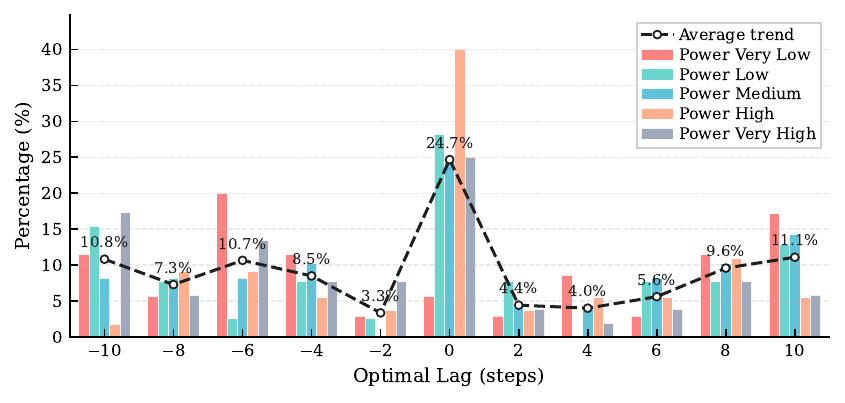}
  \vspace{-7mm}
  \caption{Misaligned Supervision in Folsom.}
  \vspace{-3mm}
  \label{fig:lag_histogram}
\end{figure}

Dynamic alignment supervision for transitions remains challenging because the temporal correspondence between cloud observations and subsequent solar responses is not fixed. As cloud speed, direction, and position relative to the sun vary, the delay between observed cloud patterns and subsequent irradiance changes differs across samples, making fixed-offset alignment insufficient to capture these relationships. As shown in Fig.~\ref{fig:lag_histogram}, we analyze the distribution of optimal lags between image and power across different power levels, with the detailed estimation procedure provided in Appendix~\ref{sec:lag_analysis_appendix}. Zero lag is the most frequent case but accounts for only $24.7$\% of samples, with many optimal alignments occurring at non-zero offsets. Thus, hard timestamp matching may pair physically misaligned observations, introducing supervision noise and weakening cross-modal fusion.

\vspace{-3mm}

\begin{figure*}[!t]
  \centering
  \includegraphics[width=\textwidth,pagebox=cropbox]{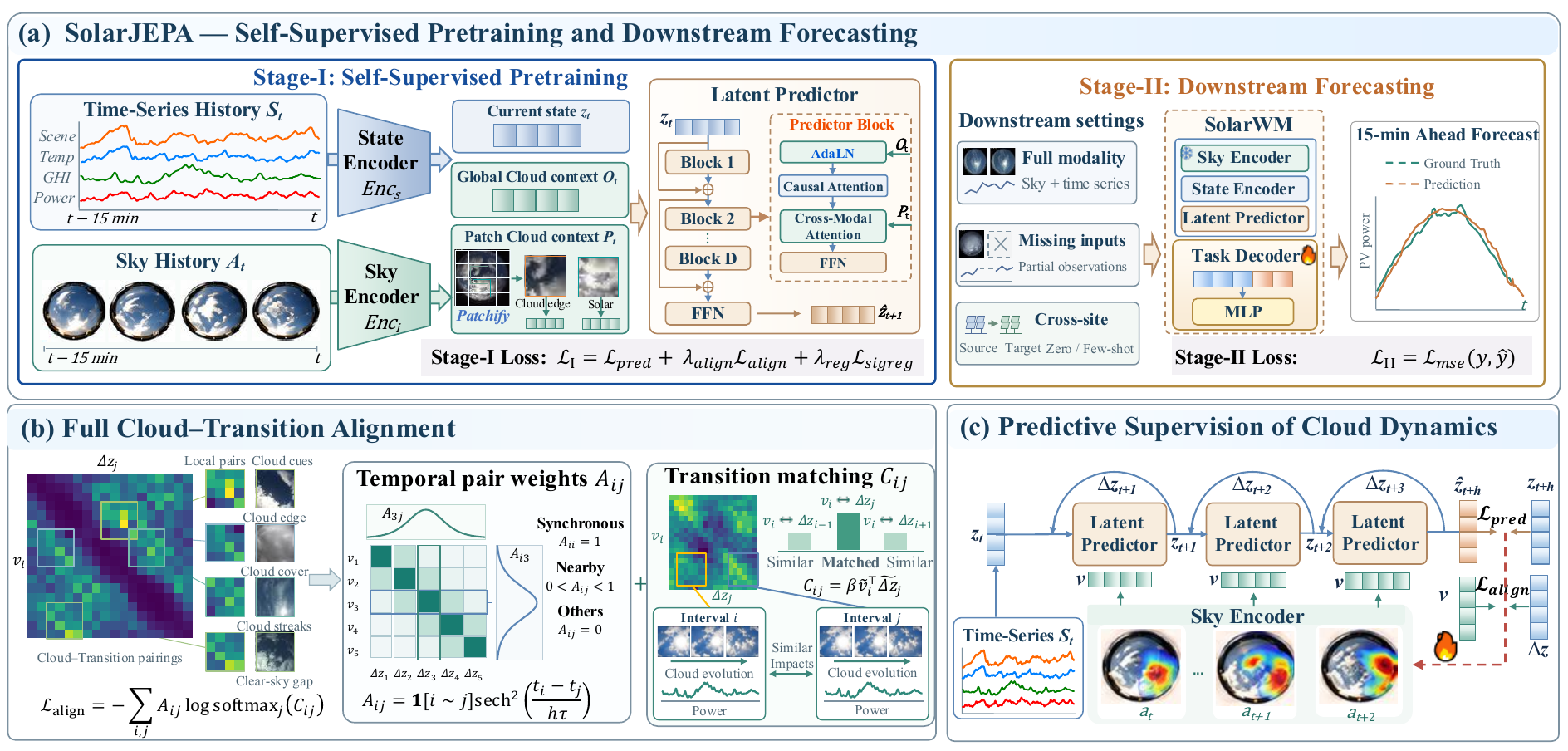}
  \vspace{-6mm}
  \caption{\textbf{Overview of \ACRONYM{}.} (a) Stage~I encodes the numerical and sky histories and predicts a future latent state using global cloud context and local patch features. It combines latent prediction, cloud--transition alignment, and SIGReg; Stage~II freezes the pretrained modules and fits a task decoder for full-modality, missing-input, and cross-site forecasting. (b) Alignment compares state-conditioned cloud evidence with observed latent-state changes, weighting within-sequence pairs by temporal proximity. (c) Latent prediction and transition alignment jointly supervise the cloud pathway through the shared predictor.}
  \label{fig:overview}
  \vspace{-4mm}
\end{figure*}
  
\section{Method: \ACRONYM{}}
\label{sec:method}

\ACRONYM{} is a multimodal predictive SSL framework that learns solar state evolution from cloud dynamics under uncertain temporal correspondence (Fig.~\ref{fig:overview}). The state encoder summarizes numerical histories, while the sky encoder extracts global cloud context and local patch features. Conditioned on these representations, the latent predictor models future solar state transitions (Fig.~\ref{fig:overview}a). During pretraining, future state prediction is jointly optimized with alignment between cloud representations and latent state changes. Soft temporal weighting incorporates nearby cloud and transition pairs to mitigate supervision noise from variable response delays (Fig.~\ref{fig:overview}b). Together, these objectives guide visual learning toward cloud dynamics predictive of future solar evolution (Fig.~\ref{fig:overview}c). For downstream forecasting $\mathcal F_h$, the pretrained encoders and predictor are frozen, and a task specific decoder maps the predicted future latent state to the target.

\subsection{Problem Formulation}
\label{sec:problem}
We study short-term prediction of a solar measurement from numerical observations and sky images. Let $y_t\in\R$ denote the target solar measurement at $t$. At prediction origin $t$, let:
\begin{equation}
\begin{aligned}
 \mathbf S_t&=[s_{t-T+1},\ldots,s_t]^\top\in\R^{T\times d_s},\\
 \mathbf A_t&=[a_{t-T+1},\ldots,a_t]^\top
 \in\R^{T\times3\times H\times W}.\\
\end{aligned}
 \label{eq:history}
\end{equation}
where $s_\tau\in\R^{d_s}$ contains the observed target measurement $y_\tau$ and meteorological covariates, including forecasts issued no later than the prediction origin $t$, and $a_\tau\in\R^{3\times H\times W}$ is the RGB sky image.
$T$ is the look-back length.

The $h$-step-ahead multimodal prediction problem is defined as
\begin{equation}
 \hat y_{t+h\mid t}=\mathcal F_h(\mathbf S_t,\mathbf A_t)\in\R.
 \label{eq:prediction_task}
\end{equation}
where $h\in\mathbb N_{+}$ is the prediction horizon in sampling steps and $\hat y_{t+h\mid t}$ denotes the estimate of $y_{t+h}$ conditioned only on observations up to $t$. Across all three benchmarks, we use 1-min sampling with $T=16$ and $h=15$: 16 observed endpoints cover a 15-min history, followed by a 15-min-ahead prediction (Sec.~\ref{sec:benchmark}).

\subsection{Model Architecture}
\label{sec:Model Architecture}

Given the histories $(\mathbf S_t,\mathbf A_t)$, \ACRONYM{} comprises a time-series encoder, a sky encoder, and a latent predictor. The encoders map these multimodal histories into complementary representations of the solar operating state and cloud evolution:
\begin{equation}
\begin{aligned}
 &\text{State encoder:}\quad z_t=\operatorname{enc}_s(\mathbf S_t),\\
 &\text{Sky encoder:}\quad (o_t,P_t)=\operatorname{enc}_i(\mathbf A_t),
\end{aligned}
\label{eq:stage1_forward}
\end{equation}
where $z_t\in\R^d$ represents the solar state over the numerical history $\mathbf S_t$, $o_t\in\R^d$ summarizes the cloud history, and $P_t$ contains patch cloud features.

Given these representations, the predictor maps the current history to the latent state of the future history $\mathbf S_{t+h}$:
\begin{equation}
  \text{Predictor:}\quad \hat z_{t+h}=\operatorname{pred}(z_t,o_t,P_t),
\label{eq:latent_transition}
\end{equation}
where predictor comprises $D$ residual blocks. In each block, the global cloud representation modulates causal state attention through adaptive LayerNorm (AdaLN), and the resulting state queries local cloud features:
\begin{equation}
\begin{aligned}
 h_t^{(k)}&=\operatorname{CausalAttn}\!\left( x_t^{(k-1)},
   \operatorname{AdaLN}(x_{\le t}^{(k-1)};o_{\le t})\right)_t,\\
 v_t^{(k)}&=\operatorname{CrossAttn}(Q=h_t^{(k)},K=P_t,V=P_t),\\
 x_t^{(k)}&=x_t^{(k-1)} + \operatorname{FFN}\!\left( x_t^{(k-1)}, h_t^{(k)}+v_t^{(k)} \right),\\
 \hat z_{t+h}&=\operatorname{MLP}(x_t^{(D)}),
\end{aligned}
 \label{eq:cloud_conditioned_update}
\end{equation}
where $k=1,\ldots,D$ indexes the blocks and $x_t^{(k)}$ denotes the predictor state initialized by $x_t^{(0)}=z_t$.
$h_t=h_t^{(D)}$ denotes the final state obtained by causal attention under global cloud conditioning.
$v_t=v_t^{(D)}$ denotes the state-conditioned local cloud representation retrieved from $P_t$, capturing cloud dynamics relevant to the subsequent time-series state transition.
Consequently, the predictor can model distinct latent transitions from similar current solar states under different cloud histories.

\subsection{Training Objective}
\label{sec:Training Objective}

\ACRONYM{} learns solar representations by coupling cloud evolution with subsequent solar-state transitions. Our training objective combines future latent prediction, an alignment loss, and a regularization loss:
\begin{equation}
 \mathcal L_{\mathrm I}=\mathcal L_{\mathrm{pred}}
 +\lambda_{\mathrm{sig}}\mathcal L_{\mathrm{SIGReg}}
 +\lambda_{\mathrm{align}}\mathcal L_{\mathrm{align}},
 \label{eq:total}
\end{equation}
where prediction and alignment couple the cloud features used for future solar transitions. SIGReg prevents collapse, while $\lambda_{\mathrm{sig}},\lambda_{\mathrm{align}}\geq0$ weight the auxiliary losses.

The prediction loss computes the error between the predicted future latent state and the future time-series embedding:
\begin{equation}
 \mathcal L_{\mathrm{pred}}\coloneqq\norm{\hat z_{t+h}-z_{t+h}}_2^2,
 \label{eq:prediction}
\end{equation}
where $z_{t+h}=\operatorname{enc}_s(\mathbf S_{t+h})$ is the target embedding.

Latent prediction alone admits a constant-state solution. Following LeJEPA and LeWM~\citep{balestriero2025lejepa,maes2026lewm}, we apply SIGReg to the observed solar-state embeddings.
\begin{equation}
 \mathcal L_{\mathrm{SIGReg}}
 =\E_{t,\omega}\!\left[\operatorname{EP}(Z_t\omega)\right].
 \label{eq:sigreg}
\end{equation}
where $Z_t$ stacks the $z_t$ from corresponding positions in sampled pretraining sequences, $\omega$ is a random unit direction, and the Epps--Pulley statistic $\operatorname{EP}$ measures the deviation of $Z_t\omega$ from $\mathcal N(0,1)$.

Similar cloud patterns paired with different solar-state histories can precede different future trajectories (Sec.~\ref{sec:motivation_alignment}). The alignment loss therefore relates the state-conditioned cloud evidence $v_t$ to the subsequent latent-state displacement $\Delta z_t$ through a cloud-to-transition similarity:
\begin{equation}
 C_{ij}=\operatorname{sim}(v_{t_i},\Delta z_{t_j}),
 \label{eq:alignment_views}
\end{equation}
where $\Delta z_t=z_{t+h}-z_t$ and $\operatorname{sim}$ is computed as a scaled cosine similarity between separately projected representations (Appendix~\ref{app:architecture}).

Cloud evolution can affect irradiance and power across successive prediction intervals, yielding related solar-state changes within a sequence. We therefore weight positive cloud--transition pairs by their temporal proximity, prioritizing the matched pair while preserving this continuity:
\begin{equation}
 A_{ij}=\mathbf1[i\sim j]\operatorname{sech}^2\!\left(
 \frac{t_i-t_j}{h\tau}\right),
 \label{eq:softtargets}
\end{equation}
where $i\sim j$ denotes membership in the same sequence and $\tau>0$ controls how quickly the weight decays with temporal separation. A theoretical analysis of temporal correspondence uncertainty and a protocol for evaluating bandwidth sensitivity are provided in Appendices~\ref{app:theory_alignment} and~\ref{app:temporal_bandwidth_sensitivity}.

The alignment loss thus encourages state-conditioned cloud evidence to identify subsequent solar-state changes:
\begin{equation}
 \mathcal L_{\mathrm{align}}
 =-\E\!\left[
 \sum_{i,j} A_{ij}
 \log\frac{e^{C_{ij}}}{\sum_k e^{C_{ik}}}
 \right],
 \label{eq:alignment}
\end{equation}

Thus, our objective supports effective future prediction by supervising the sky encoder along two complementary paths. The prediction loss backpropagates future state error through the predictor to the sky encoder. The alignment loss additionally compares the cloud motion features $v_t$ with the observed transitions $\Delta z_t$, encouraging the sky encoder to retain cloud dynamics predictive of subsequent solar state.

\subsection{Downstream forecasting}
\label{sec:latent_prediction}
To predict the solar measurement, we train a task-specific prober on the future latent state rolled out by \ACRONYM{} from the numerical and sky histories available at $t$:
\begin{equation}
 \begin{aligned}
 \text{\ACRONYM{}:}\quad
 &\hat z_{t+h}=\operatorname{pred}(\operatorname{enc}_s(\mathbf S_t), \operatorname{enc}_i(\mathbf A_t)),\\
 \text{Task prober:}\quad
 &\hat y_{t+h\mid t}=\operatorname{dec}(\hat z_{t+h}).
 \end{aligned}
 \label{eq:probe}
\end{equation}
With the encoders and predictor frozen, the prober realizes $\mathcal F_h$, and its parameters are fitted to targets by minimizing:
\begin{equation}
\mathcal L_{\mathrm{task}}
=\E_t\!\left[(\hat y_{t+h\mid t}-y_{t+h})^2\right],
\label{eq:probe_objective}
\end{equation}
Separate probes under full-modality, missing-input, and cross-site settings assess the predictive utility, robustness, and transferability of representations learned by \ACRONYM{}.

\section{Experiments}\label{sec:Experiments}

\begin{table*}[!t]
  \centering
  \ResultTableStyle
  \setlength{\tabcolsep}{2pt}
  \renewcommand{\arraystretch}{1.12}
  \caption{\textbf{Overview of the solar forecasting benchmarks.}}
  \label{tab:benchmark_datasets}
  \vspace{-3mm}
  \begin{tabular*}{\textwidth}{@{\extracolsep{\fill}}llc>{\raggedright\arraybackslash}m{0.28\textwidth}cc@{}}
    \toprule
    \textbf{Dataset}
      & \textbf{Location}
      & \textbf{Period}
      & \textbf{Variables}
      & \textbf{Resolution}
      & \shortstack{\textbf{Split(\%)} \textbf{Train/Val/Test}} \\
    \midrule
    Folsom
      & $38.642^\circ$N / $121.148^\circ$W
      & 2014--2016
      & Sky images, GHI, weather forecasts
      & 1 min & $53.69/12.12/34.19$ \\
    SKIPP'D
      & $37.427^\circ$N / $122.174^\circ$W
      & 2017--2019
      & Sky images, PV power
      & 1 min & $94.94/0.96/4.10$ \\
    SIRTA
      & $48.713^\circ$N / $2.208^\circ$E
      & 2017--2019
      & Sky images, GHI, meteorology
      & 2 min & $79.72/9.52/10.76$ \\
    \bottomrule
  \end{tabular*}
  \vspace{-5mm}
\end{table*}

\subsection{Benchmark}
\label{sec:benchmark}

We evaluate \ACRONYM{} on Folsom~\citep{pedro2019dataset}, SKIPP'D~\citep{nie2023skippd}, and SIRTA~\citep{haeffelin2005sirta,paletta2021benchmarking}, which pair ground-based sky images with synchronized numerical observations, with dataset characteristics and splits summarized in Table~\ref{tab:benchmark_datasets}. We use the corresponding solar measurements as prediction targets. Across all three datasets, we use preprocessed 1-min sequences with a 15-min history and a 15-min prediction horizon, following the protocols detailed in Appendix~\ref{app:dataset_splits}.

\subsection{Baseline Methods}
We compare \ACRONYM{} against four groups of methods to cover different information utilization paradigms.
\textbf{Solar Forecasting:} We include Persistence as a reference and SUNSET~\cite{sun2019sunset} for end-to-end forecasting from multimodal histories.
\textbf{Pretrained Models:} We evaluate DINO~\cite{caron2021dino} and TimesFM~\cite{das2024timesfm} as pretrained visual and time series baselines, respectively.
\textbf{Generative SSL and Multimodal Fusion:} We include SkyGPT~\cite{nie2024skygpt} for forecasting through future sky generation, FuseMoE~\cite{han2024fusemoe} for fusion under incomplete observations, and MAE~\cite{he2022mae} for visual pretraining through masked image reconstruction.
\textbf{Contrastive and Predictive Representation Learning:} We compare SupCon~\cite{khosla2020supcon}, SoftCLT~\cite{lee2024softclt}, WorldTS~\cite{zhu2026worldts}, and CoMM~\cite{dufumier2025comm}, covering supervised contrastive learning, soft temporal assignments, latent-state prediction, and contrast between augmented multimodal representations.
For fair comparison, all methods follow the same data splits and forecasting protocols, as detailed in Appendix~\ref{sec:baseline_adaptations}.

\subsection{Experimental Setup}
We evaluate full-modality forecasting, missing-input robustness, and cross-site transfer. Self-supervised pretraining on the datasets uses only the training split of each included site. For \ACRONYM{}, we freeze the encoders and predictor and fit forecasting probes using the training labels permitted in each setting. Baselines retain their respective pretraining or supervised forecasting objectives; DINO and TimesFM use released pretrained weights. Missing-input evaluation masks numerical histories (T), sky-image histories (I), or both (T\&I) at rates of 20\%, 40\%, 60\%, and 80\% under random, contiguous-block, and persistent-outage patterns. Cross-site evaluation excludes the target site from source training and compares frozen representations learned under the respective source objectives. Forecasting heads share the same architecture and capacity and receive the same numerical history. Zero-shot keeps the source-trained head fixed; target adaptation updates only this head using the target support budgets listed in Table~\ref{tab:main_transfer}. Implementation details and the transfer protocol are in Appendices~\ref{sec:train} and~\ref{app:cross_site_transfer_protocol}.

\subsection{Main Results}

\paragraph{Full-modality forecasting.}
We evaluate the solar forecasting performance of \ACRONYM{} representations by freezing the pretrained encoders and latent predictor and training only the forecasting probe. As shown in Table~\ref{tab:main_results}, \ACRONYM{} achieves the highest forecasting accuracy across all three benchmarks, with RMSE reductions of 5.20\%, 3.97\%, and 0.55\% over the strongest baselines. Additional forecasting cases covering rapid ramp events are reported in Appendix~\ref{sec:visualization_results}.

\begin{table*}[t]
  \centering
  \ResultTableStyle
  \renewcommand{\arraystretch}{0.88}
  \setlength{\aboverulesep}{0.3ex}
  \setlength{\belowrulesep}{0.45ex}
  \caption{\textbf{Full-modality forecasting.} RMSE and MAE ($\downarrow$; mean $\pm$ sample standard deviation) in native units. Best and second-best means are in \textbf{bold} and \underline{underlined}.}
  \label{tab:main_results}
  \vspace{-2.5mm}
  \begin{tabular*}{\textwidth}{@{\extracolsep{\fill}}lrr@{\hspace{9pt}}rr@{\hspace{9pt}}rr@{}}
    \toprule
    \multirow{2}{*}{\textbf{Method}}
      & \multicolumn{2}{c}{\textbf{Folsom}}
      & \multicolumn{2}{c}{\textbf{SKIPP'D}}
      & \multicolumn{2}{c}{\textbf{SIRTA}} \\
    \cmidrule(lr){2-3}\cmidrule(lr){4-5}\cmidrule(lr){6-7}
      & RMSE $\downarrow$ & MAE $\downarrow$
      & RMSE $\downarrow$ & MAE $\downarrow$
      & RMSE $\downarrow$ & MAE $\downarrow$ \\
    \midrule
    Persistence & \ResultStat{90.67}{0.00} & \ResultStat{51.57}{0.00} & \ResultStat{3.71}{0.00} & \ResultStat{2.12}{0.00} & \ResultStat{138.71}{0.00} & \ResultStat{72.19}{0.00} \\
    DINO~\citep{caron2021dino} & \ResultStat{126.35}{0.93} & \ResultStat{104.34}{0.80} & \ResultStat{3.64}{0.09} & \ResultStat{2.80}{0.11} & \ResultStat{123.95}{1.14} & \ResultStat{91.79}{2.73} \\
    TimesFM~\citep{das2024timesfm} & \ResultStat{86.71}{0.00} & \ResultStat{43.94}{0.00} & \ResultStat{3.57}{0.00} & \ResultStat{1.91}{0.00} & \ResultStat{135.38}{0.00} & \ResultStat{70.97}{0.00} \\
    SUNSET~\citep{sun2019sunset} & \ResultStat{90.49}{2.14} & \ResultStat{46.49}{2.99} & \ResultStat{\underline{3.02}}{0.17} & \ResultStat{1.71}{0.16} & \ResultStat{131.17}{1.72} & \ResultStat{88.77}{0.99} \\
    SkyGPT~\citep{nie2024skygpt} & \ResultStat{106.91}{9.72} & \ResultStat{77.09}{5.63} & \ResultStat{3.86}{0.62} & \ResultStat{2.78}{0.48} & \ResultStat{165.58}{7.56} & \ResultStat{123.99}{6.84} \\
    FuseMoE~\citep{han2024fusemoe} & \ResultStat{106.67}{15.87} & \ResultStat{67.05}{10.90} & \ResultStat{3.18}{0.06} & \ResultStat{1.78}{0.05} & \ResultStat{120.07}{2.10} & \ResultStat{70.05}{1.76} \\
    MAE~\citep{he2022mae} & \ResultStat{101.35}{5.95} & \ResultStat{72.34}{5.51} & \ResultStat{3.51}{0.10} & \ResultStat{2.43}{0.19} & \ResultStat{121.99}{16.80} & \ResultStat{81.54}{18.07} \\
    SupCon~\citep{khosla2020supcon} & \ResultStat{74.37}{1.61} & \ResultStat{40.94}{0.83} & \ResultStat{3.05}{0.01} & \ResultStat{\underline{1.65}}{0.05} & \ResultStat{\underline{107.27}}{0.91} & \ResultStat{61.34}{2.01} \\
    SoftCLT~\citep{lee2024softclt} & \ResultStat{\underline{73.87}}{1.88} & \ResultStat{\underline{38.22}}{0.91} & \ResultStat{3.14}{0.04} & \ResultStat{1.75}{0.08} & \ResultStat{110.96}{0.57} & \ResultStat{65.41}{1.13} \\
    WorldTS~\citep{zhu2026worldts} & \ResultStat{85.31}{3.75} & \ResultStat{56.28}{3.98} & \ResultStat{3.30}{0.09} & \ResultStat{2.06}{0.05} & \ResultStat{107.83}{1.64} & \ResultStat{\underline{61.20}}{1.90} \\
    CoMM~\citep{dufumier2025comm} & \ResultStat{78.61}{0.74} & \ResultStat{45.98}{2.16} & \ResultStat{3.10}{0.04} & \ResultStat{1.76}{0.04} & \ResultStat{115.31}{0.52} & \ResultStat{71.33}{1.25} \\
    \textbf{\ACRONYM{}}
                  & \ResultStat{\textbf{70.03}}{0.17} & \ResultStat{\textbf{34.25}}{0.93}
                  & \ResultStat{\textbf{2.90}}{0.02} & \ResultStat{\textbf{1.52}}{0.05}
                  & \ResultStat{\textbf{106.68}}{0.23} & \ResultStat{\textbf{60.43}}{0.18} \\
    \bottomrule
  \end{tabular*}
\end{table*}

\begin{figure*}[htbp]
  \centering
  \vspace{-4mm}
  \includegraphics[width=\textwidth,pagebox=cropbox]{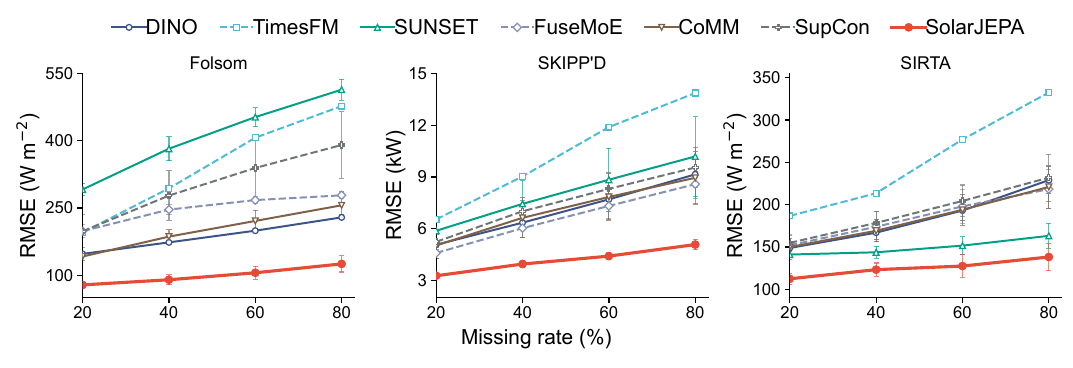}
  \vspace{-9mm}
  \caption{\textbf{Missing-input forecasting.} Points show RMSE averaged equally over available missing-pattern and input-modality scenarios.}
  \label{fig:miss}
  \vspace{-5mm}
\end{figure*}

\paragraph{Missing-input forecasting.}
We evaluate the robustness of \ACRONYM{} representations when numerical histories, sky-image histories, or both are partially missing. We apply random, block, and persistent masks at rates of 20--80\% and average RMSE equally over the available scenarios. As shown in Fig.~\ref{fig:miss}, \ACRONYM{} achieves the lowest aggregate RMSE at every tested missing rate. These results support the predictive utility of the learned representations under substantial input loss.

\paragraph{Cross-site transfer.}
We evaluate whether \ACRONYM{} learns cloud-driven transitions that generalize across sites. We first train models on source-domain data and then adapt only the forecasting head using the permitted target-domain samples. As shown in Table~\ref{tab:main_transfer}, \ACRONYM{} shows modest zero-shot transfer, yet ranks first in all four directions with 30 days and among the top2 with 200 days. These results support cross-site reuse of the learned cloud-driven transition representations through target-site head adaptation.

\begin{table*}[t]
  \centering
  \ResultTableStyle
  \setlength{\tabcolsep}{1.5pt}
  \renewcommand{\arraystretch}{0.95}
  \caption{\textbf{Cross-site transfer.} Target-site RMSE ($\downarrow$; mean $\pm$ sample standard deviation) in native units. Days denote labeled target-training days for head adaptation (0: zero-shot); ``+'' combines source sites. Best and second-best means are in \textbf{bold} and \underline{underlined}.}
  \label{tab:main_transfer}
  \vspace{-2.5mm}
  \begin{tabular*}{\textwidth}{@{\extracolsep{\fill}}lcccccccc@{}}
    \toprule
    \textbf{Source $\rightarrow$ Target} & \textbf{Days} & \textbf{FuseMoE} & \textbf{MAE} & \textbf{SupCon} & \textbf{SoftCLT} & \textbf{WorldTS} & \textbf{CoMM} & \textbf{\ACRONYM{}} \\
    \midrule
    \multirow{3}{*}{\shortstack[l]{SIRTA$\rightarrow$ Folsom}} & 0 & \ResultStat{436.86}{14.73} & \ResultStat{386.69}{23.53} & \ResultStat{290.79}{24.47} & \ResultStat{252.82}{43.84} & \ResultStat{277.56}{42.04} & \ResultStat{\textbf{185.92}}{28.09} & \ResultStat{\underline{193.41}}{4.07} \\
     & 30 & \ResultStat{81.35}{2.32} & \ResultStat{97.44}{6.04} & \ResultStat{\underline{75.21}}{0.76} & \ResultStat{75.33}{0.11} & \ResultStat{77.82}{1.05} & \ResultStat{75.89}{1.04} & \ResultStat{\textbf{75.08}}{0.40} \\
     & 200 & \ResultStat{77.52}{0.42} & \ResultStat{82.99}{3.60} & \ResultStat{74.54}{0.85} & \ResultStat{74.21}{0.57} & \ResultStat{75.60}{0.37} & \ResultStat{\underline{73.61}}{0.36} & \ResultStat{\textbf{73.20}}{0.60} \\
    \midrule
    \multirow{3}{*}{\shortstack[l]{Folsom$\rightarrow$ SIRTA}} & 0 & \ResultStat{247.54}{71.98} & \ResultStat{291.48}{38.04} & \ResultStat{\textbf{127.20}}{3.51} & \ResultStat{146.05}{13.98} & \ResultStat{\underline{131.64}}{5.86} & \ResultStat{134.02}{5.40} & \ResultStat{146.32}{7.57} \\
     & 30 & \ResultStat{130.48}{11.49} & \ResultStat{147.18}{5.53} & \ResultStat{118.03}{0.93} & \ResultStat{\underline{117.22}}{1.92} & \ResultStat{120.85}{2.88} & \ResultStat{122.64}{1.91} & \ResultStat{\textbf{115.00}}{3.13} \\
     & 200 & \ResultStat{123.45}{0.71} & \ResultStat{125.05}{3.92} & \ResultStat{\underline{112.00}}{0.51} & \ResultStat{113.22}{1.01} & \ResultStat{114.89}{0.59} & \ResultStat{118.43}{0.39} & \ResultStat{\textbf{111.62}}{1.06} \\
    \midrule
    \multirow{3}{*}{\shortstack[l]{Folsom + SIRTA\\$\rightarrow$ SKIPP\textquotesingle D}} & 0 & \ResultStat{6.58}{0.98} & \ResultStat{11.69}{2.52} & \ResultStat{4.68}{0.61} & \ResultStat{8.32}{2.14} & \ResultStat{7.55}{0.56} & \ResultStat{\textbf{3.72}}{0.21} & \ResultStat{\underline{4.41}}{0.31} \\
     & 30 & \ResultStat{3.61}{0.07} & \ResultStat{4.25}{0.11} & \ResultStat{3.21}{0.12} & \ResultStat{3.33}{0.06} & \ResultStat{3.41}{0.10} & \ResultStat{\underline{3.21}}{0.03} & \ResultStat{\textbf{3.19}}{0.10} \\
     & 200 & \ResultStat{3.46}{0.02} & \ResultStat{3.44}{0.08} & \ResultStat{\underline{3.11}}{0.07} & \ResultStat{3.27}{0.10} & \ResultStat{3.16}{0.02} & \ResultStat{3.12}{0.01} & \ResultStat{\textbf{3.06}}{0.04} \\
    \midrule
    \multirow{3}{*}{\shortstack[l]{Folsom + SKIPP\textquotesingle D\\$\rightarrow$ SIRTA}} & 0 & \ResultStat{239.26}{19.13} & \ResultStat{195.31}{5.88} & \ResultStat{133.90}{3.74} & \ResultStat{139.19}{6.44} & \ResultStat{156.96}{17.56} & \ResultStat{\underline{129.40}}{0.37} & \ResultStat{\textbf{126.19}}{4.23} \\
     & 30 & \ResultStat{123.28}{0.99} & \ResultStat{119.60}{2.74} & \ResultStat{116.66}{0.72} & \ResultStat{\underline{116.26}}{0.96} & \ResultStat{118.41}{1.49} & \ResultStat{118.54}{0.41} & \ResultStat{\textbf{115.18}}{1.12} \\
     & 200 & \ResultStat{121.41}{1.44}  & \ResultStat{\textbf{110.70}}{1.70}  & \ResultStat{113.73}{1.46}  & \ResultStat{111.87}{0.47}  & \ResultStat{113.61}{3.53}  & \ResultStat{112.53}{0.77}  & \ResultStat{\underline{111.45}}{2.01}  \\
    \bottomrule
  \end{tabular*}
  \vspace{-2mm}
\end{table*}

\subsection{Ablation Studies}

\paragraph{Future state prediction and supervision.}
We evaluate the effectiveness of future state prediction and cloud transition alignment for solar forecasting across different representations and supervision configurations (Table~\ref{tab:ablation_objectives}). Predicted future states reduce RMSE over current states by 10.30\%, 14.71\%, and 12.99\% on Folsom, SKIPP'D, and SIRTA, respectively, while outperforming visual readouts in both metrics. \ACRONYM{} achieves higher forecasting accuracy than variants without future state prediction or cloud transition alignment. These findings suggest that coupling cloud evolution with the current solar state helps the model capture the predictive influence of cloud motions on subsequent solar-state changes. Additional encoder ablations are reported in Appendix~\ref{sec:ablation_encoder}.

\begin{table*}[t]
  \centering
  \ResultTableStyle
  \caption{\textbf{Future-state prediction and supervision.} RMSE and MAE (mean $\pm$ sample standard deviation) in native units. Best and second-best means are in \textbf{bold} and \underline{underlined}, ranked separately for representation and supervision comparisons.}
  \label{tab:ablation_objectives}
  \vspace{-2.5mm}
  \begin{tabular*}{\textwidth}{@{\extracolsep{\fill}}lrr@{\hspace{8pt}}rr@{\hspace{8pt}}rr@{}}
    \toprule
    \multirow{2}{*}{\textbf{Configuration}}
      & \multicolumn{2}{c}{\textbf{Folsom}}
      & \multicolumn{2}{c}{\textbf{SKIPP'D}}
      & \multicolumn{2}{c}{\textbf{SIRTA}} \\
    \cmidrule(lr){2-3}\cmidrule(lr){4-5}\cmidrule(lr){6-7}
      & RMSE $\downarrow$ & MAE $\downarrow$
      & RMSE $\downarrow$ & MAE $\downarrow$
      & RMSE $\downarrow$ & MAE $\downarrow$ \\
    \midrule
    Current state $z_t$
    & \ResultStat{78.07}{0.39} & \ResultStat{\underline{40.99}}{1.62} & \ResultStat{3.40}{0.00} & \ResultStat{2.18}{0.02} & \ResultStat{122.60}{0.27} & \ResultStat{73.97}{0.32} \\
    Visual readout $v_t$
    & \ResultStat{\underline{77.21}}{1.38} & \ResultStat{46.19}{2.57} & \ResultStat{\underline{3.04}}{0.01} & \ResultStat{\underline{1.71}}{0.02} & \ResultStat{\underline{109.67}}{0.95} & \ResultStat{\underline{65.63}}{1.07} \\
    Predicted future state $\hat z_{t+h}$ (\ACRONYM{})
    & \ResultStat{\textbf{70.03}}{0.17} & \ResultStat{\textbf{34.25}}{0.93} & \ResultStat{\textbf{2.90}}{0.02} & \ResultStat{\textbf{1.52}}{0.05} & \ResultStat{\textbf{106.68}}{0.23} & \ResultStat{\textbf{60.43}}{0.18} \\
    Prediction only
    & \ResultStat{\underline{71.32}}{0.88} & \ResultStat{\underline{35.55}}{0.63} & \ResultStat{3.05}{0.10} & \ResultStat{\underline{1.61}}{0.02} & \ResultStat{\underline{107.21}}{0.55} & \ResultStat{\underline{61.05}}{0.59} \\
    Alignment only
    & \ResultStat{72.21}{0.22} & \ResultStat{37.23}{0.25} & \ResultStat{\underline{3.04}}{0.03} & \ResultStat{1.62}{0.02} & \ResultStat{111.42}{1.50} & \ResultStat{65.99}{1.49} \\
    \bottomrule
  \end{tabular*}
  \vspace{-3mm}
\end{table*}

\paragraph{Alignment views and pairs.}
We evaluate the effectiveness of cloud transition alignment across different visual representations (Table~\ref{tab:ablation_alignment_targets}). Aligning visual patches with either \(z_{t+h}\) or \(\Delta z_t\) consistently outperforms alignment with the current state \(z_t\) across all three benchmarks, highlighting the benefits of incorporating future solar response information into visual representations. Furthermore, Patch–Delta consistently outperforms Global–Delta in both metrics, demonstrating the value of fine-grained cloud information for predicting solar state changes.

\begin{table*}[t]
  \centering
  \ResultTableStyle
  \caption{\textbf{Alignment targets and visual cues.} RMSE and MAE (mean $\pm$ sample standard deviation) in native units. Best and second-best means among the six aligned variants are in \textbf{bold} and \underline{underlined}.}
  \label{tab:ablation_alignment_targets}
  \vspace{-2.5mm}
  \begin{tabular*}{\textwidth}{@{\extracolsep{\fill}}lrr@{\hspace{8pt}}rr@{\hspace{8pt}}rr@{}}
    \toprule
    \multirow{2}{*}{\textbf{Alignment pair}}
      & \multicolumn{2}{c}{\textbf{Folsom}}
      & \multicolumn{2}{c}{\textbf{SKIPP'D}}
      & \multicolumn{2}{c}{\textbf{SIRTA}} \\
    \cmidrule(lr){2-3}\cmidrule(lr){4-5}\cmidrule(lr){6-7}
      & RMSE $\downarrow$ & MAE $\downarrow$
      & RMSE $\downarrow$ & MAE $\downarrow$
      & RMSE $\downarrow$ & MAE $\downarrow$ \\
    \midrule
    Global $o_t$--Current $z_t$ & \ResultStat{\underline{70.76}}{0.21} & \ResultStat{34.71}{0.25} & \ResultStat{3.00}{0.07} & \ResultStat{1.56}{0.02} & \ResultStat{\underline{107.06}}{0.14} & \ResultStat{61.09}{0.84} \\
    Global $o_t$--Next $z_{t+h}$ & \ResultStat{70.98}{1.20} & \ResultStat{34.96}{0.71} & \ResultStat{3.01}{0.06} & \ResultStat{1.56}{0.03} & \ResultStat{107.16}{0.50} & \ResultStat{61.39}{0.37} \\
    Global $o_t$--Delta $\Delta z_t$ & \ResultStat{71.13}{0.33} & \ResultStat{35.06}{0.33} & \ResultStat{2.97}{0.05} & \ResultStat{1.57}{0.01} & \ResultStat{107.17}{0.87} & \ResultStat{60.80}{0.96} \\
    Patch $v_t$--Current $z_t$ & \ResultStat{71.50}{0.51} & \ResultStat{34.62}{1.07} & \ResultStat{\underline{2.94}}{0.01} & \ResultStat{\underline{1.55}}{0.01} & \ResultStat{107.17}{0.56} & \ResultStat{\textbf{60.39}}{0.85} \\
    Patch $v_t$--Next $z_{t+h}$ & \ResultStat{71.20}{0.10} & \ResultStat{\underline{34.30}}{0.30} & \ResultStat{3.02}{0.15} & \ResultStat{1.58}{0.04} & \ResultStat{107.24}{0.89} & \ResultStat{\underline{60.43}}{0.64} \\
    Patch $v_t$--Delta $\Delta z_t$ (\ACRONYM{})   & \ResultStat{\textbf{70.03}}{0.17} & \ResultStat{\textbf{34.25}}{0.93} & \ResultStat{\textbf{2.90}}{0.02} & \ResultStat{\textbf{1.52}}{0.05} & \ResultStat{\textbf{106.68}}{0.23} & \ResultStat{\underline{60.43}}{0.18} \\
    \bottomrule
  \end{tabular*}
  \vspace{-3mm}
\end{table*}

\begin{figure}[ht]
  \centering
  \includegraphics[width=\columnwidth]{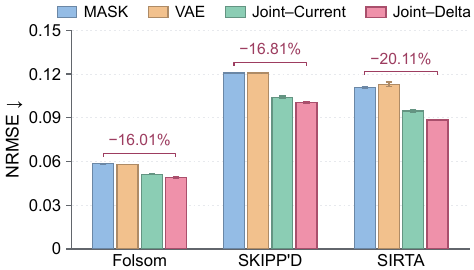}
  \vspace{-6mm}
  \caption{\textbf{Predictive information in frozen visual representations.} Brackets indicate Joint--Delta's reduction relative to MASK.}
  \label{fig:ablation_visual_probe}
\end{figure}

\begin{figure}[ht]
  \centering
  \includegraphics[width=\columnwidth]{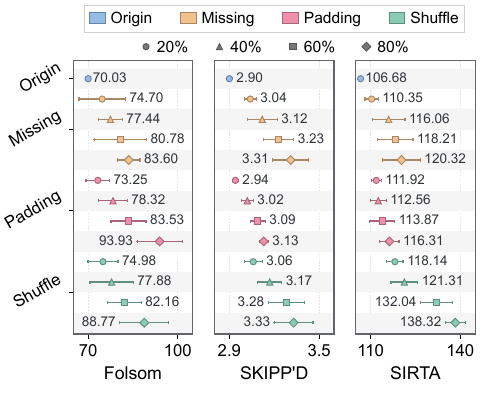}
  \vspace{-8mm}
  \caption{\textbf{Causal intervention.} Padding fills selected positions with neighboring frames, Missing removes cloud observations, and Shuffle disrupts their temporal order while preserving all images.}
  \label{fig:ablation_visual_history}
  \vspace{-6mm}
\end{figure}

\paragraph{Predictive information in visual representations.}
We evaluate whether joint supervision learns predictive cloud information and whether this information is used to infer future solar states. With identical linear probes on frozen sky representations, \ACRONYM{} predicts GHI/PV changes more accurately than MASK and VAE, reducing NRMSE by over 16\% relative to MASK and 3.57--6.53\% relative to Joint--Current (Fig.~\ref{fig:ablation_visual_probe}). We then test the predictive use of this information by perturbing visual histories at inference (Fig.~\ref{fig:ablation_visual_history}). Averaged across three benchmarks, relative RMSE increases with the severity of temporal disruption: 9.67\% for Padding, 10.48\% for Missing, and 15.25\% for Shuffle. The largest degradation under Shuffle highlights the importance of temporal order in capturing cloud evolution and subsequent solar responses. Together, these complementary results suggest that joint supervision helps \ACRONYM{} retain predictive cloud dynamics and use them to condition solar-state transitions.

\paragraph{Temporal alignment correspondence.}
We evaluate whether temporally weighted alignment alleviates supervision noise caused by variable delays between cloud evolution and subsequent solar changes. \ACRONYM{} achieves the highest forecasting accuracy among the five objectives across all three benchmarks (Table~\ref{tab:ablation_alignment_losses}), supporting local temporal continuity as a useful prior for learning cloud transitions under uncertain temporal correspondence.

\begin{table*}[t]
  \centering
  \ResultTableStyle
  \caption{\textbf{Alignment objective comparison.} RMSE and MAE (mean $\pm$ sample standard deviation) in native units. Best and second-best means are in \textbf{bold} and \underline{underlined}.}
  \label{tab:ablation_alignment_losses}
  \vspace{-2.5mm}
  \begin{tabular*}{\textwidth}{@{\extracolsep{\fill}}lrr@{\hspace{8pt}}rr@{\hspace{8pt}}rr@{}}
    \toprule
    \multirow{2}{*}{\textbf{Alignment objective}}
      & \multicolumn{2}{c}{\textbf{Folsom}}
      & \multicolumn{2}{c}{\textbf{SKIPP'D}}
      & \multicolumn{2}{c}{\textbf{SIRTA}} \\
    \cmidrule(lr){2-3}\cmidrule(lr){4-5}\cmidrule(lr){6-7}
      & RMSE $\downarrow$ & MAE $\downarrow$
      & RMSE $\downarrow$ & MAE $\downarrow$
      & RMSE $\downarrow$ & MAE $\downarrow$ \\
    \midrule
    MIL-NCE~\citep{miech2020milnce}
    & \ResultStat{71.55}{0.26} & \ResultStat{35.65}{0.81} & \ResultStat{3.24}{0.20} & \ResultStat{1.61}{0.04} & \ResultStat{107.97}{0.82} & \ResultStat{61.66}{0.40} \\
    Hierarchical contrastive~\citep{yue2022ts2vec}
    & \ResultStat{71.29}{0.29} & \ResultStat{\underline{35.12}}{0.27} & \ResultStat{2.97}{0.05} & \ResultStat{1.56}{0.03} & \ResultStat{108.07}{0.17} & \ResultStat{61.29}{0.29} \\
    Window MSE~\citep{bardes2022vicreg}
    & \ResultStat{\underline{70.76}}{0.59} & \ResultStat{35.26}{1.12} & \ResultStat{2.97}{0.08} & \ResultStat{1.57}{0.03} & \ResultStat{107.60}{1.22} & \ResultStat{61.15}{1.05} \\
    Timestamp-wise InfoNCE~\citep{oord2018cpc}
    & \ResultStat{71.52}{0.70} & \ResultStat{36.55}{1.41} & \ResultStat{\underline{2.94}}{0.08} & \ResultStat{\underline{1.53}}{0.04} & \ResultStat{\underline{107.40}}{1.42} & \ResultStat{\underline{60.67}}{0.98} \\
    Temporal weighting (\ACRONYM{}) & \ResultStat{\textbf{70.03}}{0.17} & \ResultStat{\textbf{34.25}}{0.93} & \ResultStat{\textbf{2.90}}{0.02} & \ResultStat{\textbf{1.52}}{0.05} & \ResultStat{\textbf{106.68}}{0.23} & \ResultStat{\textbf{60.43}}{0.18} \\
    \bottomrule
  \end{tabular*}
\end{table*}

\section{Related Work}
\label{sec:related}

\paragraph{Sky-image solar prediction.}
Sky-image forecasting uses cloud appearance and motion to anticipate solar variability.
SkyGPT~\citep{nie2024skygpt} generates diverse future sky sequences for probabilistic power forecasting, while PV-MM-Diffusion~\citep{huang2026pvmmdiffusion} jointly generates sky images and power trajectories via coupled diffusion.
Sky-BiMamba~\citep{zhang2026skybimamba} integrates temporal cross-modal attention, bidirectional sequence modeling, and gated fusion.
\citet{fang2026physics} use cloud dynamics to guide spatial attention, with prototypical alignment improving robustness to modality-specific noise.
These methods focus on forecasting outputs, leaving the predictive relevance of intermediate visual representations less explicit.

\paragraph{Predictive representation learning.}
Visual SSL learns transferable features through self-distillation in DINOv2~\citep{oquab2023dinov2} and masked reconstruction of temporal or multispectral satellite imagery in SatMAE~\citep{cong2022satmae}.
V-JEPA~\citep{bardes2024vjepa} predicts masked video features to learn spatiotemporal representations from unlabeled video without pixel reconstruction.
For controlled dynamics, DINO-WM~\citep{zhou2025dinowm} predicts future patch features conditioned on actions, while TACO~\citep{zheng2023taco} uses contrastive learning to relate current states and action sequences to future states, yielding control-relevant representations.
WorldTS~\citep{zhu2026worldts} predicts future latent states conditioned on multimodal covariates, then freezes the learned dynamics to train an observation decoder.
Their transfer to solar forecasting depends on whether the learned visual features encode subsequent irradiance or power changes.

\paragraph{Multimodal alignment.}
CMC and CLIP contrast paired modalities to learn shared representations~\citep{tian2020cmc,radford2021clip}.
FactorCL~\citep{liang2023factorcl} separates shared and modality-specific information, whereas CoMM~\citep{dufumier2025comm} aligns augmented multimodal representations to capture shared, unique, and synergistic information.
In temporal representation learning, SoftCLT~\citep{lee2024softclt} uses soft assignments based on instance similarity and timestamp proximity.
Together, these studies address information retention and temporal continuity.
A remaining challenge in solar forecasting is relating cloud dynamics to subsequent solar-state changes when cloud--response delays vary.

\section{Conclusion}
This work demonstrates the value of subsequent changes in solar states as supervision for predictive cloud representations. \ACRONYM{} couples latent prediction conditioned on cloud observations with alignment between cloud representations and state transitions, using temporal weighting to accommodate uncertain correspondence. Experiments on three benchmarks show that the frozen representations improve forecasting accuracy, retain predictive utility under partial input loss, and support reuse across sites through head adaptation with limited target supervision. Visual probes and objective ablations support joint prediction and transition supervision as complementary learning signals. Learning more predictive cloud representations using data from multiple sites remains a challenge. Future work will investigate scaling laws across data volume, site diversity, and model capacity to guide the learning of more stable and generalizable causal representations of solar dynamics driven by cloud evolution.

\section*{LLM Usage Statement}
LLMs were used to assist with language editing, figure preparation, and manuscript formatting. All AI-assisted content was reviewed and verified by the authors.
{\small
\bibliographystyle{ieeenat_fullname_unsrt}
\bibliography{paper}
}

\clearpage
\appendix
\onecolumn
\renewcommand{\thetable}{S\arabic{table}}
\renewcommand{\thefigure}{S\arabic{figure}}
\renewcommand{\theequation}{S\arabic{equation}}
\renewcommand{\thealgorithm}{S\arabic{algorithm}}
\setcounter{table}{0}
\setcounter{figure}{0}
\setcounter{equation}{0}
\setcounter{algorithm}{0}
\renewcommand{\theHequation}{appendix.\arabic{equation}}
\renewcommand{\theHtable}{appendix.\arabic{table}}
\renewcommand{\theHfigure}{appendix.\arabic{figure}}
\renewcommand{\theHalgorithm}{appendix.\arabic{algorithm}}
\begin{center}
{\Large\bfseries Appendix\par}
\end{center}
\section{Implementation and Computational Details}
\label{sec:runtime}

\subsection{Model Inputs and Interfaces}
\label{app:architecture}

\paragraph{Variable availability.}
The numerical history uses a common channel layout across datasets, with a solar-measurement channel and slots for the available meteorological observations and weather forecasts. Folsom provides GHI and weather forecasts, SKIPP'D provides PV power, and SIRTA provides GHI and meteorological observations (Table~\ref{tab:benchmark_datasets}). All available variables enter the state encoder; a variable absent from a dataset occupies a masked slot in the common layout. The solar channel contains that site's GHI or PV measurement. Forecast covariates are restricted to forecasts issued no later than the prediction origin. This dataset-level availability mask is distinct from the observation masks introduced during missing-input evaluation: an unavailable variable is absent throughout the dataset, whereas an observation mask removes selected values from an otherwise available channel.

\paragraph{Prediction and alignment interfaces.}
The numerical encoder maps $\mathbf S_t$ to $z_t$, and the sky encoder maps $\mathbf A_t$ to global context $o_t$ and patch features $P_t$. The predictor uses $(z_t,o_t,P_t)$ to produce $\hat z_{t+h}$; its final cross-attention readout is $v_t$. The downstream forecasting head receives only $\hat z_{t+h}$, as in Eq.~\eqref{eq:probe}. Numerical history therefore influences the forecast through the state encoder and latent predictor. The future numerical window $\mathbf S_{t+h}$ supplies the pretraining target $z_{t+h}$ and is unavailable to the forecasting input pathway.

For alignment, separate projection heads $\phi_v$ and $\phi_\Delta$ map $v_t$ and $\Delta z_t=z_{t+h}-z_t$ to a common feature space. Their scaled cosine similarity is
\begin{equation}
 C_{ij}=\beta\,
 \frac{\phi_v(v_{t_i})^\top\phi_\Delta(\Delta z_{t_j})}
 {\lVert\phi_v(v_{t_i})\rVert_2\,
  \lVert\phi_\Delta(\Delta z_{t_j})\rVert_2},
 \qquad \beta>0.
 \label{eq:appendix_alignment_similarity}
\end{equation}
Feature normalization in this similarity does not normalize the temporal weights $A_{ij}$. The alignment loss retains the cloud-to-transition direction and the unnormalized temporal weights in Eqs.~\eqref{eq:softtargets}--\eqref{eq:alignment}.

\paragraph{Dataset-scale normalization.}
Each numerical channel is scaled by a fixed reference value in its native physical units. Reference scales are specified from standard physical reference values or published equipment ratings, independently of the training, validation, and test observations. For dataset $d$ and channel $c$, let $s^{\mathrm{ref}}_{d,c}>0$ denote this reference scale. The scaling and target-unit recovery are
\begin{equation}
 \widetilde x_{d,c}=\frac{x_{d,c}}{s^{\mathrm{ref}}_{d,c}},
 \qquad
 \hat y_{d}=s^{\mathrm{ref}}_{d,y}\widehat{\widetilde y}_{d}.
 \label{eq:appendix_normalization}
\end{equation}
For SKIPP'D, the PV-power reference is the array's rated capacity of $30.1\,\mathrm{kW}$-DC~\citep{nie2023skippd}. For Folsom and SIRTA, GHI uses the same fixed irradiance reference of $1366\,\mathrm{W\,m^{-2}}$. Other numerical channels use fixed reference values appropriate to their physical units. This physical reference scaling brings numerical measurements to a comparable range (typically around 0–1) across sites, enabling joint training and zero-/few-shot evaluation without site-specific statistical calibration. Predictions are restored to native units using the corresponding fixed target-channel reference.

\subsection{Training Configuration}
\label{sec:train}

\paragraph{Stage I: representation learning.}
We train the encoders and latent predictor with AdamW for 20 epochs. A 2-epoch warmup is followed by cosine learning-rate decay, with learning rates $1.5\times10^{-4}$, $3\times10^{-4}$, and $3\times10^{-4}$ in the first three epochs and $3\times10^{-5}$ in the final epoch. In Eq.~\eqref{eq:total}, the prediction term has unit weight, $\lambda_{\mathrm{sig}}=0.03$, and $\lambda_{\mathrm{align}}=0.005$. The gradient norm is clipped at 1. CUDA training uses BF16 by default. Validation loss is recorded for monitoring; the final-epoch weights initialize the frozen representation modules used in Stage II.

\paragraph{Stage II: forecasting-head fitting.}
The encoders and latent predictor remain frozen while the forecasting head is optimized with Adam for 20 epochs. The learning rate decays from $6\times10^{-5}$ to $6\times10^{-6}$ with a cosine schedule. The head checkpoint is selected by validation RMSE. The same separation between frozen representation modules and trainable forecasting heads applies during target-site adaptation, with the permitted labels specified in Appendix~\ref{app:cross_site_transfer_protocol}.

\paragraph{Data Modes.}
SKIPP'D and Folsom use \texttt{frame} mode: each local state encodes one numerical observation conditioned on its contemporaneous sky image and predicts the next one-minute state. SIRTA uses \texttt{chunk2} mode: each local state groups two consecutive one-minute numerical observations with one native sky image and predicts the next non-overlapping numerical pair, advancing the state by two minutes. SIRTA images retain their native 2-min cadence without image interpolation. In Stage~II, all settings use the 16 numerical observations from $t-15$ to $t$ to forecast $y_{t+15}$. This gives 16 local states and 16 images for \texttt{frame}, and eight local states and eight native images for \texttt{chunk2}. The local transition step and the downstream 15-min forecasting horizon are therefore distinct.

\subsection{Hardware, Runtime, and Resource Usage}

All experiments were conducted in PyTorch (v2.8.0) with the \texttt{torch-npu} backend on Huawei Ascend 910B NPUs under CANN v8.2. The platform is a Huawei Atlas 900 RCK A2 compute node with 8 Ascend-series accelerator cards, 4 HiSilicon Kunpeng-920 CPUs (192 CPU cores in total, \texttt{aarch64}), and 1.5~TiB host memory.

\begin{figure*}[!ht]
  \centering
  \includegraphics[width=\linewidth]{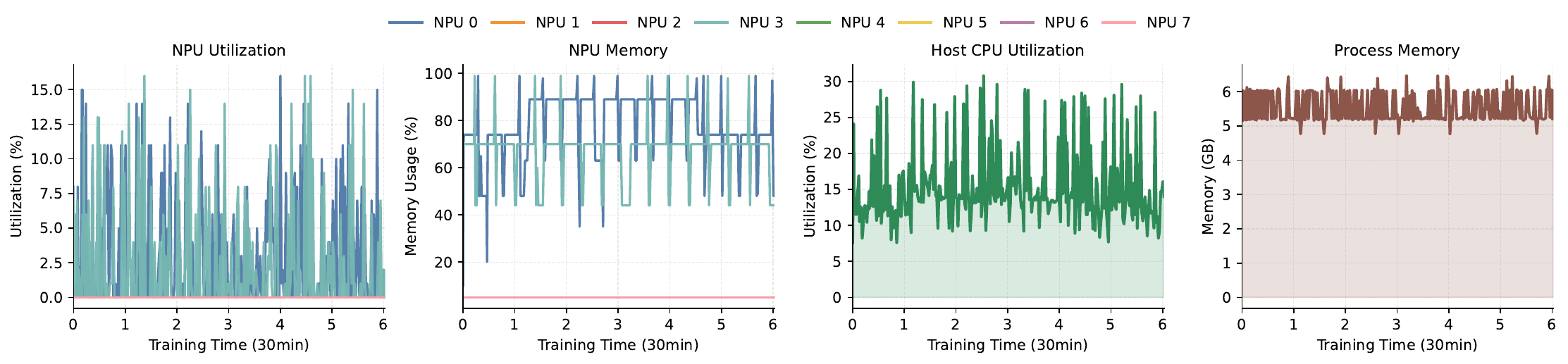}
  \vspace{-7mm}
  \caption{Training resource usage of \ACRONYM{} under the SKIPP'D training configuration. From left to right: accelerator utilization, accelerator memory usage, host CPU utilization, and process memory footprint over time.}
  \label{fig:train_resources}
\end{figure*}

Table~\ref{tab:runtime} reports end-to-end wall-clock measurements, including both the core inference loop and data loading/aggregation. The amortized end-to-end latency is 21.9~ms/window on Folsom and 73.9~ms/window on SKIPP'D, which is below the 1-minute sampling interval used for both benchmarks. Figure~\ref{fig:train_resources} reports the resource trace for the SKIPP'D training configuration; accelerator and process memory remain stable after warm-up, indicating no progressive resource growth during training.

\begin{table}[!ht]
\centering
\small
\setlength{\tabcolsep}{2pt}
\renewcommand{\arraystretch}{1.15}
\caption{Wall-clock runtime of \ACRONYM{} on Folsom and SKIPP'D. ``Core loop'' denotes forward inference only, while ``End-to-end'' additionally includes data loading and result aggregation. Latency is the amortized wall-clock time per test sample.}
\label{tab:runtime}
\vspace{-2mm}
\begin{tabular}{lcccccccc}
\toprule
Benchmark & \#NPU & BS/dev & Valid windows & Core loop (s) & E2E (s) & Core thr. & E2E thr. & E2E lat. \\
\midrule
Folsom   & 4 & 64 & 40,052 & 841.7 & 875.1 & 47.6 & 45.8 & 21.9 ms \\
SKIPP'D  & 1 & 64 & 11,723 & 850.2 & 865.9 & 13.8 & 13.5 & 73.9 ms \\
\bottomrule
\end{tabular}
\vspace{-7mm}
\end{table}

\section{Lag Analysis for Misaligned Supervision}
\label{sec:lag_analysis_appendix}

This section details the offline diagnostic used to produce the Folsom lag distribution in Fig.~\ref{fig:lag_histogram}. It measures whether sky-image changes and realized solar-measurement changes are most strongly correlated at the same timestamp or at shifted timestamps. The diagnostic supports the misaligned-supervision analysis in Sec.~\ref{sec:Misalign}; its estimated lags are not inputs to training or forecasting.

Given timestamped samples, we first extract the last valid sky image in each historical window and encode it with a lightweight CNN image encoder. The image features are projected to a one-dimensional visual proxy signal $g_t$ using PCA. For each temporal segment, we scan candidate lags $\ell\in[-L,L]$ and align $g_t$ with the realized target sequence $y_{t+\ell}$. To focus on local changes rather than daily scale, both signals are converted to first differences and standardized before computing Pearson correlation. The selected lag is
\begin{equation}
\ell^\star
=
\arg\max_{\ell\in[-L,L]}
\left|
\mathrm{corr}
\left(
\operatorname{zscore}(\Delta g_{a:b}),
\operatorname{zscore}(\Delta y_{a+\ell:b+\ell})
\right)
\right|,
\label{eq:offline_lag_selection}
\end{equation}
where $[a,b]$ denotes the valid overlap under lag $\ell$, and $\operatorname{zscore}$ denotes mean subtraction followed by division by the standard deviation. Positive $\ell$ indicates that the image proxy leads the solar response by $\ell$ sampling steps.

The diagnostic uses realized targets over each analyzed segment, including observations after the image timestamp. It therefore characterizes retrospective correspondence and is not an online estimator of an unknown future lag.

\begin{algorithm}[H]
\caption{Offline lag diagnostic for Fig.~\ref{fig:lag_histogram}}
\label{alg:offline_lag_diagnostic}
\begin{algorithmic}[1]
\REQUIRE Timestamped sky images and realized solar measurements; lag range $[-L,L]$; minimum valid pairs $M$.
\ENSURE Per-segment best lags and lag histogram.
\STATE Encode the last valid sky image in each window with an image encoder.
\STATE Project image features to a one-dimensional proxy signal $g_t$ with PCA.
\STATE Retain the solar-measurement-level groups used in Fig.~\ref{fig:lag_histogram} for stratified reporting.
\STATE Split the timestamped sequence into daily or fixed-length temporal segments.
\FOR{each segment $s=[a,b]$}
    \FOR{each candidate lag $\ell\in[-L,L]$}
        \STATE Form the overlapped pair $(g_{a:b}, y_{a+\ell:b+\ell})$.
        \STATE Compute standardized first differences of both sequences.
        \IF{the number of finite paired differences is smaller than $M$}
            \STATE Mark the correlation for lag $\ell$ as invalid.
        \ELSE
            \STATE Compute the Pearson correlation $\rho_\ell$.
        \ENDIF
    \ENDFOR
    \STATE Select $\ell^\star_s=\arg\max_\ell |\rho_\ell|$ among valid lags.
\ENDFOR
\STATE Aggregate $\{\ell^\star_s\}$ within the reporting groups to obtain the histogram in Fig.~\ref{fig:lag_histogram}.
\end{algorithmic}
\end{algorithm}

\section{Additional Alignment and Encoder Ablation}
\label{sec:ablation_encoder}

This section presents qualitative alignment visualizations and additional encoder comparisons alongside the main forecasting results.

\subsection{Alignment Evolution}

\begin{figure*}[ht]
  \centering
  \begin{subfigure}[t]{0.235\textwidth}
    \centering
    \includegraphics[width=\linewidth]{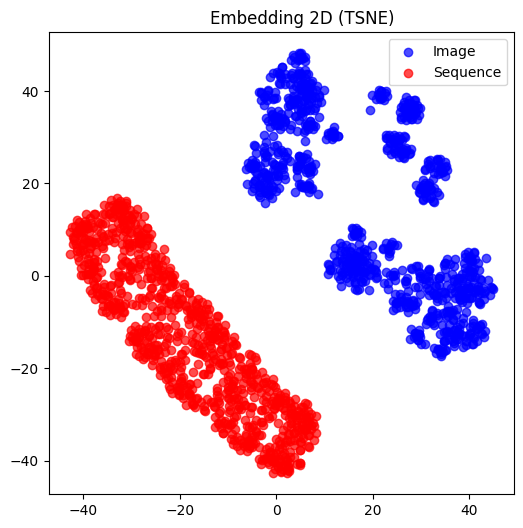}
  \end{subfigure}\hfill
  \begin{subfigure}[t]{0.235\textwidth}
    \centering
    \includegraphics[width=\linewidth]{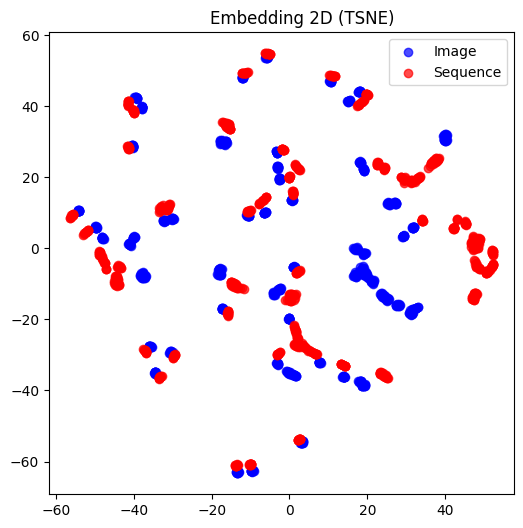}
  \end{subfigure}\hfill
  \begin{subfigure}[t]{0.235\textwidth}
    \centering
    \includegraphics[width=\linewidth]{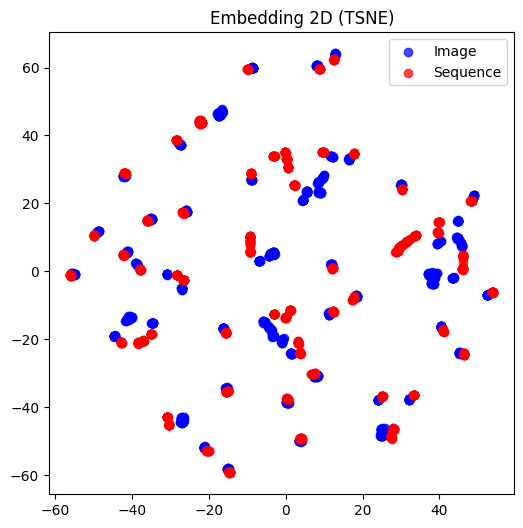}
  \end{subfigure}\hfill
  \begin{subfigure}[t]{0.235\textwidth}
    \centering
    \includegraphics[width=\linewidth]{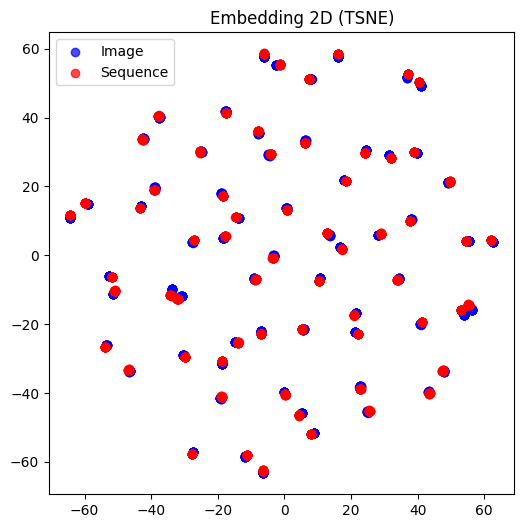}
  \end{subfigure}

  \begin{subfigure}[t]{0.235\textwidth}
    \centering
    \includegraphics[width=\linewidth]{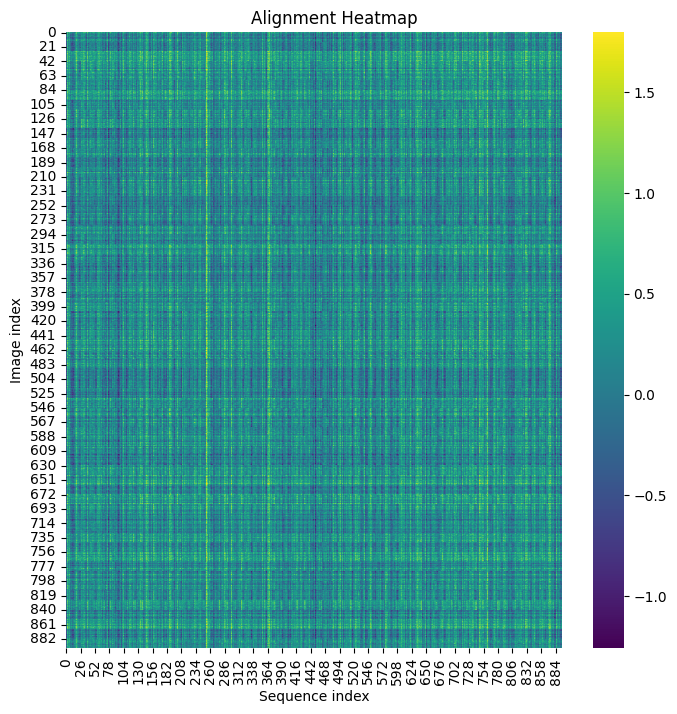}
  \end{subfigure}\hfill
  \begin{subfigure}[t]{0.235\textwidth}
    \centering
    \includegraphics[width=\linewidth]{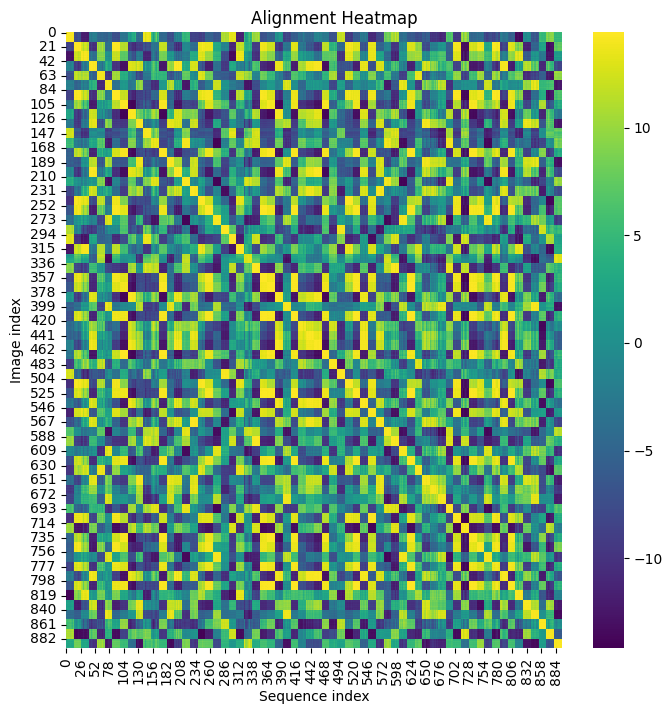}
  \end{subfigure}\hfill
  \begin{subfigure}[t]{0.235\textwidth}
    \centering
    \includegraphics[width=\linewidth]{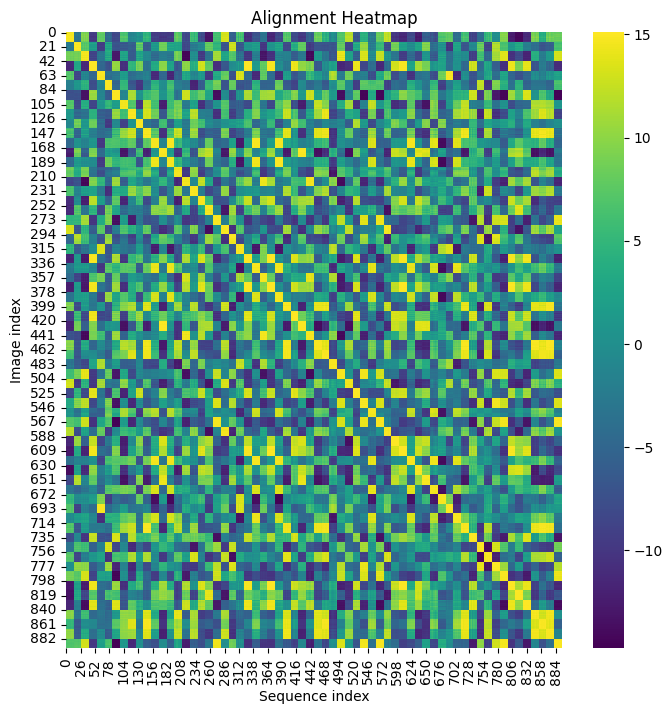}
  \end{subfigure}\hfill
  \begin{subfigure}[t]{0.235\textwidth}
    \centering
    \includegraphics[width=\linewidth]{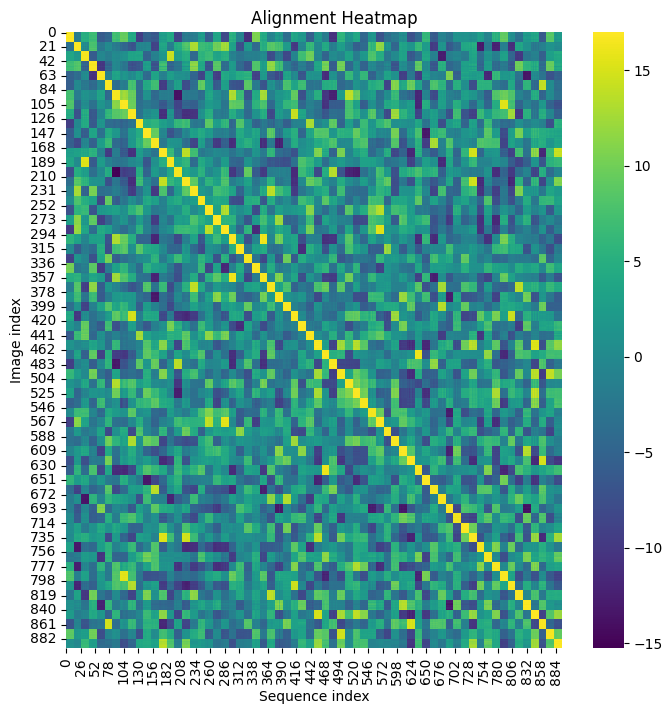}
  \end{subfigure}
  \caption{\textbf{Qualitative alignment visualizations on SKIPP'D.} Top row: archived t-SNE projections of image and sequence embeddings across training. Bottom row: corresponding cross-modal alignment heatmaps.}
  \vspace{-2mm}
  \label{fig:align_showcase}
\end{figure*}

Figure~\ref{fig:align_showcase} presents archived t-SNE projections of image and sequence embeddings and their cross-modal alignment heatmaps from training on SKIPP'D. These qualitative views illustrate representation geometry and similarity patterns.

\subsection{Encoder Ablation}

We perform controlled encoder ablations on SKIPP'D under the same training protocol, fixing the image encoder when comparing temporal encoders and fixing the temporal encoder when comparing image encoders (Table~\ref{tab:encoder_backbone_ablation}).

\begin{table}[ht]
  \centering
  \caption{\textbf{Encoder ablation on SKIPP'D.} Transformer rows compare image encoders; matching ViT or CNN rows across Transformer and TimesFM compare temporal encoders. Best and second-best means are in \textbf{bold} and \underline{underlined}.}
  \label{tab:encoder_backbone_ablation}
  \vspace{-2mm}
  \resizebox{\textwidth}{!}{%
    \begin{tabular}{llcc|cc|cc}
      \toprule
      \multirow{2}{*}{\textbf{Temporal Encoder}} & \multirow{2}{*}{\textbf{Image Encoder}}
        & \multicolumn{2}{c|}{\textbf{Sunny}}
        & \multicolumn{2}{c|}{\textbf{Cloudy}}
        & \multicolumn{2}{c}{\textbf{Overall}} \\
        & & \textbf{RMSE (kW)} $\downarrow$ & \textbf{MAE (kW)} $\downarrow$
        & \textbf{RMSE (kW)} $\downarrow$ & \textbf{MAE (kW)} $\downarrow$
        & \textbf{nRMSE} $\downarrow$ & \textbf{nMAE} $\downarrow$ \\
      \midrule
      Transformer & ViT & 0.34 $\pm$ 0.05 & 0.27 $\pm$ 0.05 & \textbf{4.15} $\pm$ 0.05 & \textbf{2.82} $\pm$ 0.05 & \textbf{0.0986} $\pm$ 0.0014 & \textbf{0.0515} $\pm$ 0.0016 \\
      Transformer & CNN & 0.41 $\pm$ 0.05 & 0.31 $\pm$ 0.04 & 4.32 $\pm$ 0.09 & 2.92 $\pm$ 0.03 & 0.1027 $\pm$ 0.0020 & 0.0538 $\pm$ 0.0008 \\
      Transformer & SimVP & 0.34 $\pm$ 0.05 & 0.27 $\pm$ 0.05 & \underline{4.24} $\pm$ 0.06 & \underline{2.90} $\pm$ 0.05 & \underline{0.1007} $\pm$ 0.0014 & 0.0527 $\pm$ 0.0014 \\
      Transformer & PhyDNet & 0.44 $\pm$ 0.05 & 0.35 $\pm$ 0.05 & 4.37 $\pm$ 0.05 & 3.01 $\pm$ 0.02 & 0.1039 $\pm$ 0.0010 & 0.0558 $\pm$ 0.0010 \\
      \midrule
      TimesFM & ViT & \underline{0.29} $\pm$ 0.07 & \underline{0.22} $\pm$ 0.06 & 4.48 $\pm$ 0.18 & 3.04 $\pm$ 0.02 & 0.1062 $\pm$ 0.0042 & 0.0543 $\pm$ 0.0010 \\
      TimesFM & CNN & \textbf{0.28} $\pm$ 0.05 & \textbf{0.20} $\pm$ 0.03 & 4.30 $\pm$ 0.17 & 2.91 $\pm$ 0.06 & 0.1021 $\pm$ 0.0040 & \underline{0.0517} $\pm$ 0.0007 \\
      \bottomrule
    \end{tabular}%
  }
\end{table}

\newtheorem{theoryproposition}{Proposition}[section]
\newenvironment{theoryproof}
  {\par\noindent\textit{Proof.}\ }
  {\hfill\(\square\)\par\medskip}

\section{Analysis of Cloud Conditioning and Temporal Correspondence}
\label{app:theory}

The analysis centers on how temporal correspondence affects supervision. We first motivate cloud conditioning, then characterize correspondence bias, and give a separate conditional bound on observation sensitivity. The final subsection reports a temporal bandwidth ablation.

\subsection{Cloud-Conditioned Response Variation}
\label{app:theory_response}

Cloud conditioning is useful when similar current states admit different future responses. Let $X$ be an ideal operating state and $U$ a cloud driver for the subsequent transition. Assume
\begin{equation}
 X^+=X+g(X,U)+\varepsilon,\qquad
 \mathcal L(\varepsilon\mid X=x,U=u)=\nu_x,\qquad
 \E[\varepsilon\mid X,U]=0,
 \label{eq:th:response_model}
\end{equation}
where $\Delta X=X^+-X$ is square-integrable and $\nu_x$ has finite second moment. Thus different cloud drivers share a centered noise law conditional on $X$. Define $K_{x,u}=\mathcal L(\Delta X\mid X=x,U=u)$ and the oracle squared-error risks
\begin{equation}
 R_X^\star=\inf_f\E\norm{\Delta X-f(X)}_2^2,
 \qquad
 R_{X,U}^\star=\inf_f\E\norm{\Delta X-f(X,U)}_2^2,
 \label{eq:th:oracle_risks}
\end{equation}
where the infima range over measurable square-integrable predictors. The learned representations are not assumed to recover these ideal variables.

\begin{theoryproposition}[Value of cloud-conditioned response information]
\label{prop:th:response_separation}
Under Eq.~\eqref{eq:th:response_model}, the quadratic Wasserstein distance between response distributions satisfies
\begin{equation}
 W_2^2(K_{x,u},K_{x,u'})=\norm{g(x,u)-g(x,u')}_2^2.
 \label{eq:th:translation_distance}
\end{equation}
For conditionally independent copies $U,U'$ given $X$,
\begin{equation}
 \boxed{
 R_X^\star-R_{X,U}^\star
 =\E\norm{g(X,U)-\E[g(X,U)\mid X]}_2^2
 =\tfrac12\E W_2^2(K_{X,U},K_{X,U'}).
 }
 \label{eq:th:risk_separation}
\end{equation}
\end{theoryproposition}

\begin{theoryproof}
The two response distributions are translates of $\nu_x$. A coupling using the same noise gives the upper bound in Eq.~\eqref{eq:th:translation_distance}; Jensen's inequality gives the matching lower bound from their mean difference. The optimal predictors in Eq.~\eqref{eq:th:oracle_risks} are $\E[g(X,U)\mid X]$ and $g(X,U)$. Orthogonality of conditional expectation gives the first equality in Eq.~\eqref{eq:th:risk_separation}. The conditional expected squared difference of two independent copies of $g(X,U)$ is twice its conditional variance, giving the second equality.
\end{theoryproof}

The proposition quantifies the predictive cost of discarding cloud-conditioned response differences. It motivates cloud conditioning in general, rather than establishing the necessity or specific benefit of $\Delta z$-alignment. Given $X$, future-state and increment targets differ only by a known translation; the target ablation in Table~\ref{tab:ablation_alignment_targets} evaluates the specific supervision choice. A causal reading additionally requires a valid adjustment state, well-defined cloud interventions, consistency, conditional exchangeability, positivity, and an intervention-invariant response mechanism~\citep{scholkopf2021causal}; the learning objective does not establish these assumptions.

\subsection{Temporal Correspondence and Supervision Bias}
\label{app:theory_alignment}

Temporal supervision depends on which transitions are paired with each cloud anchor. In Eq.~\eqref{eq:softtargets}, write physical timestamps as $\bar t_i=t_i\Delta t$ and bandwidth as $b=h\Delta t\,\tau$, where $\Delta t$ is the sampling interval. Thus $A_{ij}=\mathbf1[i\sim j]\operatorname{sech}^2((\bar t_i-\bar t_j)/b)$. Appendix~\ref{app:temporal_bandwidth_sensitivity} reports the sensitivity study for $\tau$. For each batch, define
\begin{equation}
 r_i=\sum_jA_{ij},\qquad
 q_{ij}=\frac{A_{ij}}{r_i},\qquad
 p_{ij}=\frac{e^{C_{ij}}}{\sum_k e^{C_{ik}}}.
 \label{eq:th:coupling_definitions}
\end{equation}
Here $q_i$ is the temporal teacher, $p_i$ the model's pairing distribution, and $r_i>0$ the effective anchor weight; the self-pair has $A_{ii}=1$. The softmax includes all candidates, including cross-sequence negatives. The batch loss is $L_B=-\sum_{i,j}A_{ij}\log p_{ij}$.

\begin{theoryproposition}[Temporal supervision decomposition and bias]
\label{prop:th:alignment}
The unnormalized batch loss decomposes as
\begin{equation}
 \boxed{L_B=\sum_i r_i\left[H(q_i)+\mathrm{KL}(q_i\Vert p_i)\right],}
 \qquad H(q_i)=-\sum_jq_{ij}\log q_{ij}.
 \label{eq:th:alignment_kl}
\end{equation}
Fix the candidate scores and let $\pi_i^\star$ be an ideal correspondence distribution over the same candidate indices $j$ satisfying $i\sim j$. If $\ell_i(\bar t_j)=-\log p_{ij}$ is $L_T$-Lipschitz on these timestamps, then
\begin{equation}
 \left|\E_{q_i}\ell_i-\E_{\pi_i^\star}\ell_i\right|
 \le L_T W_1(q_i,\pi_i^\star),
 \label{eq:th:correspondence_bias}
\end{equation}
where $W_1$ uses the physical timestamp distance $|\bar t_j-\bar t_k|$.
\end{theoryproposition}

\begin{theoryproof}
Substitute $A_{ij}=r_iq_{ij}$ and add and subtract $\sum_{i,j}r_iq_{ij}\log q_{ij}$ to obtain Eq.~\eqref{eq:th:alignment_kl}, with $0\log0=0$. For any coupling $\lambda$ of $q_i$ and $\pi_i^\star$,
\[
 \left|\sum_j(q_{ij}-\pi_{ij}^\star)\ell_i(\bar t_j)\right|
 \le\sum_{j,k}\lambda_{jk}|\ell_i(\bar t_j)-\ell_i(\bar t_k)|
 \le L_T\sum_{j,k}\lambda_{jk}|\bar t_j-\bar t_k|.
\]
Taking the infimum over couplings proves Eq.~\eqref{eq:th:correspondence_bias}.
\end{theoryproof}

The exact decomposition shows that alignment fits soft temporal targets with anchor weights $r_i$; the training objective averages this expression over batches. The row softmax is a Gibbs assignment, admitting a one-sided entropic transport interpretation without a prescribed target marginal~\citep{peyre2019computational}. At fixed scores and Lipschitz constant, a teacher closer to $\pi_i^\star$ has a smaller normalized supervision-bias bound. This does not establish that the fixed kernel is closer, or compare models after separate training. For the unnormalized row loss, the bound is multiplied by $r_i$.

\subsection{Conditional Robustness to Observation Perturbations}
\label{app:theory_hinf}
\label{app:theory_dro}

Observation stability concerns changes in the evidence supplied to the complete frozen predictor. Fix a context $c$ containing a clean physical trajectory, site conditions, and the target vector $\mathbf y_c=(y_{t+h}^c)_{t=0}^{N-1}$. Write observed coordinates as $x_s^c(d)=\bar x_s^c+d_s$, where $\bar x_s^c$ is the clean input in fixed scaled coordinates and $d=(d_{-T+1},\ldots,d_{N-1})$ includes perturbed mask inputs where supplied. The negative indices include the initial observed history, which may also be masked. Each shared observation has one disturbance value across overlapping windows. Let $\widehat{\mathbf y}_c(d)$ be the resulting forecast vector, computed from independent length-$T$ windows without carried hidden state.

Assume the complete window map, including the encoders, predictor, and decoder, satisfies a uniform Lipschitz condition on the admissible observation domain:
\begin{equation}
 |F_h(H)-F_h(\widetilde H)|\le L_c\norm{H-\widetilde H}_2
 \quad\text{at every prediction origin.}
 \label{eq:th:window_lipschitz}
\end{equation}
Use the full input-path energy $\norm{d}_2^2=\sum_{s=-T+1}^{N-1}\norm{d_s}_2^2$. For disturbance laws $P_c,Q_c$ with finite second moments supported on paths whose induced windows lie in this domain, define $R_c(P_c)=\E_{P_c}\norm{\widehat{\mathbf y}_c(d)-\mathbf y_c}_2^2$. Here $W_2$ compares ordered disturbance paths in this energy metric.

\begin{theoryproposition}[Conditional observation stability]
\label{prop:th:observation_shift}
Under Eq.~\eqref{eq:th:window_lipschitz},
\begin{equation}
 \norm{\widehat{\mathbf y}_c(d)-\widehat{\mathbf y}_c(d')}_2
 \le\gamma_c\norm{d-d'}_2,
 \qquad\gamma_c=L_c\sqrt T,
 \label{eq:th:path_gain}
\end{equation}
and the prediction risks obey
\begin{equation}
 \boxed{\left|\sqrt{R_c(P_c)}-\sqrt{R_c(Q_c)}\right|
 \le\gamma_c W_2(P_c,Q_c).}
 \label{eq:th:wasserstein_risk_bound}
\end{equation}
\end{theoryproposition}

\begin{theoryproof}
Sum the squared window bound over $t=0,\ldots,N-1$. Each disturbance sample appears in at most $T$ windows, including samples in the initial history, so
\[
 \norm{\widehat{\mathbf y}_c(d)-\widehat{\mathbf y}_c(d')}_2^2
 \le L_c^2\sum_{t=0}^{N-1}\sum_{k=0}^{T-1}\norm{d_{t-k}-d'_{t-k}}_2^2
 \le T L_c^2\norm{d-d'}_2^2.
\]
For any coupling $(D,D')$ of $P_c,Q_c$, the reverse triangle inequality in $L_2$ and Eq.~\eqref{eq:th:path_gain} give
\[
 \left|\sqrt{R_c(P_c)}-\sqrt{R_c(Q_c)}\right|
 \le\bigl(\E\norm{\widehat{\mathbf y}_c(D)-\widehat{\mathbf y}_c(D')}_2^2\bigr)^{1/2}
 \le\gamma_c\bigl(\E\norm{D-D'}_2^2\bigr)^{1/2}.
\]
Taking the infimum over couplings proves Eq.~\eqref{eq:th:wasserstein_risk_bound}.
\end{theoryproof}

This is an $H_\infty$-style incremental energy-gain interpretation~\citep{vanderSchaft1992l2gain}; the Lipschitz assumption is additional to the training objective. The bound covers coherent observation-path perturbations, including masked initial history, but does not automatically cover independent per-window Shuffle. It holds for the same physical context and targets, so it neither explains cross-site mechanism changes nor establishes that alignment lowers $\gamma_c$ relative to other models. Dividing both root risks and the distance term by $\sqrt N$ gives the per-forecast form.

\subsection{Sensitivity to Temporal Bandwidth}
\label{app:temporal_bandwidth_sensitivity}
We vary the temporal bandwidth $\tau\in\{1,3,5,7,15\}$ in Eq.~\eqref{eq:softtargets}, keeping the other training settings fixed. The default $\tau=3$ gives the lowest RMSE on Folsom and SKIPP'D, while $\tau=5$ gives the lowest MAE on SKIPP'D and the lowest errors in both metrics on SIRTA (Table~\ref{tab:temporal_bandwidth_sensitivity}). Folsom reaches its lowest MAE at $\tau=15$.

These results suggest a trade-off in supervising cloud--transition correspondence. At $\tau=1$, the kernel places more emphasis on the nominal match and can underweight transitions that reflect a delayed solar response. At $\tau=7$ and $15$, greater weight on more distant transitions can introduce supervision noise by pairing cloud evidence with solar changes driven by other cloud events. Intermediate bandwidths accommodate variable response delays while limiting the influence of unrelated transitions.

\begin{table}[H]
  \centering
  \ResultTableStyle
  \caption{\textbf{Temporal-bandwidth sensitivity.} Best and second-best means are in \textbf{bold} and \underline{underlined}.}
  \label{tab:temporal_bandwidth_sensitivity}
  \vspace{-2mm}
  \begin{tabular*}{\textwidth}{@{\extracolsep{\fill}}lrr@{\hspace{8pt}}rr@{\hspace{8pt}}rr@{}}
    \toprule
    \multirow{2}{*}{\textbf{Temporal weighting}}
      & \multicolumn{2}{c}{\textbf{Folsom}}
      & \multicolumn{2}{c}{\textbf{SKIPP'D}}
      & \multicolumn{2}{c}{\textbf{SIRTA}} \\
    \cmidrule(lr){2-3}\cmidrule(lr){4-5}\cmidrule(lr){6-7}
      & RMSE $\downarrow$ & MAE $\downarrow$
      & RMSE $\downarrow$ & MAE $\downarrow$
      & RMSE $\downarrow$ & MAE $\downarrow$ \\
    \midrule
    $\tau=1$ & 71.22 & 35.36 & 3.03 & \underline{1.51} & \underline{106.00} & 59.73 \\
    $\tau=3$ & \textbf{70.03} & \underline{34.25} & \textbf{2.90} & 1.52 & 106.68 & 60.43 \\
    $\tau=5$ & 71.12 & 35.78 & \underline{2.93} & \textbf{1.50} & \textbf{105.93} & \textbf{58.08} \\
    $\tau=7$ & 70.79 & 34.77 & 2.95 & \underline{1.51} & 108.09 & 59.59 \\
    $\tau=15$ & \underline{70.16} & \textbf{34.02} & 2.97 & 1.53 & 107.52 & \underline{59.40} \\
    \bottomrule
  \end{tabular*}
\end{table}

\newcommand{\MissingStat}[2]{\shortstack[r]{#1\\[-1pt]{\fontsize{6}{6.5}\selectfont\color{black!65}$\pm#2$}}}
\newlength{\MissingResultWidth}

\begingroup
\raggedbottom
\setlength{\LTpre}{6pt}
\setlength{\LTpost}{8pt}

\section{Detailed missing-input forecasting results}
\label{sec:missing_forecasting_details}
\label{sec:missing_modality_forecasting_details}

Tables~\ref{tab:missing_folsom_detail}--\ref{tab:missing_sirta_detail} examine the stability of the representations learned in Stage~I under controlled input perturbations. For \ACRONYM{}, the pretrained encoders and latent predictor, together with the fitted Stage~II probe, remain fixed across all conditions. Varying the missing rate tests sensitivity to the amount of available evidence; masking numerical histories (T), image histories (I), or both (T\&I) tests dependence on each input stream; random, block, and persistent patterns test sensitivity to the temporal structure of the perturbation. In T\&I, the two modality masks are drawn independently.

Each cell shows the mean above its sample standard deviation. Best and second-best displayed means are \textbf{bold} and \underline{underlined} within each pattern, rate, input scope, and metric; ties share a rank. N/A denotes unavailable evaluations: TimesFM is evaluated only for T. Baseline comparisons use the same perturbation condition.

\subsection{Folsom}
On Folsom, the fixed readout gives RMSEs of 70.14--71.58 under random masking at rates of 20--60\% across all three input scopes (Table~\ref{tab:missing_folsom_detail}). This narrow range indicates that the Stage~I representations retain useful predictive information under dispersed input removal. At 80\% block or persistent masking, retaining either input stream keeps RMSE below 90, while perturbing both raises it to 259.28 and 259.84, respectively. The representations are therefore more sensitive to sustained joint information loss. \ACRONYM{} still gives the lowest mean RMSE and MAE in all 36 conditions, supporting its relative stability within the evaluated perturbation range.

\begingroup
  \scriptsize
  \captionsetup{font=small,justification=raggedright,singlelinecheck=false}
  \setlength{\LTcapwidth}{\textwidth}
  \setlength{\tabcolsep}{1.8pt}
  \renewcommand{\arraystretch}{1.05}
  \setlength{\MissingResultWidth}{\dimexpr(\textwidth-62pt-26\tabcolsep-15pt)/12\relax}
  \begin{longtable}{@{}>{\raggedright\arraybackslash}p{40pt}p{22pt}*{3}{>{\raggedleft\arraybackslash}p{\MissingResultWidth}}@{\hspace{\dimexpr2\tabcolsep+5pt\relax}}*{3}{>{\raggedleft\arraybackslash}p{\MissingResultWidth}}@{\hspace{\dimexpr2\tabcolsep+5pt\relax}}*{3}{>{\raggedleft\arraybackslash}p{\MissingResultWidth}}@{\hspace{\dimexpr2\tabcolsep+5pt\relax}}*{3}{>{\raggedleft\arraybackslash}p{\MissingResultWidth}}@{}}
  \caption{\textbf{Stage-I representation stability on Folsom.} RMSE and MAE ($\downarrow$) from fixed prediction readouts, in W\,m$^{-2}$. Means are shown above sample standard deviations; best and second-best means are \textbf{bold} and \underline{underlined}.}\label{tab:missing_folsom_detail}\\
    \toprule
    \multirow{2}{*}{\textbf{Method}} & \multirow{2}{*}{\textbf{Metric}}
      & \multicolumn{3}{c}{\textbf{20\%}} & \multicolumn{3}{c}{\textbf{40\%}}
      & \multicolumn{3}{c}{\textbf{60\%}} & \multicolumn{3}{c}{\textbf{80\%}} \\
    \cmidrule(lr){3-5}\cmidrule(lr){6-8}\cmidrule(lr){9-11}\cmidrule(l){12-14}
      & & \multicolumn{1}{c}{T} & \multicolumn{1}{c}{I} & \multicolumn{1}{c}{T\&I} & \multicolumn{1}{c}{T} & \multicolumn{1}{c}{I} & \multicolumn{1}{c}{T\&I} & \multicolumn{1}{c}{T} & \multicolumn{1}{c}{I} & \multicolumn{1}{c}{T\&I} & \multicolumn{1}{c}{T} & \multicolumn{1}{c}{I} & \multicolumn{1}{c}{T\&I} \\
    \midrule
    \endfirsthead
    \caption[]{Stage-I representation stability on Folsom (continued).}\\
    \toprule
    \multirow{2}{*}{\textbf{Method}} & \multirow{2}{*}{\textbf{Metric}}
      & \multicolumn{3}{c}{\textbf{20\%}} & \multicolumn{3}{c}{\textbf{40\%}}
      & \multicolumn{3}{c}{\textbf{60\%}} & \multicolumn{3}{c}{\textbf{80\%}} \\
    \cmidrule(lr){3-5}\cmidrule(lr){6-8}\cmidrule(lr){9-11}\cmidrule(l){12-14}
      & & \multicolumn{1}{c}{T} & \multicolumn{1}{c}{I} & \multicolumn{1}{c}{T\&I} & \multicolumn{1}{c}{T} & \multicolumn{1}{c}{I} & \multicolumn{1}{c}{T\&I} & \multicolumn{1}{c}{T} & \multicolumn{1}{c}{I} & \multicolumn{1}{c}{T\&I} & \multicolumn{1}{c}{T} & \multicolumn{1}{c}{I} & \multicolumn{1}{c}{T\&I} \\
    \midrule
    \endhead
    \midrule
    \endfoot
    \bottomrule

    \endlastfoot
    \addlinespace[3pt]
    \multicolumn{14}{@{}l}{\textbf{Random}} \\*
    \addlinespace[2pt]
    \multirow{2}{*}[-3pt]{DINO} & RMSE & \MissingStat{132.65}{0.14} & \MissingStat{144.75}{0.92} & \MissingStat{\underline{152.45}}{1.77} & \MissingStat{142.76}{0.99} & \MissingStat{160.62}{3.07} & \MissingStat{\underline{185.40}}{4.14} & \MissingStat{158.04}{1.69} & \MissingStat{171.40}{5.84} & \MissingStat{\underline{232.98}}{5.74} & \MissingStat{179.04}{2.01} & \MissingStat{174.71}{9.32} & \MissingStat{\underline{308.31}}{4.77} \\*
     & MAE & \MissingStat{109.45}{0.27} & \MissingStat{120.76}{0.53} & \MissingStat{\underline{126.66}}{1.17} & \MissingStat{117.94}{0.24} & \MissingStat{134.33}{2.28} & \MissingStat{\underline{153.03}}{3.04} & \MissingStat{130.30}{0.50} & \MissingStat{142.74}{4.60} & \MissingStat{\underline{188.72}}{4.33} & \MissingStat{146.48}{0.84} & \MissingStat{143.94}{7.74} & \MissingStat{\underline{242.76}}{3.90} \\
    \addlinespace[2pt]
    \multirow{2}{*}[-3pt]{TimesFM} & RMSE & \MissingStat{102.26}{0.00} & N/A & N/A & \MissingStat{222.89}{0.00} & N/A & N/A & \MissingStat{414.93}{0.00} & N/A & N/A & \MissingStat{506.42}{0.00} & N/A & N/A \\*
     & MAE & \MissingStat{\underline{60.56}}{0.00} & N/A & N/A & \MissingStat{141.37}{0.00} & N/A & N/A & \MissingStat{317.70}{0.00} & N/A & N/A & \MissingStat{413.11}{0.00} & N/A & N/A \\
    \addlinespace[2pt]
    \multirow{2}{*}[-3pt]{SUNSET} & RMSE & \MissingStat{148.98}{6.28} & \MissingStat{189.26}{39.39} & \MissingStat{209.14}{36.86} & \MissingStat{179.05}{9.57} & \MissingStat{265.38}{65.06} & \MissingStat{313.53}{72.06} & \MissingStat{214.71}{10.31} & \MissingStat{374.35}{198.11} & \MissingStat{450.53}{199.07} & \MissingStat{257.45}{9.28} & \MissingStat{552.47}{421.37} & \MissingStat{660.78}{419.64} \\*
     & MAE & \MissingStat{112.85}{3.81} & \MissingStat{132.81}{18.49} & \MissingStat{148.71}{18.30} & \MissingStat{138.03}{6.20} & \MissingStat{176.76}{29.06} & \MissingStat{212.68}{28.71} & \MissingStat{168.25}{7.09} & \MissingStat{233.11}{80.01} & \MissingStat{305.73}{90.88} & \MissingStat{204.03}{6.60} & \MissingStat{294.86}{119.93} & \MissingStat{405.00}{139.04} \\
    \addlinespace[2pt]
    \multirow{2}{*}[-3pt]{FuseMoE} & RMSE & \MissingStat{106.87}{15.96} & \MissingStat{366.49}{29.11} & \MissingStat{366.84}{28.86} & \MissingStat{\underline{107.11}}{16.07} & \MissingStat{486.22}{12.36} & \MissingStat{486.82}{11.55} & \MissingStat{\underline{107.37}}{16.17} & \MissingStat{514.07}{1.46} & \MissingStat{513.89}{1.52} & \MissingStat{\underline{107.62}}{16.28} & \MissingStat{510.93}{0.05} & \MissingStat{510.77}{0.03} \\*
     & MAE & \MissingStat{67.27}{10.96} & \MissingStat{292.77}{23.88} & \MissingStat{293.16}{23.58} & \MissingStat{\underline{67.55}}{11.02} & \MissingStat{399.42}{9.34} & \MissingStat{399.73}{8.73} & \MissingStat{\underline{67.84}}{11.09} & \MissingStat{421.19}{0.98} & \MissingStat{421.12}{1.01} & \MissingStat{\underline{68.13}}{11.18} & \MissingStat{417.66}{0.09} & \MissingStat{417.29}{0.01} \\
    \addlinespace[2pt]
    \multirow{2}{*}[-3pt]{CoMM} & RMSE & \MissingStat{100.40}{6.57} & \MissingStat{114.99}{3.86} & \MissingStat{187.83}{12.14} & \MissingStat{112.80}{15.54} & \MissingStat{\underline{126.76}}{10.46} & \MissingStat{251.35}{21.14} & \MissingStat{130.91}{27.33} & \MissingStat{\underline{130.36}}{23.38} & \MissingStat{285.17}{35.38} & \MissingStat{163.44}{31.34} & \MissingStat{\underline{136.92}}{31.66} & \MissingStat{320.35}{49.31} \\*
     & MAE & \MissingStat{70.54}{7.67} & \MissingStat{83.27}{6.89} & \MissingStat{148.49}{13.88} & \MissingStat{84.07}{16.70} & \MissingStat{\underline{91.66}}{6.08} & \MissingStat{200.38}{17.76} & \MissingStat{101.69}{28.38} & \MissingStat{\underline{94.35}}{15.86} & \MissingStat{224.48}{28.50} & \MissingStat{128.13}{34.35} & \MissingStat{\underline{100.53}}{19.75} & \MissingStat{250.82}{41.66} \\
    \addlinespace[2pt]
    \multirow{2}{*}[-3pt]{SupCon} & RMSE & \MissingStat{\underline{96.22}}{9.12} & \MissingStat{\underline{110.56}}{12.92} & \MissingStat{222.07}{93.42} & \MissingStat{107.57}{0.39} & \MissingStat{192.99}{54.20} & \MissingStat{354.23}{155.66} & \MissingStat{126.01}{16.34} & \MissingStat{281.86}{104.61} & \MissingStat{417.75}{152.54} & \MissingStat{174.76}{36.54} & \MissingStat{353.21}{146.36} & \MissingStat{451.96}{110.66} \\*
     & MAE & \MissingStat{62.30}{6.66} & \MissingStat{\underline{74.42}}{6.95} & \MissingStat{167.78}{70.19} & \MissingStat{73.68}{4.88} & \MissingStat{150.30}{40.98} & \MissingStat{290.46}{125.35} & \MissingStat{89.92}{20.62} & \MissingStat{230.03}{84.45} & \MissingStat{345.44}{120.81} & \MissingStat{123.26}{41.55} & \MissingStat{289.90}{119.77} & \MissingStat{372.34}{86.81} \\
    \multirow{2}{*}[-3pt]{\textbf{\ACRONYM{}}} & RMSE & \MissingStat{\textbf{70.14}}{0.14} & \MissingStat{\textbf{70.15}}{0.18} & \MissingStat{\textbf{70.16}}{0.17} & \MissingStat{\textbf{70.27}}{0.19} & \MissingStat{\textbf{70.31}}{0.16} & \MissingStat{\textbf{70.71}}{0.21} & \MissingStat{\textbf{70.95}}{0.33} & \MissingStat{\textbf{70.73}}{0.19} & \MissingStat{\textbf{71.58}}{0.28} & \MissingStat{\textbf{85.17}}{3.82} & \MissingStat{\textbf{78.59}}{3.13} & \MissingStat{\textbf{103.09}}{0.24} \\*
     & MAE & \MissingStat{\textbf{34.42}}{0.91} & \MissingStat{\textbf{34.30}}{0.98} & \MissingStat{\textbf{34.45}}{0.96} & \MissingStat{\textbf{34.68}}{0.89} & \MissingStat{\textbf{34.42}}{1.02} & \MissingStat{\textbf{34.92}}{0.98} & \MissingStat{\textbf{35.45}}{0.84} & \MissingStat{\textbf{34.80}}{1.12} & \MissingStat{\textbf{35.96}}{1.03} & \MissingStat{\textbf{51.59}}{1.74} & \MissingStat{\textbf{39.81}}{0.38} & \MissingStat{\textbf{50.55}}{0.72} \\
    \addlinespace[2pt]
    \midrule
    \addlinespace[3pt]
    \multicolumn{14}{@{}l}{\textbf{Block}} \\*
    \addlinespace[2pt]
    \multirow{2}{*}[-3pt]{DINO} & RMSE & \MissingStat{144.58}{0.30} & \MissingStat{138.86}{2.39} & \MissingStat{\underline{166.31}}{1.53} & \MissingStat{159.25}{0.80} & \MissingStat{148.87}{5.09} & \MissingStat{\underline{217.75}}{1.55} & \MissingStat{176.38}{1.24} & \MissingStat{157.97}{7.71} & \MissingStat{\underline{278.98}}{1.65} & \MissingStat{189.71}{1.66} & \MissingStat{165.72}{10.49} & \MissingStat{344.20}{4.12} \\*
     & MAE & \MissingStat{116.48}{0.43} & \MissingStat{113.38}{1.45} & \MissingStat{128.08}{1.21} & \MissingStat{127.43}{0.19} & \MissingStat{121.49}{3.65} & \MissingStat{\underline{161.24}}{2.15} & \MissingStat{140.78}{0.41} & \MissingStat{128.65}{6.09} & \MissingStat{\underline{205.49}}{1.33} & \MissingStat{151.94}{0.74} & \MissingStat{134.90}{8.85} & \MissingStat{258.93}{1.84} \\
    \addlinespace[2pt]
    \multirow{2}{*}[-3pt]{TimesFM} & RMSE & \MissingStat{243.36}{0.00} & N/A & N/A & \MissingStat{327.83}{0.00} & N/A & N/A & \MissingStat{405.07}{0.00} & N/A & N/A & \MissingStat{461.82}{0.00} & N/A & N/A \\*
     & MAE & \MissingStat{121.63}{0.00} & N/A & N/A & \MissingStat{195.29}{0.00} & N/A & N/A & \MissingStat{275.48}{0.00} & N/A & N/A & \MissingStat{348.05}{0.00} & N/A & N/A \\
    \addlinespace[2pt]
    \multirow{2}{*}[-3pt]{SUNSET} & RMSE & \MissingStat{174.15}{4.87} & \MissingStat{568.98}{565.38} & \MissingStat{585.19}{558.07} & \MissingStat{210.78}{6.67} & \MissingStat{738.86}{735.08} & \MissingStat{756.68}{722.20} & \MissingStat{249.05}{8.76} & \MissingStat{837.45}{808.09} & \MissingStat{843.99}{790.86} & \MissingStat{277.54}{10.00} & \MissingStat{820.97}{700.70} & \MissingStat{840.60}{729.13} \\*
     & MAE & \MissingStat{122.35}{3.70} & \MissingStat{211.21}{101.26} & \MissingStat{234.94}{105.36} & \MissingStat{151.08}{4.40} & \MissingStat{307.91}{168.57} & \MissingStat{351.10}{185.07} & \MissingStat{183.84}{5.38} & \MissingStat{388.67}{210.48} & \MissingStat{435.43}{240.40} & \MissingStat{212.93}{6.20} & \MissingStat{427.21}{183.69} & \MissingStat{479.61}{251.74} \\
    \addlinespace[2pt]
    \multirow{2}{*}[-3pt]{FuseMoE} & RMSE & \MissingStat{\underline{106.92}}{15.95} & \MissingStat{202.35}{7.03} & \MissingStat{201.97}{7.25} & \MissingStat{\underline{107.13}}{16.11} & \MissingStat{254.54}{4.74} & \MissingStat{254.04}{4.49} & \MissingStat{\underline{107.35}}{16.25} & \MissingStat{289.63}{3.63} & \MissingStat{289.87}{2.52} & \MissingStat{\underline{107.59}}{16.31} & \MissingStat{309.37}{2.63} & \MissingStat{\underline{313.00}}{0.35} \\*
     & MAE & \MissingStat{\underline{67.31}}{10.99} & \MissingStat{123.58}{8.82} & \MissingStat{123.19}{9.16} & \MissingStat{\underline{67.57}}{11.12} & \MissingStat{170.83}{6.95} & \MissingStat{170.77}{7.11} & \MissingStat{\underline{67.80}}{11.22} & \MissingStat{214.05}{5.50} & \MissingStat{214.67}{4.87} & \MissingStat{\underline{68.06}}{11.28} & \MissingStat{246.91}{3.82} & \MissingStat{\underline{250.20}}{2.31} \\
    \addlinespace[2pt]
    \multirow{2}{*}[-3pt]{CoMM} & RMSE & \MissingStat{154.65}{7.77} & \MissingStat{\underline{97.58}}{10.53} & \MissingStat{176.88}{4.00} & \MissingStat{203.66}{11.66} & \MissingStat{\underline{112.16}}{18.69} & \MissingStat{257.04}{9.82} & \MissingStat{251.88}{16.07} & \MissingStat{\underline{124.52}}{24.99} & \MissingStat{335.47}{17.24} & \MissingStat{291.84}{20.30} & \MissingStat{\underline{135.66}}{31.60} & \MissingStat{410.26}{25.73} \\*
     & MAE & \MissingStat{87.23}{3.86} & \MissingStat{\underline{60.05}}{3.05} & \MissingStat{\underline{102.23}}{2.10} & \MissingStat{128.36}{5.60} & \MissingStat{\underline{72.61}}{7.52} & \MissingStat{166.04}{6.66} & \MissingStat{176.37}{9.19} & \MissingStat{\underline{85.32}}{12.02} & \MissingStat{237.19}{12.97} & \MissingStat{224.48}{13.97} & \MissingStat{\underline{97.22}}{17.08} & \MissingStat{311.23}{22.26} \\
    \addlinespace[2pt]
    \multirow{2}{*}[-3pt]{SupCon} & RMSE & \MissingStat{206.81}{6.38} & \MissingStat{190.92}{67.13} & \MissingStat{263.29}{33.05} & \MissingStat{281.08}{8.74} & \MissingStat{256.22}{100.16} & \MissingStat{362.78}{40.19} & \MissingStat{355.80}{10.43} & \MissingStat{307.62}{125.43} & \MissingStat{430.42}{35.39} & \MissingStat{415.08}{11.89} & \MissingStat{355.69}{148.96} & \MissingStat{483.80}{24.15} \\*
     & MAE & \MissingStat{100.57}{3.93} & \MissingStat{99.96}{27.60} & \MissingStat{147.04}{19.57} & \MissingStat{159.52}{6.87} & \MissingStat{157.01}{55.47} & \MissingStat{244.61}{32.88} & \MissingStat{230.45}{8.78} & \MissingStat{211.80}{82.42} & \MissingStat{321.81}{33.86} & \MissingStat{300.37}{10.27} & \MissingStat{270.07}{111.51} & \MissingStat{385.30}{25.68} \\
    \multirow{2}{*}[-3pt]{\textbf{\ACRONYM{}}} & RMSE & \MissingStat{\textbf{76.41}}{11.66} & \MissingStat{\textbf{74.70}}{7.75} & \MissingStat{\textbf{96.64}}{12.40} & \MissingStat{\textbf{79.23}}{17.05} & \MissingStat{\textbf{77.44}}{14.00} & \MissingStat{\textbf{140.29}}{17.49} & \MissingStat{\textbf{83.84}}{22.02} & \MissingStat{\textbf{80.78}}{18.75} & \MissingStat{\textbf{198.75}}{20.64} & \MissingStat{\textbf{87.06}}{25.93} & \MissingStat{\textbf{83.60}}{23.76} & \MissingStat{\textbf{259.28}}{25.36} \\*
     & MAE & \MissingStat{\textbf{39.42}}{4.94} & \MissingStat{\textbf{39.43}}{4.75} & \MissingStat{\textbf{50.87}}{6.79} & \MissingStat{\textbf{43.53}}{8.79} & \MissingStat{\textbf{44.26}}{9.40} & \MissingStat{\textbf{80.64}}{11.83} & \MissingStat{\textbf{48.53}}{13.71} & \MissingStat{\textbf{49.11}}{14.25} & \MissingStat{\textbf{127.66}}{14.91} & \MissingStat{\textbf{52.77}}{18.48} & \MissingStat{\textbf{54.38}}{20.26} & \MissingStat{\textbf{189.75}}{19.17} \\
    \addlinespace[2pt]
    \midrule
    \addlinespace[3pt]
    \multicolumn{14}{@{}l}{\textbf{Persistent}} \\*
    \addlinespace[2pt]
    \multirow{2}{*}[-3pt]{DINO} & RMSE & \MissingStat{145.48}{0.42} & \MissingStat{136.96}{2.80} & \MissingStat{166.58}{1.37} & \MissingStat{162.31}{0.78} & \MissingStat{145.60}{5.59} & \MissingStat{237.38}{1.27} & \MissingStat{176.33}{1.00} & \MissingStat{157.02}{8.68} & \MissingStat{285.46}{2.60} & \MissingStat{192.13}{1.54} & \MissingStat{164.17}{11.09} & \MissingStat{343.56}{5.02} \\*
     & MAE & \MissingStat{116.95}{0.56} & \MissingStat{111.56}{1.84} & \MissingStat{127.38}{1.27} & \MissingStat{129.07}{0.35} & \MissingStat{117.90}{4.17} & \MissingStat{168.97}{1.21} & \MissingStat{140.44}{0.31} & \MissingStat{127.13}{6.78} & \MissingStat{207.41}{1.17} & \MissingStat{154.12}{0.75} & \MissingStat{133.28}{9.28} & \MissingStat{255.21}{2.27} \\
    \addlinespace[2pt]
    \multirow{2}{*}[-3pt]{TimesFM} & RMSE & \MissingStat{240.99}{0.00} & N/A & N/A & \MissingStat{330.75}{0.00} & N/A & N/A & \MissingStat{400.19}{0.00} & N/A & N/A & \MissingStat{463.63}{0.00} & N/A & N/A \\*
     & MAE & \MissingStat{119.26}{0.00} & N/A & N/A & \MissingStat{194.37}{0.00} & N/A & N/A & \MissingStat{268.14}{0.00} & N/A & N/A & \MissingStat{347.50}{0.00} & N/A & N/A \\
    \addlinespace[2pt]
    \multirow{2}{*}[-3pt]{SUNSET} & RMSE & \MissingStat{175.60}{4.31} & \MissingStat{275.73}{79.76} & \MissingStat{295.10}{78.58} & \MissingStat{217.00}{6.27} & \MissingStat{365.62}{121.45} & \MissingStat{392.95}{125.56} & \MissingStat{249.55}{8.68} & \MissingStat{408.75}{98.11} & \MissingStat{446.44}{139.99} & \MissingStat{282.59}{10.65} & \MissingStat{447.96}{93.85} & \MissingStat{484.77}{155.32} \\*
     & MAE & \MissingStat{123.00}{3.39} & \MissingStat{156.96}{16.18} & \MissingStat{179.76}{20.28} & \MissingStat{154.06}{4.03} & \MissingStat{219.54}{31.96} & \MissingStat{260.11}{47.85} & \MissingStat{183.10}{5.37} & \MissingStat{278.13}{41.38} & \MissingStat{331.78}{81.51} & \MissingStat{216.20}{6.49} & \MissingStat{336.44}{51.82} & \MissingStat{388.18}{114.45} \\
    \addlinespace[2pt]
    \multirow{2}{*}[-3pt]{FuseMoE} & RMSE & \MissingStat{\underline{106.87}}{16.01} & \MissingStat{165.39}{8.50} & \MissingStat{\underline{162.07}}{8.16} & \MissingStat{\underline{107.16}}{16.08} & \MissingStat{204.24}{6.08} & \MissingStat{\underline{210.86}}{5.38} & \MissingStat{\underline{107.25}}{16.27} & \MissingStat{239.71}{3.31} & \MissingStat{\underline{239.97}}{3.29} & \MissingStat{\underline{107.61}}{16.31} & \MissingStat{267.59}{2.47} & \MissingStat{\underline{269.79}}{0.35} \\*
     & MAE & \MissingStat{\underline{67.21}}{11.03} & \MissingStat{106.64}{9.40} & \MissingStat{\underline{103.70}}{8.94} & \MissingStat{\underline{67.54}}{11.10} & \MissingStat{143.08}{8.17} & \MissingStat{\underline{147.68}}{7.40} & \MissingStat{\underline{67.77}}{11.23} & \MissingStat{181.39}{5.15} & \MissingStat{\underline{182.15}}{5.86} & \MissingStat{\underline{68.09}}{11.28} & \MissingStat{217.73}{3.96} & \MissingStat{\underline{218.85}}{2.25} \\
    \addlinespace[2pt]
    \multirow{2}{*}[-3pt]{CoMM} & RMSE & \MissingStat{165.83}{10.74} & \MissingStat{\underline{96.45}}{11.93} & \MissingStat{181.12}{4.25} & \MissingStat{221.14}{16.07} & \MissingStat{\underline{109.41}}{19.36} & \MissingStat{281.29}{11.60} & \MissingStat{263.83}{18.93} & \MissingStat{\underline{124.48}}{28.72} & \MissingStat{343.54}{18.52} & \MissingStat{303.95}{22.60} & \MissingStat{\underline{135.22}}{32.64} & \MissingStat{406.72}{27.24} \\*
     & MAE & \MissingStat{93.98}{5.97} & \MissingStat{\underline{58.48}}{3.12} & \MissingStat{103.83}{1.61} & \MissingStat{140.72}{10.19} & \MissingStat{\underline{69.60}}{7.18} & \MissingStat{179.13}{4.94} & \MissingStat{187.53}{13.38} & \MissingStat{\underline{84.57}}{13.87} & \MissingStat{240.55}{12.30} & \MissingStat{237.26}{17.99} & \MissingStat{\underline{95.96}}{17.54} & \MissingStat{304.73}{23.14} \\
    \addlinespace[2pt]
    \multirow{2}{*}[-3pt]{SupCon} & RMSE & \MissingStat{224.33}{5.79} & \MissingStat{193.08}{68.97} & \MissingStat{275.20}{33.45} & \MissingStat{309.99}{7.87} & \MissingStat{256.05}{101.12} & \MissingStat{378.37}{28.76} & \MissingStat{375.09}{9.75} & \MissingStat{319.87}{131.96} & \MissingStat{439.20}{26.86} & \MissingStat{435.58}{11.33} & \MissingStat{360.58}{152.09} & \MissingStat{484.21}{21.82} \\*
     & MAE & \MissingStat{110.44}{2.24} & \MissingStat{98.02}{27.39} & \MissingStat{152.72}{21.19} & \MissingStat{180.24}{3.98} & \MissingStat{151.46}{54.03} & \MissingStat{251.53}{26.25} & \MissingStat{248.11}{5.81} & \MissingStat{218.20}{86.57} & \MissingStat{326.12}{28.49} & \MissingStat{321.86}{7.76} & \MissingStat{271.02}{112.91} & \MissingStat{384.44}{24.48} \\
    \multirow{2}{*}[-3pt]{\textbf{\ACRONYM{}}} & RMSE & \MissingStat{\textbf{74.96}}{12.99} & \MissingStat{\textbf{74.83}}{9.83} & \MissingStat{\textbf{98.47}}{13.76} & \MissingStat{\textbf{80.73}}{18.98} & \MissingStat{\textbf{78.73}}{16.00} & \MissingStat{\textbf{141.97}}{18.43} & \MissingStat{\textbf{84.32}}{23.80} & \MissingStat{\textbf{81.06}}{21.01} & \MissingStat{\textbf{207.46}}{22.09} & \MissingStat{\textbf{87.03}}{28.09} & \MissingStat{\textbf{84.23}}{24.79} & \MissingStat{\textbf{259.84}}{27.61} \\*
     & MAE & \MissingStat{\textbf{38.64}}{5.92} & \MissingStat{\textbf{39.54}}{6.01} & \MissingStat{\textbf{51.16}}{7.96} & \MissingStat{\textbf{44.23}}{10.74} & \MissingStat{\textbf{45.00}}{11.44} & \MissingStat{\textbf{78.38}}{12.42} & \MissingStat{\textbf{48.88}}{15.63} & \MissingStat{\textbf{49.45}}{16.64} & \MissingStat{\textbf{130.51}}{15.98} & \MissingStat{\textbf{53.04}}{21.01} & \MissingStat{\textbf{54.95}}{22.08} & \MissingStat{\textbf{186.03}}{21.11} \\
    \addlinespace[2pt]
  \end{longtable}
\endgroup

\subsection{SKIPP'D}
On SKIPP'D, the fixed readout remains comparatively stable when one input stream is retained: under 80\% persistent masking, RMSE is 3.18 for T and 3.41 for I (Table~\ref{tab:missing_skippd_detail}). Joint perturbations produce larger changes, with 80\% T\&I RMSE reaching 3.76 under random masking, 10.82 under block masking, and 11.91 under persistent masking. This pattern identifies sustained removal of complementary evidence as a limitation of the learned representation. \ACRONYM{} gives the lowest mean RMSE in 33 of 36 conditions and MAE in 35 of 36; the three RMSE exceptions occur under persistent T\&I masking at 40--80\%. At 80\%, FuseMoE obtains 11.23 versus 11.91 for \ACRONYM{}, bounding the relative stability claim under the strongest joint perturbations.

\begingroup
  \scriptsize
  \captionsetup{font=small,justification=raggedright,singlelinecheck=false}
  \setlength{\LTcapwidth}{\textwidth}
  \setlength{\tabcolsep}{1.8pt}
  \renewcommand{\arraystretch}{1.05}
  \setlength{\MissingResultWidth}{\dimexpr(\textwidth-62pt-26\tabcolsep-15pt)/12\relax}
  \begin{longtable}{@{}>{\raggedright\arraybackslash}p{40pt}p{22pt}*{3}{>{\raggedleft\arraybackslash}p{\MissingResultWidth}}@{\hspace{\dimexpr2\tabcolsep+5pt\relax}}*{3}{>{\raggedleft\arraybackslash}p{\MissingResultWidth}}@{\hspace{\dimexpr2\tabcolsep+5pt\relax}}*{3}{>{\raggedleft\arraybackslash}p{\MissingResultWidth}}@{\hspace{\dimexpr2\tabcolsep+5pt\relax}}*{3}{>{\raggedleft\arraybackslash}p{\MissingResultWidth}}@{}}
  \caption{\textbf{Stage-I representation stability on SKIPP'D.} RMSE and MAE ($\downarrow$) from fixed prediction readouts, in kW. Means are shown above sample standard deviations; best and second-best means are \textbf{bold} and \underline{underlined}.}\label{tab:missing_skippd_detail}\\
    \toprule
    \multirow{2}{*}{\textbf{Method}} & \multirow{2}{*}{\textbf{Metric}}
      & \multicolumn{3}{c}{\textbf{20\%}} & \multicolumn{3}{c}{\textbf{40\%}}
      & \multicolumn{3}{c}{\textbf{60\%}} & \multicolumn{3}{c}{\textbf{80\%}} \\
    \cmidrule(lr){3-5}\cmidrule(lr){6-8}\cmidrule(lr){9-11}\cmidrule(l){12-14}
      & & \multicolumn{1}{c}{T} & \multicolumn{1}{c}{I} & \multicolumn{1}{c}{T\&I} & \multicolumn{1}{c}{T} & \multicolumn{1}{c}{I} & \multicolumn{1}{c}{T\&I} & \multicolumn{1}{c}{T} & \multicolumn{1}{c}{I} & \multicolumn{1}{c}{T\&I} & \multicolumn{1}{c}{T} & \multicolumn{1}{c}{I} & \multicolumn{1}{c}{T\&I} \\
    \midrule
    \endfirsthead
    \caption[]{Stage-I representation stability on SKIPP'D (continued).}\\
    \toprule
    \multirow{2}{*}{\textbf{Method}} & \multirow{2}{*}{\textbf{Metric}}
      & \multicolumn{3}{c}{\textbf{20\%}} & \multicolumn{3}{c}{\textbf{40\%}}
      & \multicolumn{3}{c}{\textbf{60\%}} & \multicolumn{3}{c}{\textbf{80\%}} \\
    \cmidrule(lr){3-5}\cmidrule(lr){6-8}\cmidrule(lr){9-11}\cmidrule(l){12-14}
      & & \multicolumn{1}{c}{T} & \multicolumn{1}{c}{I} & \multicolumn{1}{c}{T\&I} & \multicolumn{1}{c}{T} & \multicolumn{1}{c}{I} & \multicolumn{1}{c}{T\&I} & \multicolumn{1}{c}{T} & \multicolumn{1}{c}{I} & \multicolumn{1}{c}{T\&I} & \multicolumn{1}{c}{T} & \multicolumn{1}{c}{I} & \multicolumn{1}{c}{T\&I} \\
    \midrule
    \endhead
    \midrule
    \endfoot
    \bottomrule

    \endlastfoot
    \addlinespace[3pt]
    \multicolumn{14}{@{}l}{\textbf{Random}} \\*
    \addlinespace[2pt]
    \multirow{2}{*}[-3pt]{DINO} & RMSE & \MissingStat{3.97}{0.05} & \MissingStat{3.98}{0.06} & \MissingStat{\underline{4.59}}{0.04} & \MissingStat{4.61}{0.04} & \MissingStat{4.59}{0.06} & \MissingStat{\underline{6.47}}{0.14} & \MissingStat{5.43}{0.09} & \MissingStat{5.58}{0.11} & \MissingStat{\underline{9.15}}{0.30} & \MissingStat{6.31}{0.16} & \MissingStat{7.15}{0.16} & \MissingStat{12.27}{0.38} \\*
     & MAE & \MissingStat{3.13}{0.06} & \MissingStat{3.10}{0.08} & \MissingStat{3.65}{0.05} & \MissingStat{3.69}{0.04} & \MissingStat{3.62}{0.07} & \MissingStat{\underline{5.23}}{0.12} & \MissingStat{4.43}{0.10} & \MissingStat{4.47}{0.11} & \MissingStat{\underline{7.49}}{0.30} & \MissingStat{5.20}{0.16} & \MissingStat{5.92}{0.18} & \MissingStat{10.43}{0.40} \\
    \addlinespace[2pt]
    \multirow{2}{*}[-3pt]{TimesFM} & RMSE & \MissingStat{3.93}{0.00} & N/A & N/A & \MissingStat{6.94}{0.00} & N/A & N/A & \MissingStat{12.11}{0.00} & N/A & N/A & \MissingStat{14.59}{0.00} & N/A & N/A \\*
     & MAE & \MissingStat{\underline{2.36}}{0.00} & N/A & N/A & \MissingStat{4.73}{0.00} & N/A & N/A & \MissingStat{9.88}{0.00} & N/A & N/A & \MissingStat{12.65}{0.00} & N/A & N/A \\
    \addlinespace[2pt]
    \multirow{2}{*}[-3pt]{SUNSET} & RMSE & \MissingStat{4.79}{0.27} & \MissingStat{5.15}{0.53} & \MissingStat{5.89}{0.67} & \MissingStat{5.77}{0.63} & \MissingStat{6.67}{0.83} & \MissingStat{8.23}{1.12} & \MissingStat{7.03}{1.17} & \MissingStat{8.73}{0.94} & \MissingStat{11.23}{1.45} & \MissingStat{8.60}{1.95} & \MissingStat{11.00}{2.31} & \MissingStat{13.68}{0.80} \\*
     & MAE & \MissingStat{3.83}{0.10} & \MissingStat{3.91}{0.44} & \MissingStat{4.60}{0.44} & \MissingStat{4.72}{0.46} & \MissingStat{5.07}{0.54} & \MissingStat{6.56}{0.74} & \MissingStat{5.83}{0.96} & \MissingStat{6.78}{0.62} & \MissingStat{9.21}{1.35} & \MissingStat{7.20}{1.66} & \MissingStat{9.01}{2.20} & \MissingStat{11.66}{0.85} \\
    \addlinespace[2pt]
    \multirow{2}{*}[-3pt]{FuseMoE} & RMSE & \MissingStat{\underline{3.67}}{0.21} & \MissingStat{3.79}{0.54} & \MissingStat{4.68}{0.63} & \MissingStat{4.83}{0.39} & \MissingStat{4.85}{1.28} & \MissingStat{7.39}{1.20} & \MissingStat{6.49}{0.57} & \MissingStat{6.07}{1.96} & \MissingStat{10.50}{1.34} & \MissingStat{8.42}{0.73} & \MissingStat{7.15}{2.28} & \MissingStat{12.97}{0.98} \\*
     & MAE & \MissingStat{2.53}{0.19} & \MissingStat{2.51}{0.63} & \MissingStat{\underline{3.55}}{0.61} & \MissingStat{3.72}{0.36} & \MissingStat{3.68}{1.30} & \MissingStat{6.16}{1.09} & \MissingStat{5.33}{0.53} & \MissingStat{4.91}{1.86} & \MissingStat{8.99}{1.24} & \MissingStat{7.15}{0.68} & \MissingStat{5.92}{2.08} & \MissingStat{11.18}{0.95} \\
    \addlinespace[2pt]
    \multirow{2}{*}[-3pt]{CoMM} & RMSE & \MissingStat{4.55}{1.22} & \MissingStat{3.53}{0.20} & \MissingStat{5.46}{1.35} & \MissingStat{5.77}{1.93} & \MissingStat{4.55}{0.87} & \MissingStat{7.83}{1.47} & \MissingStat{6.77}{2.02} & \MissingStat{5.77}{1.49} & \MissingStat{9.80}{0.68} & \MissingStat{7.17}{1.64} & \MissingStat{7.00}{1.92} & \MissingStat{\underline{10.98}}{0.96} \\*
     & MAE & \MissingStat{3.43}{1.05} & \MissingStat{2.40}{0.27} & \MissingStat{4.25}{1.08} & \MissingStat{4.56}{1.65} & \MissingStat{3.48}{0.89} & \MissingStat{6.19}{1.14} & \MissingStat{5.46}{1.74} & \MissingStat{4.65}{1.42} & \MissingStat{7.76}{0.63} & \MissingStat{5.83}{1.47} & \MissingStat{5.77}{1.84} & \MissingStat{\underline{8.89}}{1.00} \\
    \addlinespace[2pt]
    \multirow{2}{*}[-3pt]{SupCon} & RMSE & \MissingStat{3.74}{0.56} & \MissingStat{\underline{3.35}}{0.05} & \MissingStat{5.58}{0.92} & \MissingStat{\underline{4.26}}{0.85} & \MissingStat{\underline{4.24}}{0.20} & \MissingStat{8.35}{1.22} & \MissingStat{\underline{4.92}}{1.04} & \MissingStat{\underline{5.46}}{0.61} & \MissingStat{10.40}{1.77} & \MissingStat{\underline{6.18}}{0.81} & \MissingStat{\underline{6.58}}{1.08} & \MissingStat{11.43}{2.39} \\*
     & MAE & \MissingStat{2.54}{0.59} & \MissingStat{\underline{2.15}}{0.12} & \MissingStat{4.32}{0.81} & \MissingStat{\underline{3.04}}{0.88} & \MissingStat{\underline{3.24}}{0.11} & \MissingStat{6.95}{1.01} & \MissingStat{\underline{3.66}}{1.07} & \MissingStat{\underline{4.46}}{0.52} & \MissingStat{8.78}{1.52} & \MissingStat{\underline{4.73}}{0.88} & \MissingStat{\underline{5.49}}{1.00} & \MissingStat{9.69}{2.20} \\
    \multirow{2}{*}[-3pt]{\textbf{\ACRONYM{}}} & RMSE & \MissingStat{\textbf{2.92}}{0.04} & \MissingStat{\textbf{2.91}}{0.04} & \MissingStat{\textbf{2.94}}{0.05} & \MissingStat{\textbf{2.94}}{0.04} & \MissingStat{\textbf{2.95}}{0.03} & \MissingStat{\textbf{2.96}}{0.04} & \MissingStat{\textbf{2.96}}{0.04} & \MissingStat{\textbf{2.96}}{0.08} & \MissingStat{\textbf{3.04}}{0.04} & \MissingStat{\textbf{3.09}}{0.04} & \MissingStat{\textbf{3.07}}{0.05} & \MissingStat{\textbf{3.76}}{0.01} \\*
     & MAE & \MissingStat{\textbf{1.53}}{0.04} & \MissingStat{\textbf{1.52}}{0.04} & \MissingStat{\textbf{1.53}}{0.05} & \MissingStat{\textbf{1.54}}{0.04} & \MissingStat{\textbf{1.53}}{0.04} & \MissingStat{\textbf{1.54}}{0.05} & \MissingStat{\textbf{1.55}}{0.04} & \MissingStat{\textbf{1.64}}{0.05} & \MissingStat{\textbf{1.57}}{0.03} & \MissingStat{\textbf{1.87}}{0.03} & \MissingStat{\textbf{1.72}}{0.03} & \MissingStat{\textbf{1.95}}{0.03} \\
    \addlinespace[2pt]
    \midrule
    \addlinespace[3pt]
    \multicolumn{14}{@{}l}{\textbf{Block}} \\*
    \addlinespace[2pt]
    \multirow{2}{*}[-3pt]{DINO} & RMSE & \MissingStat{\underline{4.72}}{0.03} & \MissingStat{5.09}{0.10} & \MissingStat{6.03}{0.07} & \MissingStat{\underline{5.53}}{0.12} & \MissingStat{6.35}{0.12} & \MissingStat{8.86}{0.09} & \MissingStat{\underline{5.86}}{0.16} & \MissingStat{7.43}{0.15} & \MissingStat{10.74}{0.09} & \MissingStat{\underline{6.63}}{0.22} & \MissingStat{8.55}{0.18} & \MissingStat{12.87}{0.07} \\*
     & MAE & \MissingStat{3.45}{0.05} & \MissingStat{3.66}{0.09} & \MissingStat{4.37}{0.06} & \MissingStat{\underline{4.22}}{0.05} & \MissingStat{4.90}{0.10} & \MissingStat{6.64}{0.07} & \MissingStat{\underline{4.54}}{0.12} & \MissingStat{5.89}{0.12} & \MissingStat{8.68}{0.08} & \MissingStat{\underline{5.35}}{0.18} & \MissingStat{7.13}{0.15} & \MissingStat{10.75}{0.07} \\
    \addlinespace[2pt]
    \multirow{2}{*}[-3pt]{TimesFM} & RMSE & \MissingStat{7.70}{0.00} & N/A & N/A & \MissingStat{10.31}{0.00} & N/A & N/A & \MissingStat{11.45}{0.00} & N/A & N/A & \MissingStat{13.29}{0.00} & N/A & N/A \\*
     & MAE & \MissingStat{4.33}{0.00} & N/A & N/A & \MissingStat{6.72}{0.00} & N/A & N/A & \MissingStat{8.34}{0.00} & N/A & N/A & \MissingStat{10.67}{0.00} & N/A & N/A \\
    \addlinespace[2pt]
    \multirow{2}{*}[-3pt]{SUNSET} & RMSE & \MissingStat{5.95}{0.93} & \MissingStat{5.68}{0.97} & \MissingStat{7.01}{0.28} & \MissingStat{7.54}{1.66} & \MissingStat{7.00}{1.69} & \MissingStat{9.71}{0.78} & \MissingStat{8.22}{1.96} & \MissingStat{7.71}{2.49} & \MissingStat{10.87}{1.05} & \MissingStat{9.37}{2.45} & \MissingStat{8.21}{3.46} & \MissingStat{12.03}{1.36} \\*
     & MAE & \MissingStat{4.23}{0.35} & \MissingStat{4.05}{0.68} & \MissingStat{5.08}{0.24} & \MissingStat{5.49}{0.88} & \MissingStat{5.14}{1.45} & \MissingStat{7.21}{0.70} & \MissingStat{6.33}{1.36} & \MissingStat{5.85}{2.19} & \MissingStat{8.53}{1.14} & \MissingStat{7.57}{1.90} & \MissingStat{6.49}{3.22} & \MissingStat{9.80}{1.47} \\
    \addlinespace[2pt]
    \multirow{2}{*}[-3pt]{FuseMoE} & RMSE & \MissingStat{5.34}{0.36} & \MissingStat{\underline{3.61}}{0.24} & \MissingStat{\underline{5.62}}{0.07} & \MissingStat{6.89}{0.53} & \MissingStat{\underline{4.00}}{0.45} & \MissingStat{\underline{8.17}}{0.03} & \MissingStat{7.86}{0.60} & \MissingStat{\underline{4.21}}{0.59} & \MissingStat{\underline{9.51}}{0.20} & \MissingStat{9.09}{0.70} & \MissingStat{\underline{4.24}}{0.52} & \MissingStat{\underline{11.17}}{0.51} \\*
     & MAE & \MissingStat{3.15}{0.20} & \MissingStat{\underline{2.21}}{0.17} & \MissingStat{\underline{3.52}}{0.08} & \MissingStat{4.63}{0.36} & \MissingStat{\underline{2.64}}{0.35} & \MissingStat{\underline{5.66}}{0.16} & \MissingStat{5.80}{0.47} & \MissingStat{\underline{2.85}}{0.45} & \MissingStat{\underline{7.12}}{0.11} & \MissingStat{7.30}{0.60} & \MissingStat{\underline{3.08}}{0.48} & \MissingStat{\underline{8.87}}{0.41} \\
    \addlinespace[2pt]
    \multirow{2}{*}[-3pt]{CoMM} & RMSE & \MissingStat{5.00}{0.41} & \MissingStat{4.46}{0.71} & \MissingStat{5.68}{0.59} & \MissingStat{6.77}{0.64} & \MissingStat{5.46}{1.20} & \MissingStat{8.53}{1.07} & \MissingStat{7.47}{0.84} & \MissingStat{6.21}{1.54} & \MissingStat{9.87}{1.31} & \MissingStat{8.69}{1.02} & \MissingStat{7.20}{1.86} & \MissingStat{11.48}{1.57} \\*
     & MAE & \MissingStat{\underline{3.00}}{0.21} & \MissingStat{2.67}{0.33} & \MissingStat{3.61}{0.36} & \MissingStat{4.60}{0.40} & \MissingStat{3.75}{0.85} & \MissingStat{6.28}{0.87} & \MissingStat{5.52}{0.65} & \MissingStat{4.52}{1.23} & \MissingStat{7.78}{1.24} & \MissingStat{6.99}{0.86} & \MissingStat{5.65}{1.66} & \MissingStat{9.40}{1.54} \\
    \addlinespace[2pt]
    \multirow{2}{*}[-3pt]{SupCon} & RMSE & \MissingStat{5.96}{0.12} & \MissingStat{4.18}{0.48} & \MissingStat{5.95}{0.49} & \MissingStat{8.51}{0.13} & \MissingStat{5.08}{0.77} & \MissingStat{9.20}{0.85} & \MissingStat{9.57}{0.17} & \MissingStat{5.86}{1.07} & \MissingStat{10.55}{1.17} & \MissingStat{11.53}{0.23} & \MissingStat{6.71}{1.32} & \MissingStat{11.88}{1.52} \\*
     & MAE & \MissingStat{3.23}{0.09} & \MissingStat{2.49}{0.23} & \MissingStat{3.65}{0.30} & \MissingStat{5.30}{0.08} & \MissingStat{3.50}{0.52} & \MissingStat{6.61}{0.69} & \MissingStat{6.70}{0.09} & \MissingStat{4.27}{0.81} & \MissingStat{8.27}{1.14} & \MissingStat{8.93}{0.18} & \MissingStat{5.31}{1.11} & \MissingStat{9.72}{1.51} \\
    \multirow{2}{*}[-3pt]{\textbf{\ACRONYM{}}} & RMSE & \MissingStat{\textbf{2.99}}{0.17} & \MissingStat{\textbf{3.04}}{0.04} & \MissingStat{\textbf{4.08}}{0.10} & \MissingStat{\textbf{3.08}}{0.41} & \MissingStat{\textbf{3.12}}{0.11} & \MissingStat{\textbf{6.35}}{0.23} & \MissingStat{\textbf{3.13}}{0.37} & \MissingStat{\textbf{3.23}}{0.14} & \MissingStat{\textbf{8.67}}{0.26} & \MissingStat{\textbf{3.15}}{0.50} & \MissingStat{\textbf{3.31}}{0.20} & \MissingStat{\textbf{10.82}}{0.46} \\*
     & MAE & \MissingStat{\textbf{1.69}}{0.07} & \MissingStat{\textbf{1.74}}{0.03} & \MissingStat{\textbf{2.25}}{0.04} & \MissingStat{\textbf{1.83}}{0.17} & \MissingStat{\textbf{1.85}}{0.08} & \MissingStat{\textbf{3.68}}{0.20} & \MissingStat{\textbf{1.90}}{0.20} & \MissingStat{\textbf{1.97}}{0.10} & \MissingStat{\textbf{5.55}}{0.17} & \MissingStat{\textbf{1.94}}{0.33} & \MissingStat{\textbf{2.07}}{0.20} & \MissingStat{\textbf{8.34}}{0.32} \\
    \addlinespace[2pt]
    \midrule
    \addlinespace[3pt]
    \multicolumn{14}{@{}l}{\textbf{Persistent}} \\*
    \addlinespace[2pt]
    \multirow{2}{*}[-3pt]{DINO} & RMSE & \MissingStat{\underline{4.68}}{0.11} & \MissingStat{5.65}{0.12} & \MissingStat{6.87}{0.06} & \MissingStat{\underline{5.65}}{0.11} & \MissingStat{6.69}{0.14} & \MissingStat{8.39}{0.08} & \MissingStat{\underline{6.37}}{0.18} & \MissingStat{7.96}{0.18} & \MissingStat{10.82}{0.07} & \MissingStat{\underline{6.72}}{0.27} & \MissingStat{8.82}{0.19} & \MissingStat{13.05}{0.04} \\*
     & MAE & \MissingStat{3.63}{0.05} & \MissingStat{4.18}{0.11} & \MissingStat{4.84}{0.07} & \MissingStat{\underline{4.21}}{0.05} & \MissingStat{5.16}{0.11} & \MissingStat{6.47}{0.09} & \MissingStat{\underline{4.94}}{0.12} & \MissingStat{6.33}{0.15} & \MissingStat{8.74}{0.08} & \MissingStat{\underline{5.53}}{0.22} & \MissingStat{7.35}{0.15} & \MissingStat{10.99}{0.06} \\
    \addlinespace[2pt]
    \multirow{2}{*}[-3pt]{TimesFM} & RMSE & \MissingStat{7.99}{0.00} & N/A & N/A & \MissingStat{9.84}{0.00} & N/A & N/A & \MissingStat{12.11}{0.00} & N/A & N/A & \MissingStat{13.73}{0.00} & N/A & N/A \\*
     & MAE & \MissingStat{4.68}{0.00} & N/A & N/A & \MissingStat{6.45}{0.00} & N/A & N/A & \MissingStat{8.83}{0.00} & N/A & N/A & \MissingStat{11.25}{0.00} & N/A & N/A \\
    \addlinespace[2pt]
    \multirow{2}{*}[-3pt]{SUNSET} & RMSE & \MissingStat{6.36}{1.18} & \MissingStat{5.27}{1.86} & \MissingStat{6.82}{0.95} & \MissingStat{7.44}{1.73} & \MissingStat{5.89}{2.73} & \MissingStat{8.71}{0.81} & \MissingStat{8.85}{2.27} & \MissingStat{6.57}{3.85} & \MissingStat{10.37}{1.26} & \MissingStat{9.79}{2.64} & \MissingStat{7.05}{4.53} & \MissingStat{12.03}{1.30} \\*
     & MAE & \MissingStat{4.61}{0.48} & \MissingStat{3.95}{1.23} & \MissingStat{4.81}{0.80} & \MissingStat{5.50}{1.01} & \MissingStat{4.55}{1.97} & \MissingStat{6.59}{0.79} & \MissingStat{6.73}{1.52} & \MissingStat{5.23}{3.02} & \MissingStat{8.17}{1.31} & \MissingStat{7.99}{2.09} & \MissingStat{5.86}{3.82} & \MissingStat{9.90}{1.38} \\
    \addlinespace[2pt]
    \multirow{2}{*}[-3pt]{FuseMoE} & RMSE & \MissingStat{5.56}{0.36} & \MissingStat{\underline{3.33}}{0.09} & \MissingStat{\underline{5.69}}{0.24} & \MissingStat{7.28}{0.45} & \MissingStat{\underline{3.49}}{0.15} & \MissingStat{\textbf{7.40}}{0.38} & \MissingStat{8.52}{0.59} & \MissingStat{\underline{3.57}}{0.16} & \MissingStat{\textbf{9.12}}{0.58} & \MissingStat{9.30}{0.76} & \MissingStat{\underline{3.68}}{0.21} & \MissingStat{\textbf{11.23}}{0.74} \\*
     & MAE & \MissingStat{3.55}{0.19} & \MissingStat{\underline{2.07}}{0.09} & \MissingStat{\underline{3.29}}{0.10} & \MissingStat{4.81}{0.32} & \MissingStat{\underline{2.28}}{0.17} & \MissingStat{\underline{5.14}}{0.20} & \MissingStat{6.26}{0.44} & \MissingStat{\underline{2.51}}{0.22} & \MissingStat{\underline{6.80}}{0.35} & \MissingStat{7.71}{0.64} & \MissingStat{\underline{2.64}}{0.28} & \MissingStat{\textbf{9.04}}{0.59} \\
    \addlinespace[2pt]
    \multirow{2}{*}[-3pt]{CoMM} & RMSE & \MissingStat{5.55}{0.39} & \MissingStat{4.77}{0.86} & \MissingStat{6.31}{0.87} & \MissingStat{6.87}{0.77} & \MissingStat{5.72}{1.22} & \MissingStat{8.20}{1.21} & \MissingStat{8.12}{0.99} & \MissingStat{6.65}{1.66} & \MissingStat{9.94}{1.48} & \MissingStat{9.07}{1.06} & \MissingStat{7.25}{1.93} & \MissingStat{\underline{11.71}}{1.71} \\*
     & MAE & \MissingStat{\underline{3.54}}{0.19} & \MissingStat{2.96}{0.47} & \MissingStat{3.94}{0.52} & \MissingStat{4.56}{0.50} & \MissingStat{3.89}{0.83} & \MissingStat{6.11}{1.00} & \MissingStat{5.98}{0.76} & \MissingStat{4.86}{1.28} & \MissingStat{7.87}{1.42} & \MissingStat{7.50}{0.96} & \MissingStat{5.55}{1.70} & \MissingStat{9.77}{1.75} \\
    \addlinespace[2pt]
    \multirow{2}{*}[-3pt]{SupCon} & RMSE & \MissingStat{7.21}{0.12} & \MissingStat{4.48}{0.60} & \MissingStat{6.70}{0.58} & \MissingStat{8.88}{0.19} & \MissingStat{5.29}{0.82} & \MissingStat{9.29}{0.67} & \MissingStat{11.01}{0.22} & \MissingStat{6.18}{1.22} & \MissingStat{10.82}{1.03} & \MissingStat{12.46}{0.25} & \MissingStat{6.76}{1.45} & \MissingStat{12.38}{1.41} \\*
     & MAE & \MissingStat{4.17}{0.03} & \MissingStat{2.76}{0.34} & \MissingStat{4.01}{0.38} & \MissingStat{5.69}{0.14} & \MissingStat{3.62}{0.55} & \MissingStat{6.72}{0.61} & \MissingStat{7.86}{0.18} & \MissingStat{4.55}{0.90} & \MissingStat{8.44}{1.03} & \MissingStat{10.04}{0.26} & \MissingStat{5.22}{1.23} & \MissingStat{10.31}{1.47} \\
    \multirow{2}{*}[-3pt]{\textbf{\ACRONYM{}}} & RMSE & \MissingStat{\textbf{2.98}}{0.34} & \MissingStat{\textbf{3.04}}{0.07} & \MissingStat{\textbf{4.55}}{0.05} & \MissingStat{\textbf{3.03}}{0.32} & \MissingStat{\textbf{3.24}}{0.17} & \MissingStat{\underline{7.91}}{0.25} & \MissingStat{\textbf{3.14}}{0.47} & \MissingStat{\textbf{3.32}}{0.19} & \MissingStat{\underline{9.23}}{0.39} & \MissingStat{\textbf{3.18}}{0.60} & \MissingStat{\textbf{3.41}}{0.23} & \MissingStat{11.91}{0.59} \\*
     & MAE & \MissingStat{\textbf{1.69}}{0.12} & \MissingStat{\textbf{1.79}}{0.05} & \MissingStat{\textbf{2.43}}{0.10} & \MissingStat{\textbf{1.76}}{0.16} & \MissingStat{\textbf{1.89}}{0.13} & \MissingStat{\textbf{4.54}}{0.22} & \MissingStat{\textbf{1.90}}{0.29} & \MissingStat{\textbf{2.03}}{0.19} & \MissingStat{\textbf{6.06}}{0.25} & \MissingStat{\textbf{1.95}}{0.43} & \MissingStat{\textbf{2.14}}{0.23} & \MissingStat{\underline{9.73}}{0.49} \\
    \addlinespace[2pt]
  \end{longtable}
\endgroup

\subsection{SIRTA}
SIRTA shows the same dependence on the availability of complementary evidence (Table~\ref{tab:missing_sirta_detail}). At 80\% masking, T-only and I-only RMSEs lie between 112.54 and 121.39 across the three patterns. For T\&I, RMSE is 122.28 under random masking, 212.36 under block masking, and 201.86 under persistent masking. These readout errors indicate that the Stage~I representations preserve more task-relevant information when one history remains intact. \ACRONYM{} gives the lowest mean RMSE and MAE in all 36 conditions, although the persistent 80\% T\&I margin over FuseMoE is small (201.86 versus 206.58). The evidence supports representation stability under partial input perturbations, with sensitivity increasing when sustained gaps affect both histories.

\begingroup
  \scriptsize
  \captionsetup{font=small,justification=raggedright,singlelinecheck=false}
  \setlength{\LTcapwidth}{\textwidth}
  \setlength{\tabcolsep}{1.8pt}
  \renewcommand{\arraystretch}{1.05}
  \setlength{\MissingResultWidth}{\dimexpr(\textwidth-62pt-26\tabcolsep-15pt)/12\relax}
  \begin{longtable}{@{}>{\raggedright\arraybackslash}p{40pt}p{22pt}*{3}{>{\raggedleft\arraybackslash}p{\MissingResultWidth}}@{\hspace{\dimexpr2\tabcolsep+5pt\relax}}*{3}{>{\raggedleft\arraybackslash}p{\MissingResultWidth}}@{\hspace{\dimexpr2\tabcolsep+5pt\relax}}*{3}{>{\raggedleft\arraybackslash}p{\MissingResultWidth}}@{\hspace{\dimexpr2\tabcolsep+5pt\relax}}*{3}{>{\raggedleft\arraybackslash}p{\MissingResultWidth}}@{}}
  \caption{\textbf{Stage-I representation stability on SIRTA.} RMSE and MAE ($\downarrow$) from fixed prediction readouts, in W\,m$^{-2}$. Means are shown above sample standard deviations; best and second-best means are \textbf{bold} and \underline{underlined}.}\label{tab:missing_sirta_detail}\\
    \toprule
    \multirow{2}{*}{\textbf{Method}} & \multirow{2}{*}{\textbf{Metric}}
      & \multicolumn{3}{c}{\textbf{20\%}} & \multicolumn{3}{c}{\textbf{40\%}}
      & \multicolumn{3}{c}{\textbf{60\%}} & \multicolumn{3}{c}{\textbf{80\%}} \\
    \cmidrule(lr){3-5}\cmidrule(lr){6-8}\cmidrule(lr){9-11}\cmidrule(l){12-14}
      & & \multicolumn{1}{c}{T} & \multicolumn{1}{c}{I} & \multicolumn{1}{c}{T\&I} & \multicolumn{1}{c}{T} & \multicolumn{1}{c}{I} & \multicolumn{1}{c}{T\&I} & \multicolumn{1}{c}{T} & \multicolumn{1}{c}{I} & \multicolumn{1}{c}{T\&I} & \multicolumn{1}{c}{T} & \multicolumn{1}{c}{I} & \multicolumn{1}{c}{T\&I} \\
    \midrule
    \endfirsthead
    \caption[]{Stage-I representation stability on SIRTA (continued).}\\
    \toprule
    \multirow{2}{*}{\textbf{Method}} & \multirow{2}{*}{\textbf{Metric}}
      & \multicolumn{3}{c}{\textbf{20\%}} & \multicolumn{3}{c}{\textbf{40\%}}
      & \multicolumn{3}{c}{\textbf{60\%}} & \multicolumn{3}{c}{\textbf{80\%}} \\
    \cmidrule(lr){3-5}\cmidrule(lr){6-8}\cmidrule(lr){9-11}\cmidrule(l){12-14}
      & & \multicolumn{1}{c}{T} & \multicolumn{1}{c}{I} & \multicolumn{1}{c}{T\&I} & \multicolumn{1}{c}{T} & \multicolumn{1}{c}{I} & \multicolumn{1}{c}{T\&I} & \multicolumn{1}{c}{T} & \multicolumn{1}{c}{I} & \multicolumn{1}{c}{T\&I} & \multicolumn{1}{c}{T} & \multicolumn{1}{c}{I} & \multicolumn{1}{c}{T\&I} \\
    \midrule
    \endhead
    \midrule
    \endfoot
    \bottomrule

    \endlastfoot
    \addlinespace[3pt]
    \multicolumn{14}{@{}l}{\textbf{Random}} \\*
    \addlinespace[2pt]
    \multirow{2}{*}[-3pt]{DINO} & RMSE & \MissingStat{127.98}{1.55} & \MissingStat{131.32}{1.81} & \MissingStat{\underline{139.92}}{2.73} & \MissingStat{135.93}{2.49} & \MissingStat{143.81}{3.38} & \MissingStat{173.34}{4.04} & \MissingStat{149.06}{3.68} & \MissingStat{161.84}{8.53} & \MissingStat{219.89}{11.78} & \MissingStat{164.82}{5.18} & \MissingStat{200.16}{20.90} & \MissingStat{290.02}{24.56} \\*
     & MAE & \MissingStat{93.77}{2.30} & \MissingStat{95.51}{3.94} & \MissingStat{100.34}{3.63} & \MissingStat{98.61}{2.63} & \MissingStat{101.32}{4.25} & \MissingStat{117.86}{2.82} & \MissingStat{105.74}{3.29} & \MissingStat{109.53}{2.29} & \MissingStat{147.74}{6.13} & \MissingStat{114.51}{4.30} & \MissingStat{136.50}{17.31} & \MissingStat{203.32}{22.68} \\
    \addlinespace[2pt]
    \multirow{2}{*}[-3pt]{TimesFM} & RMSE & \MissingStat{139.37}{0.00} & N/A & N/A & \MissingStat{184.21}{0.00} & N/A & N/A & \MissingStat{288.94}{0.00} & N/A & N/A & \MissingStat{344.05}{0.00} & N/A & N/A \\*
     & MAE & \MissingStat{75.49}{0.00} & N/A & N/A & \MissingStat{110.06}{0.00} & N/A & N/A & \MissingStat{196.80}{0.00} & N/A & N/A & \MissingStat{249.82}{0.00} & N/A & N/A \\
    \addlinespace[2pt]
    \multirow{2}{*}[-3pt]{SUNSET} & RMSE & \MissingStat{137.65}{4.43} & N/A & N/A & \MissingStat{144.24}{7.28} & N/A & N/A & \MissingStat{152.46}{10.77} & N/A & N/A & \MissingStat{160.45}{13.96} & N/A & N/A \\*
     & MAE & \MissingStat{92.19}{2.15} & N/A & N/A & \MissingStat{96.12}{3.61} & N/A & N/A & \MissingStat{100.76}{5.53} & N/A & N/A & \MissingStat{105.59}{7.62} & N/A & N/A \\
    \addlinespace[2pt]
    \multirow{2}{*}[-3pt]{FuseMoE} & RMSE & \MissingStat{\underline{122.83}}{1.97} & \MissingStat{151.44}{24.17} & \MissingStat{163.43}{23.04} & \MissingStat{\underline{131.92}}{4.69} & \MissingStat{189.78}{40.02} & \MissingStat{222.93}{30.55} & \MissingStat{149.52}{11.40} & \MissingStat{220.38}{41.35} & \MissingStat{273.85}{19.48} & \MissingStat{171.95}{21.00} & \MissingStat{247.06}{35.11} & \MissingStat{314.99}{5.48} \\*
     & MAE & \MissingStat{\underline{73.27}}{2.83} & \MissingStat{94.11}{15.33} & \MissingStat{104.73}{13.92} & \MissingStat{\underline{82.90}}{6.95} & \MissingStat{123.65}{26.69} & \MissingStat{151.64}{18.86} & \MissingStat{98.76}{12.35} & \MissingStat{147.21}{28.65} & \MissingStat{193.03}{11.87} & \MissingStat{117.22}{19.21} & \MissingStat{168.39}{26.81} & \MissingStat{224.55}{5.02} \\
    \addlinespace[2pt]
    \multirow{2}{*}[-3pt]{CoMM} & RMSE & \MissingStat{127.13}{8.16} & \MissingStat{129.27}{6.61} & \MissingStat{141.36}{16.88} & \MissingStat{132.03}{6.06} & \MissingStat{145.67}{3.66} & \MissingStat{174.68}{16.70} & \MissingStat{\underline{132.73}}{5.29} & \MissingStat{162.83}{18.02} & \MissingStat{205.00}{12.53} & \MissingStat{\underline{142.31}}{10.02} & \MissingStat{182.75}{29.57} & \MissingStat{238.44}{30.52} \\*
     & MAE & \MissingStat{85.06}{10.56} & \MissingStat{83.31}{3.61} & \MissingStat{93.09}{11.54} & \MissingStat{90.67}{8.20} & \MissingStat{96.95}{3.66} & \MissingStat{114.89}{11.52} & \MissingStat{\underline{89.89}}{1.04} & \MissingStat{111.51}{13.52} & \MissingStat{135.49}{12.20} & \MissingStat{\underline{93.83}}{8.52} & \MissingStat{126.77}{21.06} & \MissingStat{160.48}{30.17} \\
    \addlinespace[2pt]
    \multirow{2}{*}[-3pt]{SupCon} & RMSE & \MissingStat{130.22}{4.11} & \MissingStat{\underline{116.44}}{3.54} & \MissingStat{142.04}{15.21} & \MissingStat{139.48}{5.56} & \MissingStat{\underline{135.67}}{10.75} & \MissingStat{\underline{167.07}}{31.16} & \MissingStat{150.86}{5.74} & \MissingStat{\underline{155.97}}{24.50} & \MissingStat{\underline{187.46}}{40.73} & \MissingStat{177.85}{5.29} & \MissingStat{\underline{171.77}}{39.49} & \MissingStat{\underline{214.18}}{42.01} \\*
     & MAE & \MissingStat{79.48}{2.35} & \MissingStat{\underline{69.94}}{1.45} & \MissingStat{\underline{88.35}}{9.63} & \MissingStat{87.71}{4.11} & \MissingStat{\underline{87.70}}{10.40} & \MissingStat{\underline{106.76}}{20.55} & \MissingStat{96.76}{4.88} & \MissingStat{\underline{107.67}}{28.71} & \MissingStat{\underline{122.06}}{26.22} & \MissingStat{116.14}{6.27} & \MissingStat{\underline{125.40}}{51.65} & \MissingStat{\underline{142.45}}{28.29} \\
    \multirow{2}{*}[-3pt]{\textbf{\ACRONYM{}}} & RMSE & \MissingStat{\textbf{106.75}}{0.31} & \MissingStat{\textbf{106.89}}{0.10} & \MissingStat{\textbf{106.77}}{0.17} & \MissingStat{\textbf{106.87}}{0.33} & \MissingStat{\textbf{107.05}}{0.38} & \MissingStat{\textbf{107.53}}{0.24} & \MissingStat{\textbf{107.47}}{0.52} & \MissingStat{\textbf{107.70}}{0.62} & \MissingStat{\textbf{108.55}}{0.80} & \MissingStat{\textbf{116.37}}{3.21} & \MissingStat{\textbf{112.54}}{2.02} & \MissingStat{\textbf{122.28}}{1.73} \\*
     & MAE & \MissingStat{\textbf{60.45}}{0.22} & \MissingStat{\textbf{60.58}}{0.14} & \MissingStat{\textbf{60.64}}{0.15} & \MissingStat{\textbf{60.63}}{0.26} & \MissingStat{\textbf{60.70}}{0.07} & \MissingStat{\textbf{60.90}}{0.10} & \MissingStat{\textbf{61.16}}{0.33} & \MissingStat{\textbf{61.32}}{0.39} & \MissingStat{\textbf{61.76}}{0.32} & \MissingStat{\textbf{74.71}}{1.20} & \MissingStat{\textbf{64.39}}{1.35} & \MissingStat{\textbf{69.51}}{0.69} \\
    \addlinespace[2pt]
    \midrule
    \addlinespace[3pt]
    \multicolumn{14}{@{}l}{\textbf{Block}} \\*
    \addlinespace[2pt]
    \multirow{2}{*}[-3pt]{DINO} & RMSE & \MissingStat{\underline{140.95}}{2.91} & \MissingStat{152.94}{8.66} & \MissingStat{\underline{163.58}}{6.18} & \MissingStat{148.16}{3.97} & \MissingStat{175.37}{16.48} & \MissingStat{212.14}{9.69} & \MissingStat{157.64}{4.49} & \MissingStat{207.60}{23.96} & \MissingStat{253.05}{10.40} & \MissingStat{176.84}{6.42} & \MissingStat{228.31}{30.27} & \MissingStat{308.44}{7.08} \\*
     & MAE & \MissingStat{98.76}{3.15} & \MissingStat{106.05}{3.79} & \MissingStat{113.67}{2.61} & \MissingStat{103.06}{3.49} & \MissingStat{121.01}{10.29} & \MissingStat{143.96}{6.98} & \MissingStat{108.24}{3.80} & \MissingStat{140.34}{18.76} & \MissingStat{172.65}{8.47} & \MissingStat{120.98}{5.02} & \MissingStat{159.81}{26.88} & \MissingStat{217.22}{7.51} \\
    \addlinespace[2pt]
    \multirow{2}{*}[-3pt]{TimesFM} & RMSE & \MissingStat{207.98}{0.00} & N/A & N/A & \MissingStat{245.05}{0.00} & N/A & N/A & \MissingStat{278.26}{0.00} & N/A & N/A & \MissingStat{328.59}{0.00} & N/A & N/A \\*
     & MAE & \MissingStat{111.47}{0.00} & N/A & N/A & \MissingStat{144.96}{0.00} & N/A & N/A & \MissingStat{176.04}{0.00} & N/A & N/A & \MissingStat{223.92}{0.00} & N/A & N/A \\
    \addlinespace[2pt]
    \multirow{2}{*}[-3pt]{SUNSET} & RMSE & \MissingStat{142.22}{6.13} & N/A & N/A & \MissingStat{\underline{147.46}}{8.84} & N/A & N/A & \MissingStat{\underline{153.24}}{11.05} & N/A & N/A & \MissingStat{\underline{165.10}}{15.71} & N/A & N/A \\*
     & MAE & \MissingStat{93.87}{2.89} & N/A & N/A & \MissingStat{96.88}{4.39} & N/A & N/A & \MissingStat{\underline{100.39}}{5.53} & N/A & N/A & \MissingStat{\underline{107.91}}{8.51} & N/A & N/A \\
    \addlinespace[2pt]
    \multirow{2}{*}[-3pt]{FuseMoE} & RMSE & \MissingStat{142.02}{9.72} & \MissingStat{151.45}{11.92} & \MissingStat{164.26}{4.87} & \MissingStat{153.25}{15.43} & \MissingStat{171.28}{22.53} & \MissingStat{\underline{195.42}}{5.10} & \MissingStat{165.42}{18.86} & \MissingStat{192.20}{29.68} & \MissingStat{\underline{226.63}}{3.93} & \MissingStat{185.72}{28.15} & \MissingStat{203.56}{33.89} & \MissingStat{\underline{244.10}}{12.27} \\*
     & MAE & \MissingStat{\underline{84.41}}{5.28} & \MissingStat{96.67}{8.91} & \MissingStat{107.81}{3.68} & \MissingStat{\underline{94.70}}{10.15} & \MissingStat{120.15}{18.61} & \MissingStat{\underline{136.00}}{7.19} & \MissingStat{105.88}{13.92} & \MissingStat{144.42}{26.99} & \MissingStat{\underline{167.96}}{10.96} & \MissingStat{124.39}{22.23} & \MissingStat{166.86}{35.69} & \MissingStat{\underline{182.54}}{6.09} \\
    \addlinespace[2pt]
    \multirow{2}{*}[-3pt]{CoMM} & RMSE & \MissingStat{156.92}{10.09} & \MissingStat{136.24}{8.86} & \MissingStat{166.39}{11.88} & \MissingStat{184.11}{17.29} & \MissingStat{149.13}{15.36} & \MissingStat{211.50}{15.02} & \MissingStat{206.49}{20.69} & \MissingStat{171.06}{23.42} & \MissingStat{249.92}{16.22} & \MissingStat{246.78}{30.53} & \MissingStat{182.34}{29.65} & \MissingStat{293.84}{14.19} \\*
     & MAE & \MissingStat{92.30}{3.42} & \MissingStat{84.45}{4.99} & \MissingStat{\underline{107.13}}{6.74} & \MissingStat{115.96}{9.48} & \MissingStat{95.59}{9.44} & \MissingStat{137.07}{11.38} & \MissingStat{134.65}{12.84} & \MissingStat{\underline{110.85}}{13.43} & \MissingStat{170.49}{14.52} & \MissingStat{170.88}{22.17} & \MissingStat{\underline{123.54}}{19.42} & \MissingStat{202.52}{15.18} \\
    \addlinespace[2pt]
    \multirow{2}{*}[-3pt]{SupCon} & RMSE & \MissingStat{177.71}{3.42} & \MissingStat{\underline{128.27}}{13.41} & \MissingStat{175.67}{2.75} & \MissingStat{220.27}{6.15} & \MissingStat{\underline{144.48}}{25.59} & \MissingStat{228.44}{2.22} & \MissingStat{246.93}{7.31} & \MissingStat{\underline{161.41}}{33.15} & \MissingStat{261.86}{10.48} & \MissingStat{308.12}{9.59} & \MissingStat{\underline{172.49}}{44.52} & \MissingStat{298.66}{26.06} \\*
     & MAE & \MissingStat{94.65}{1.89} & \MissingStat{\underline{78.12}}{13.11} & \MissingStat{109.03}{7.63} & \MissingStat{128.16}{4.29} & \MissingStat{\underline{94.39}}{26.85} & \MissingStat{146.40}{8.55} & \MissingStat{152.63}{5.96} & \MissingStat{111.12}{38.62} & \MissingStat{179.12}{2.75} & \MissingStat{204.09}{8.87} & \MissingStat{127.46}{53.87} & \MissingStat{209.32}{17.00} \\
    \multirow{2}{*}[-3pt]{\textbf{\ACRONYM{}}} & RMSE & \MissingStat{\textbf{111.74}}{11.93} & \MissingStat{\textbf{110.35}}{6.23} & \MissingStat{\textbf{123.01}}{5.33} & \MissingStat{\textbf{112.95}}{18.49} & \MissingStat{\textbf{116.06}}{9.45} & \MissingStat{\textbf{151.77}}{10.10} & \MissingStat{\textbf{114.13}}{22.75} & \MissingStat{\textbf{118.21}}{19.94} & \MissingStat{\textbf{173.20}}{11.86} & \MissingStat{\textbf{118.29}}{34.08} & \MissingStat{\textbf{120.32}}{24.30} & \MissingStat{\textbf{212.36}}{17.27} \\*
     & MAE & \MissingStat{\textbf{65.93}}{3.94} & \MissingStat{\textbf{63.79}}{3.80} & \MissingStat{\textbf{73.15}}{3.19} & \MissingStat{\textbf{68.42}}{7.95} & \MissingStat{\textbf{67.95}}{6.45} & \MissingStat{\textbf{91.09}}{5.25} & \MissingStat{\textbf{71.37}}{11.31} & \MissingStat{\textbf{69.90}}{14.12} & \MissingStat{\textbf{107.60}}{6.41} & \MissingStat{\textbf{75.73}}{19.54} & \MissingStat{\textbf{72.63}}{19.13} & \MissingStat{\textbf{140.66}}{11.04} \\
    \addlinespace[2pt]
    \midrule
    \addlinespace[3pt]
    \multicolumn{14}{@{}l}{\textbf{Persistent}} \\*
    \addlinespace[2pt]
    \multirow{2}{*}[-3pt]{DINO} & RMSE & \MissingStat{141.76}{3.50} & \MissingStat{143.31}{9.04} & \MissingStat{196.93}{0.52} & \MissingStat{\underline{136.68}}{2.72} & \MissingStat{173.66}{18.42} & \MissingStat{202.61}{8.63} & \MissingStat{153.03}{3.79} & \MissingStat{217.24}{26.50} & \MissingStat{217.83}{9.30} & \MissingStat{174.50}{6.34} & \MissingStat{225.11}{31.52} & \MissingStat{292.21}{11.42} \\*
     & MAE & \MissingStat{100.70}{3.40} & \MissingStat{105.81}{5.70} & \MissingStat{124.98}{0.30} & \MissingStat{98.66}{3.12} & \MissingStat{119.50}{13.04} & \MissingStat{142.21}{7.23} & \MissingStat{107.60}{3.77} & \MissingStat{147.46}{21.42} & \MissingStat{\underline{154.13}}{8.43} & \MissingStat{120.75}{5.03} & \MissingStat{155.36}{29.66} & \MissingStat{210.64}{9.61} \\
    \addlinespace[2pt]
    \multirow{2}{*}[-3pt]{TimesFM} & RMSE & \MissingStat{212.58}{0.00} & N/A & N/A & \MissingStat{211.21}{0.00} & N/A & N/A & \MissingStat{263.75}{0.00} & N/A & N/A & \MissingStat{325.01}{0.00} & N/A & N/A \\*
     & MAE & \MissingStat{116.00}{0.00} & N/A & N/A & \MissingStat{127.68}{0.00} & N/A & N/A & \MissingStat{172.88}{0.00} & N/A & N/A & \MissingStat{223.47}{0.00} & N/A & N/A \\
    \addlinespace[2pt]
    \multirow{2}{*}[-3pt]{SUNSET} & RMSE & \MissingStat{143.09}{6.78} & N/A & N/A & \MissingStat{139.25}{5.48} & N/A & N/A & \MissingStat{\underline{148.87}}{9.73} & N/A & N/A & \MissingStat{\underline{163.75}}{15.14} & N/A & N/A \\*
     & MAE & \MissingStat{94.72}{3.20} & N/A & N/A & \MissingStat{93.88}{3.26} & N/A & N/A & \MissingStat{\underline{99.68}}{5.84} & N/A & N/A & \MissingStat{\underline{107.42}}{8.31} & N/A & N/A \\
    \addlinespace[2pt]
    \multirow{2}{*}[-3pt]{FuseMoE} & RMSE & \MissingStat{\underline{141.12}}{13.34} & \MissingStat{152.01}{14.98} & \MissingStat{\underline{178.96}}{6.99} & \MissingStat{147.94}{14.15} & \MissingStat{170.26}{22.88} & \MissingStat{\underline{181.62}}{5.66} & \MissingStat{163.38}{19.89} & \MissingStat{182.94}{28.41} & \MissingStat{\underline{206.71}}{8.58} & \MissingStat{186.46}{28.44} & \MissingStat{204.19}{38.23} & \MissingStat{\underline{206.58}}{7.70} \\*
     & MAE & \MissingStat{\underline{86.36}}{7.62} & \MissingStat{103.20}{12.34} & \MissingStat{\underline{117.76}}{1.83} & \MissingStat{\underline{91.82}}{10.47} & \MissingStat{124.67}{20.58} & \MissingStat{\underline{135.06}}{7.94} & \MissingStat{108.66}{14.79} & \MissingStat{143.58}{27.91} & \MissingStat{162.63}{19.25} & \MissingStat{125.90}{22.98} & \MissingStat{175.96}{41.60} & \MissingStat{\underline{159.17}}{8.41} \\
    \addlinespace[2pt]
    \multirow{2}{*}[-3pt]{CoMM} & RMSE & \MissingStat{168.68}{12.63} & \MissingStat{\underline{125.11}}{5.50} & \MissingStat{197.67}{5.22} & \MissingStat{177.70}{14.54} & \MissingStat{143.70}{14.97} & \MissingStat{203.54}{15.90} & \MissingStat{212.33}{23.76} & \MissingStat{173.82}{25.73} & \MissingStat{230.74}{21.18} & \MissingStat{256.19}{31.04} & \MissingStat{177.87}{28.56} & \MissingStat{267.53}{20.52} \\*
     & MAE & \MissingStat{102.85}{5.65} & \MissingStat{82.29}{5.01} & \MissingStat{119.96}{2.38} & \MissingStat{114.18}{8.59} & \MissingStat{\underline{92.19}}{8.17} & \MissingStat{137.40}{11.50} & \MissingStat{147.07}{16.10} & \MissingStat{111.74}{14.58} & \MissingStat{156.21}{16.03} & \MissingStat{181.19}{24.03} & \MissingStat{\underline{118.92}}{17.69} & \MissingStat{189.84}{19.43} \\
    \addlinespace[2pt]
    \multirow{2}{*}[-3pt]{SupCon} & RMSE & \MissingStat{194.31}{4.26} & \MissingStat{127.25}{22.29} & \MissingStat{201.27}{8.36} & \MissingStat{195.10}{5.98} & \MissingStat{\underline{143.49}}{32.46} & \MissingStat{231.45}{2.74} & \MissingStat{249.26}{8.32} & \MissingStat{\underline{159.48}}{37.52} & \MissingStat{265.62}{2.10} & \MissingStat{313.72}{10.04} & \MissingStat{\underline{173.20}}{49.04} & \MissingStat{256.86}{22.91} \\*
     & MAE & \MissingStat{105.43}{2.15} & \MissingStat{\underline{80.78}}{20.38} & \MissingStat{118.48}{2.22} & \MissingStat{117.48}{4.48} & \MissingStat{94.33}{31.93} & \MissingStat{151.17}{10.85} & \MissingStat{162.63}{6.74} & \MissingStat{\underline{110.25}}{41.81} & \MissingStat{177.84}{8.56} & \MissingStat{213.08}{9.70} & \MissingStat{128.72}{59.95} & \MissingStat{184.20}{14.16} \\
    \multirow{2}{*}[-3pt]{\textbf{\ACRONYM{}}} & RMSE & \MissingStat{\textbf{111.35}}{15.76} & \MissingStat{\textbf{111.10}}{8.43} & \MissingStat{\textbf{122.93}}{7.37} & \MissingStat{\textbf{114.53}}{12.49} & \MissingStat{\textbf{113.28}}{7.86} & \MissingStat{\textbf{178.13}}{11.48} & \MissingStat{\textbf{116.30}}{21.48} & \MissingStat{\textbf{118.00}}{22.75} & \MissingStat{\textbf{182.94}}{18.17} & \MissingStat{\textbf{117.38}}{33.25} & \MissingStat{\textbf{121.39}}{17.95} & \MissingStat{\textbf{201.86}}{10.31} \\*
     & MAE & \MissingStat{\textbf{66.39}}{6.20} & \MissingStat{\textbf{64.64}}{9.00} & \MissingStat{\textbf{70.56}}{3.39} & \MissingStat{\textbf{71.08}}{5.58} & \MissingStat{\textbf{66.44}}{10.46} & \MissingStat{\textbf{100.47}}{5.86} & \MissingStat{\textbf{73.81}}{11.80} & \MissingStat{\textbf{70.09}}{17.36} & \MissingStat{\textbf{117.07}}{7.17} & \MissingStat{\textbf{75.69}}{20.34} & \MissingStat{\textbf{73.64}}{20.60} & \MissingStat{\textbf{135.06}}{5.28} \\
    \addlinespace[2pt]
  \end{longtable}
\endgroup
\endgroup

\clearpage
\section{Visualized Forecasting Cases}
\label{sec:visualization_results}

\begin{figure}[H]
  \centering
  \vspace{-5mm}
  \includegraphics[width=\linewidth]{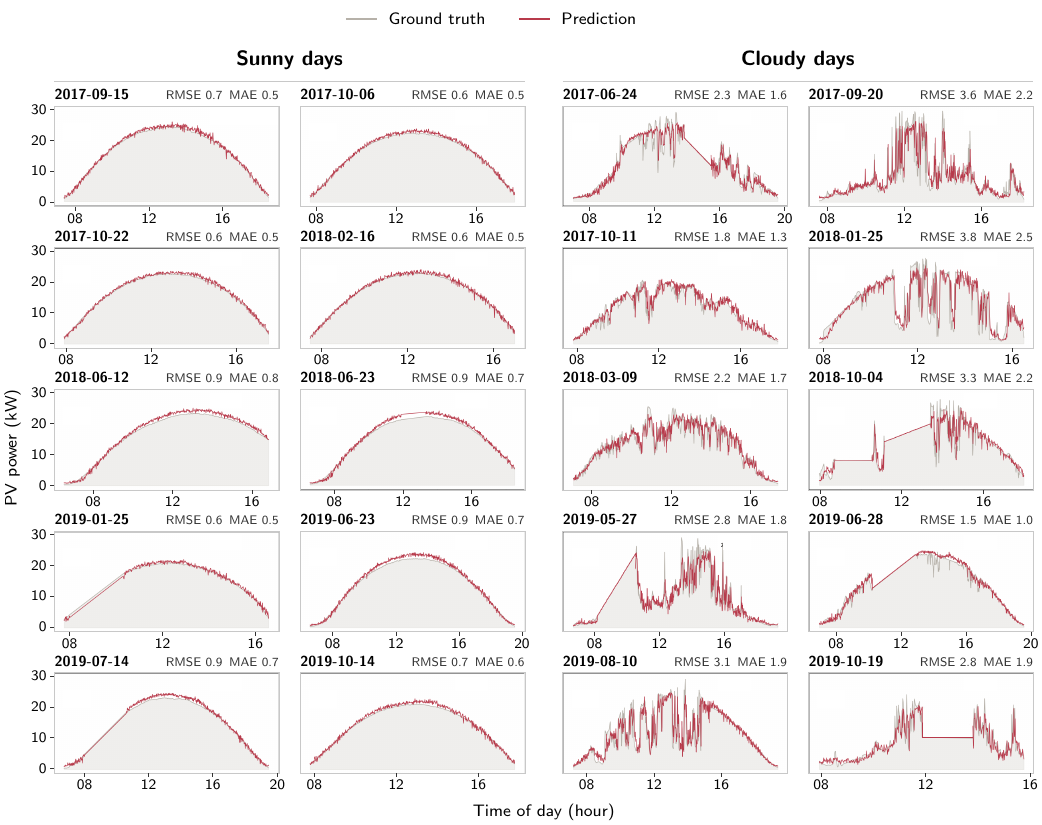}
  \vspace{-5mm}
  \caption{\textbf{Prediction curves of \ACRONYM{} on representative sunny and cloudy days from SKIPP'D.} Sunny cases occupy the two left columns and cloudy cases the two right columns. Gray and red curves show observed and predicted PV power, respectively. RMSE and MAE are in kW.}
  \label{fig:skippd_sunny_cloudy_cases}
\end{figure}

Figure~\ref{fig:skippd_sunny_cloudy_cases} shows SKIPP'D forecasts under smooth diurnal evolution and rapid cloud-driven ramps. Sunny-day predictions follow the daily power envelope, whereas cloudy days contain abrupt declines, recoveries, and repeated direction changes. On 2018-01-25, the forecast follows the late-morning power drop and subsequent recovery; on 2019-08-10, it tracks repeated midday rises and falls. Some short-lived peaks and deep dips are attenuated or locally displaced, exposing amplitude and timing errors around rapid changes. These cases provide a qualitative view of ramp tracking and its remaining errors beyond whole-day RMSE and MAE.

\section{Experimental Protocols and Baselines}
\label{app:ablation_protocol}

\subsection{Baseline Settings}
\label{sec:baseline_adaptations}

We organize the baselines into four groups. All methods share data partitions, prediction origins, 15-min targets, and test samples. Local fitting uses training data, and supervised checkpoints are selected on validation data. For the methods in Table~\ref{tab:main_transfer}, source-trained representations remain frozen and forecasting heads share the same architecture, capacity, and numerical history.

\subsubsection{Solar Forecasting}

\paragraph{Persistence.}
The forecast equals the last observed solar measurement. This reference uses the same numerical histories and test samples, with no learned parameters.

\paragraph{SUNSET.}
Historical frames are stacked along the channel dimension and encoded by a CNN. Its features are concatenated with the numerical measurement history for MSE regression. The CNN and forecasting head are trained jointly.

\subsubsection{Pretrained Models}
\paragraph{DINO.}
We freeze the released DINO ViT-S/16 backbone, concatenate historical frame features with the numerical measurement history, and train an MLP forecasting head. Only the head uses local training labels; the released representation remains fixed, as do \ACRONYM{}'s representation modules during probing.

\paragraph{TimesFM.}
We apply the released TimesFM 2.5 200M model to the numerical measurement history, forecast 15 future steps, and score only the final step. Its weights remain fixed, with no local fine-tuning or additional head.

\subsubsection{Generative SSL and Multimodal Fusion}

\paragraph{SkyGPT.}
We train a VQ-VAE for image tokenization, freeze it to train a physics-constrained autoregressive generator, and separately fit an image-to-measurement mapper on real image--measurement pairs. At inference, the generated tokens at the forecast horizon are decoded into an image and passed to the mapper.

\paragraph{FuseMoE.}
Numerical and image histories feed modality encoders and a mixture-of-experts fusion module. We jointly train the encoders, experts, router, and forecasting head with regression and routing auxiliary losses.

\paragraph{MAE.}
We pretrain a ViT-B/16 on training images by reconstructing 75\% masked patches, then freeze its encoder and fit a linear regressor to concatenated historical frame features. Main-table forecasts use images alone. For cross-site transfer, the shared head additionally receives the numerical history.

\subsubsection{Contrastive and Predictive Representation Learning}

For SupCon and CoMM, let $a,b$ denote unit-normalized projected features and $\mathcal C$ an indexed candidate pool excluding the anchor. We use the contrastive term $\ell$ and forecasting MSE
\begin{equation}
 \ell(a,b;\mathcal C)
 =-\log\frac{\exp(a^\top b/\theta)}{\sum_{c\in\mathcal C}\exp(a^\top c/\theta)},
 \qquad
 \mathcal L_{\mathrm{MSE}}=\frac1B\sum_{i=1}^{B}(\hat y_i-y_i)^2,
 \label{eq:baseline_loss_notation}
\end{equation}
where $\theta>0$ is the contrastive temperature and $B$ is the batch size.

\paragraph{SupCon.}
For fused projections $u_i$, the positive set $\mathcal P_i$ contains other samples in the same target-value quantile bin of the global training batch. With $\mathcal V=\{i:|\mathcal P_i|>0\}$ and $\mathcal C_i=\{u_k:k\ne i\}$, the objective is
\begin{equation}
 \mathcal L_{\mathrm{SupCon}}
 =\lambda_{\mathrm{reg}}\mathcal L_{\mathrm{MSE}}
 +\frac{\lambda_{\mathrm{sc}}}{|\mathcal V|}
 \sum_{i\in\mathcal V}\frac1{|\mathcal P_i|}
 \sum_{p\in\mathcal P_i}\ell(u_i,u_p;\mathcal C_i).
 \label{eq:baseline_supcon_loss}
\end{equation}
The contrastive term is zero if $\mathcal V$ is empty. Both modality encoders, fusion, and the forecasting head are trained jointly.

\paragraph{SoftCLT.}
Two augmented numerical crops are paired over their shared temporal overlap and repeatedly max-pooled by a factor of two to form levels $r\in\mathcal R=\{0,\ldots,R-1\}$. Pretraining combines instance and temporal soft contrast; supervised fine-tuning uses forecasting MSE:
\begin{equation}
\begin{aligned}
 \mathcal L_{\mathrm{SoftCLT,I}}
 &=\frac1{|\mathcal R|}\sum_{r\in\mathcal R}
 \left[\lambda_{\mathrm I}\mathcal H(W^{\mathrm I},P^{\mathrm I,r})
 +(1-\lambda_{\mathrm I})\mathcal H(W^{\mathrm T,r},P^{\mathrm T,r})\right],\\
 \mathcal L_{\mathrm{SoftCLT,II}}
 &=\mathcal L_{\mathrm{MSE}},
 \qquad
 \mathcal H(W,P)=-\frac1{N_{\mathrm a}}\sum_{a,b}W_{ab}\log P_{ab}.
\end{aligned}
 \label{eq:baseline_softclt_loss}
\end{equation}
Here $P^{\mathrm I,r}$ compares instances at the same time, while $P^{\mathrm T,r}$ compares times within the same instance, using dot-product softmax over both views with the anchor excluded; $N_{\mathrm a}$ counts anchors. The unnormalized weights are $W^{\mathrm I}_{ij}=2\alpha_{\mathrm I}\sigma(-\tau_{\mathrm{inst}}\widetilde d_{ij})+(1-\alpha_{\mathrm I})\mathbf1[i=j]$ and $W^{\mathrm T,r}_{st}=2\sigma(-\tau_{\mathrm{temp}}2^r|s-t|)$, where $\widetilde d_{ij}$ is the normalized Euclidean distance between training histories ($\widetilde d_{ii}=0$) and $\sigma$ is the logistic sigmoid. Weights are copied across the two views; the temporal term is zero at single-position levels. Stage~II adds the image branch and fusion head and fine-tunes the full multimodal network.

\paragraph{WorldTS.}
The WorldTS~\citep{zhu2026worldts} comparison predicts 15 future steps from numerical histories and available historical sky images at their native cadence, scoring the final step. Its two-stage objectives are
\begin{align}
 \mathcal L_{\mathrm{W,I}}
 &=\lambda_{\mathrm{lat}}\|\widehat Z-\operatorname{sg}(Z)\|_1
 +\lambda_{\mathrm{sim}}[1-\cos(\widehat Z,\operatorname{sg}(Z))]
 +\lambda_{\mathrm{VIC}}\mathcal R_{\mathrm{VICReg}},
 \label{eq:worldts_stage1}\\
 \mathcal L_{\mathrm{W,II}}
 &=\|Y-D(\widehat Z)\|_1+\alpha\|Y-D(Z)\|_1.
 \label{eq:worldts_stage2}
\end{align}
Here $Y$ is the future sequence, $Z$ and $\widehat Z$ are its encoded and predicted states, $\operatorname{sg}$ stops gradients, and cosine uses flattened sequences; VICReg regularizes both latent sequences. Stage~I learns the encoders and predictor; Stage~II freezes them and fits decoder $D$. Transfer follows the shared head protocol in Appendix~\ref{app:cross_site_transfer_protocol}.

\paragraph{CoMM.}
For two augmentations $v\in\{1,2\}$, let $U_S^{(v)}$ collect projections from modality subset $S\in\mathcal S=\{\mathrm T,\mathrm I,\mathrm{TI}\}$. CoMM averages six subset-to-joint contrastive terms, then fits a linear forecasting probe:
\begin{equation}
\begin{aligned}
 \mathcal L_{\mathrm{CoMM,I}}
 &=\frac16\sum_{S\in\mathcal S}
 \left[\mathcal N(U_S^{(1)},U_{\mathrm{TI}}^{(2)})
 +\mathcal N(U_S^{(2)},U_{\mathrm{TI}}^{(1)})\right],\\
 \mathcal N(U,V)
 &=\frac1{2B}\sum_{i=1}^{B}
 \left[\ell(u_i,v_i;\mathcal C(u_i))
 +\ell(v_i,u_i;\mathcal C(v_i))\right],
 \qquad \mathcal L_{\mathrm{CoMM,II}}=\mathcal L_{\mathrm{MSE}}.
\end{aligned}
 \label{eq:baseline_comm_loss}
\end{equation}
Each $\mathcal C$ contains both representation banks, excluding only the anchor; the positive is the same sample in the other bank. Numerical noise and image photometric augmentation preserve temporal pairing. Both encoders and fusion remain frozen during probe fitting.

\subsection{Downstream Evaluation Protocols}
\label{app:downstream_protocols}

\paragraph{Full-modality forecasting.}
\label{app:dataset_splits}
Input windows follow Sec.~\ref{sec:benchmark}. Folsom reserves 2016 for testing and splits eligible 2014--2015 days chronologically 80:20 for training/validation. SIRTA shuffles whole days with seed 42 for an approximately 80:10:10 split. Partitions are shared across methods. Forecasting-head fitting for \ACRONYM{} follows Appendix~\ref{sec:train}; baseline adaptations follow Appendix~\ref{sec:baseline_adaptations}. We report cross-run means and sample standard deviations of RMSE and MAE in native units.

\paragraph{Missing-input forecasting.}
Masks are generated over unique test observations and shared across overlapping windows and methods. Random, block, and persistent masks remove individual observations, consecutive 60-step segments, and complete days, respectively, at nominal rates of 20\%, 40\%, 60\%, and 80\% (with whole-day granularity for persistent outages). We mask T, I, or both, independently across modalities for T\&I. Missing numerical values are zeroed in raw units and frames replaced by black images before preprocessing. Numerical-only models use T scenarios. Figure~\ref{fig:miss} averages RMSE equally across available pattern--modality scenarios at each rate.

\paragraph{Cross-site transfer.}
\label{app:cross_site_transfer_protocol}
For the directions in Table~\ref{tab:main_transfer}, representation learning and initial head fitting use source training data only. Representation extractors remain frozen during head fitting and adaptation. Zero-day transfer retains the source-trained head; 30- and 200-day adaptation updates only the head using nested labeled target-training support sets shared across methods. Separate target validation data select adapted heads by RMSE and do not count toward the support budget. All budgets use the reference scales in Appendix~\ref{app:architecture}; predictions are restored to target units before evaluation.

\subsection{Visual Representation Diagnostics}
\label{app:ablation_evaluation}

\paragraph{Frozen visual probes.}
Figure~\ref{fig:ablation_visual_probe} compares MASK, VAE, and Joint--Current/Joint--Delta. For a training sky image $x$ divided into patches, MASK~\citep{he2022mae} randomly removes a nonempty patch set $\mathcal M$. The encoder processes visible patches, and a decoder predicts the missing pixels. Training minimizes mean squared pixel error only on masked patches:
\begin{equation}
 \mathcal L_{\mathrm{MASK}}
 =\E_{x,\mathcal M}\!\left[
 \frac{1}{|\mathcal M|}\sum_{j\in\mathcal M}
 \operatorname{MSE}(\hat x_j,x_j)\right],
 \label{eq:visual_probe_mask_loss}
\end{equation}
where $x_j$ and $\hat x_j$ are the original and reconstructed patches. VAE~\citep{kingma2014vae} encodes the complete image into a latent posterior $q_\phi(u\mid x)$ and reconstructs it with $p_\psi(x\mid u)$ from a reparameterized latent sample. Its objective combines reconstruction likelihood with regularization toward a standard Gaussian prior:
\begin{equation}
 \mathcal L_{\mathrm{VAE}}
 =\E_x\!\left[
 -\E_{u\sim q_\phi(u\mid x)}\log p_\psi(x\mid u)
 +\lambda_{\mathrm{KL}}\operatorname{KL}\!\left(
 q_\phi(u\mid x)\,\Vert\,\mathcal N(0,I)\right)\right],
 \label{eq:visual_probe_vae_loss}
\end{equation}
where $\lambda_{\mathrm{KL}}\ge0$ weights the KL term. Joint--Current and Joint--Delta retain latent prediction and align patch readouts with $z_t$ and $\Delta z_t$, respectively. For all four configurations, frozen sky features undergo identical pooling and feed image-only linear probes with matched capacity, training labels, and test samples to predict $\Delta y_t=y_{t+h}-y_t$. NRMSE divides RMSE by the test peaks: $1466\,\mathrm{W\,m^{-2}}$ (Folsom), $29.57094\,\mathrm{kW}$ (SKIPP'D), and $1208.13\,\mathrm{W\,m^{-2}}$ (SIRTA).

\begin{figure*}[!htb]
  \centering
  \vspace{-4mm}
  \includegraphics[width=0.52\textwidth]{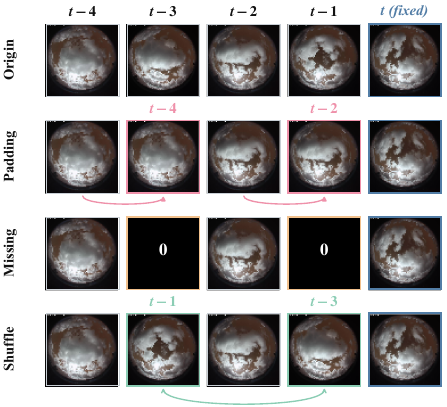}
  \vspace{-3mm}
  \caption{\textbf{Visual-history interventions.} SKIPP'D frames~\citep{nie2023skippd} illustrate Padding, Missing, and Shuffle at two selected earlier positions; the terminal frame remains fixed.}
  \label{fig:visual_history_schematic}
\end{figure*}

\paragraph{Visual temporal-order intervention.}
At rates of 20\%, 40\%, 60\%, and 80\%, Missing replaces selected frames with black images, Padding copies neighboring frames, and Shuffle permutes selected positions among the $T-1$ earlier frames without fixed points (Fig.~\ref{fig:visual_history_schematic}). Shuffle retains the terminal frame, numerical history, and image multiset. All model parameters remain frozen; visual features are recomputed and physical-unit RMSE is evaluated on the same test samples and targets.

\subsection{Temporal Alignment Correspondence}
\label{app:alignment_loss_protocol}

The variants in Table~\ref{tab:ablation_alignment_losses} replace only the alignment term; latent prediction, SIGReg, architecture, data, and training budgets remain fixed. All variants receive the same validation-tuning budget for the alignment weight and use the evaluation protocol in Appendix~\ref{app:downstream_protocols}. For a batch of $n$ paired windows, write $a_i=\phi_v(v_{t_i})$, $b_i=\phi_\Delta(\Delta z_{t_i})$, and $p_{ij}=e^{C_{ij}}/\sum_k e^{C_{ik}}$, using the similarity in Eq.~\eqref{eq:appendix_alignment_similarity} and a shared candidate bank.

\paragraph{MIL-NCE.}
Let the nonempty set $\mathcal P_i\subseteq\{j:i\sim j\}$ index the candidate-positive transition bag for visual anchor $i$. MIL-NCE~\citep{miech2020milnce} maximizes the total probability assigned to this bag:
\begin{equation}
 \mathcal L_{\mathrm{MIL}}
 =-\E_B\!\left[\sum_{i=1}^{n}
 \log\sum_{j\in\mathcal P_i}p_{ij}\right].
 \label{eq:ablation_mil_nce}
\end{equation}

\paragraph{Hierarchical contrastive.}
Our cross-modal adaptation of TS2Vec~\citep{yue2022ts2vec} pools both streams over matching temporal blocks at resolutions $r\in\mathcal R$. With $n_r$ paired blocks and corresponding probabilities $p_{ij}^{(r)}$, the loss averages same-block pairing across resolutions:
\begin{equation}
 \mathcal L_{\mathrm{hier}}
 =-\E_B\!\left[\frac{1}{|\mathcal R|}\sum_{r\in\mathcal R}
 \sum_{i=1}^{n_r}\log p_{ii}^{(r)}\right].
 \label{eq:ablation_hierarchical}
\end{equation}

\paragraph{Window MSE.}
The invariance component of VICReg~\citep{bardes2022vicreg} matches the projected representations of each paired window directly:
\begin{equation}
 \mathcal L_{\mathrm{win}}
 =\E_B\!\left[\sum_{i=1}^{n}\|a_i-b_i\|_2^2\right].
 \label{eq:ablation_window_mse}
\end{equation}

\paragraph{Timestamp-wise InfoNCE.}
InfoNCE~\citep{oord2018cpc} uses the matched transition $j=i$ as the sole positive and all other candidates as negatives:
\begin{equation}
 \mathcal L_{\mathrm{NCE}}
 =-\E_B\!\left[\sum_{i=1}^{n}\log p_{ii}\right].
 \label{eq:ablation_timestamp_nce}
\end{equation}

\section{Extended Related Work}
\label{app:related}

\paragraph{Task-aware solar prediction.}
SUNSET and subsequent benchmarking studies established sky-image histories as useful inputs for short-horizon solar prediction~\citep{sun2019sunset,paletta2021benchmarking}.
ECLIPSE jointly predicts irradiance and segmented future sky images to improve anticipation of cloud-induced events~\citep{paletta2022eclipse}.
SkyGPT uses a physics-constrained video generator to supply possible future skies for probabilistic power prediction~\citep{nie2024skygpt}.
More recently, PV-MM-Diffusion jointly generates future images and power distributions with coupled denoising branches, and supports different combinations of available modalities~\citep{huang2026pvmmdiffusion}.
Discriminative approaches provide a complementary perspective.
Sky-BiMamba extracts image-change cues and integrates sky and power sequences through temporal attention and adaptive fusion~\citep{zhang2026skybimamba}.
\citet{fang2026physics} use cloud-morphology dynamics to guide spatial attention and introduce prototypical alignment for robustness to modality noise.
The recent FarSky preprint learns a latent space jointly for image reconstruction and irradiance estimation, then predicts its evolution with latent diffusion~\citep{fabel2026farsky}.
\citet{nie2024transfer} directly compare dataset fusion and transfer learning across heterogeneous solar-imaging locations.
TimesFM and Moirai show how heterogeneous temporal collections support broadly applicable prediction models~\citep{das2024timesfm,woo2024moirai}.
This literature considers both the breadth of pretraining data and adaptation to a target domain. In solar imaging, differences in camera geometry, available measurements, and target scale make the evaluation protocol central to interpreting cross-site performance.

\paragraph{Visual self-supervision and latent prediction.}
SimCLR and DINO learn visual features through agreement across augmented views~\citep{chen2020simclr,caron2021dino}, while DINOv2 scales visual SSL through curated image data and larger models~\citep{oquab2023dinov2}.
MAE and SatMAE use masked reconstruction, with SatMAE incorporating temporal and spectral structure in satellite imagery~\citep{he2022mae,cong2022satmae}.

Predictive embedding methods offer a route to learning temporal structure without reconstructing every pixel.
Contrastive predictive coding predicts future latent information~\citep{oord2018cpc}; I-JEPA and V-JEPA predict unobserved image or video embeddings~\citep{assran2023ijepa,bardes2024vjepa}.
DINO-WM learns action-conditioned dynamics over pretrained visual patch features~\citep{zhou2025dinowm}.
TACO connects current state and action-sequence representations with future states for visual control~\citep{zheng2023taco}.
These approaches differ in their prediction targets and conditioning variables: image or video content provides supervision for visual prediction, whereas action-conditioned models additionally use control inputs.
WorldTS~\citep{zhu2026worldts} uses future-state matching followed by observation decoding with frozen dynamics and prediction/reconstruction supervision.

\paragraph{Cross-modal information and temporal alignment.}
CMC and CLIP illustrate how paired observations can supervise representation alignment~\citep{tian2020cmc,radford2021clip}, while MultiMAE reconstructs content using complementary modalities~\citep{bachmann2022multimae}.
FactorCL and CoMM broaden multimodal learning beyond redundant information by retaining modality-specific and, in CoMM, synergistic information~\citep{liang2023factorcl,dufumier2025comm}.
SoftCLT motivates relaxing binary positive/negative assignments using temporal proximity~\citep{lee2024softclt}.
Together, these objectives address paired-view agreement, complementary information, and uncertainty in temporal correspondence through different learning signals.

\end{document}